\documentclass[10pt,twocolumn,letterpaper]{article}

\usepackage[pagenumbers]{cvpr}

\usepackage{cuted}

\usepackage{caption}

\usepackage{microtype}

\renewcommand{\paragraph}[1]{\vspace{.5em}\noindent\textbf{#1.}}

\usepackage{xspace}
\newcommand{\paper}{InterPlay\xspace}
\newcommand{\bench}{InterBench\xspace}

\usepackage{pifont}
\usepackage{booktabs}
\usepackage{tabularx}
\newcommand{\tablefont}{\fontsize{8}{9}\selectfont}
\definecolor{markgreen}{RGB}{0,140,60}
\definecolor{markred}{RGB}{200,30,30}
\newcommand{\cmark}{\textcolor{markgreen}{\ding{51}}}
\newcommand{\xmark}{\textcolor{markred}{\ding{55}}}

\usepackage[framemethod=tikz]{mdframed}

\definecolor{cvprblue}{rgb}{0.21,0.49,0.74}
\usepackage[pagebackref,breaklinks,colorlinks,allcolors=cvprblue]{hyperref}

\def\paperID{*****}
\def\confName{CVPR}
\def\confYear{2027}
\title{\paper: Bridging Physical Simulation and Flexible Video Generation}

\author{Le\'on Begiristain \qquad Adam Kortylewski\\
University of Freiburg, Germany
}

\begin{document}
\maketitle
\begin{strip}
\centering
\includegraphics[width=.93\linewidth]{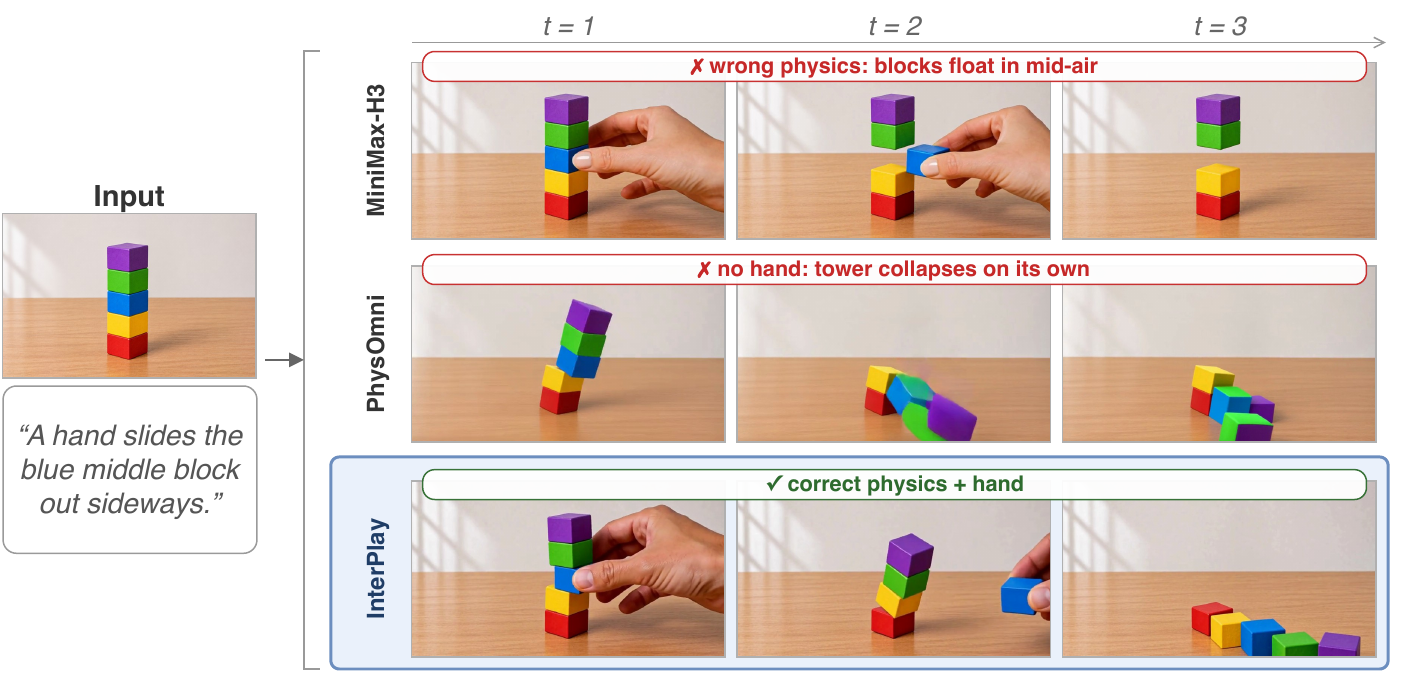}
\captionsetup{hypcap=false}
\captionof{figure}{\textbf{Video models and simulation-grounded methods fail in complementary ways.}
While video models produce implausible dynamics (top), simulation-grounded methods use the video model as a renderer of the full simulated scene and cannot add elements outside the simulator (middle).
\textbf{\paper} (bottom) combines the physical accuracy of the simulation with the flexibility of video models.}
\captionsetup{hypcap=true}
\label{fig:teaser}%
\end{strip}

\begin{abstract}
Image-to-video (I2V) models generate visually convincing videos, yet the physical interactions they produce often violate basic physics.
Grounding generation in a physics simulator is a promising remedy, but existing simulation-grounded pipelines are rigid: they are tailored to specific scenarios, often require privileged inputs such as forces or material parameters, and can only depict phenomena that the simulator itself models.
We present \textbf{\paper}, a training-free framework that bridges the gap between physical accuracy and generative flexibility by letting an agent balance the dynamics between a simulator and a video model.
Rather than using the video model as a mere renderer, \paper lets it complete the dynamics: the simulator controls objects it models reliably, while the video model fills in everything else, from human motion to complex phenomena and optical effects.
A vision-language model (VLM) agent connects the two: it decides which parts of the scene to simulate, supervising both the reconstruction and the scene dynamics with iterative refinements.
Using our two-phase conditioning, the frozen video model is anchored to the simulated trajectories, while the rest of the scene remains free to evolve.
This division of tasks extends simulation-grounded generation well beyond the simulator's scope. We evaluate it on the full Morpheus benchmark, and on \bench, a new benchmark focused on the interaction between physics and complex phenomena. \paper consistently improves over its base video model on both benchmarks (MiniMax-H3: $0.750 \rightarrow 0.811$ on Morpheus, $3.41 \rightarrow 3.81$ on \bench, 1--5 scale) and achieves state-of-the-art performance compared to recent video generation models and other simulation-grounded pipelines. Project page: \url{https://genintel.github.io/InterPlay/}.
\end{abstract} 

\section{Introduction}
\label{sec:intro}

Image-to-video (I2V) generation has advanced rapidly, and modern video diffusion models~\cite{wan2025wan,yang2025cogvideox,agarwal2025cosmos} now synthesize clips that are often indistinguishable from real footage at a glance.
Yet visual realism does not imply physical accuracy.
When asked to predict how a scene evolves, these models routinely violate basic physical principles: objects ignore gravity, interpenetrate, or deform implausibly~\cite{motamed2026generative,tragoudaras2025evaluating,bansal2025videophy,meng2024phygenbench,begiristain2026cronosbenchmarkingcounterfactualphysical}.
The problem worsens as scenes become more complex: models struggle to keep track of multiple interacting objects, distorting their shapes and switching their identities over time.
Moreover, the physical behavior they do capture is largely memorized from training data and generalizes poorly to novel environments and configurations~\cite{kang2024far}.

A promising remedy is to delegate dynamics to a classical physics simulator~\cite{liu2024physgen,tan2026physmotion,chen2025physgen3d,wang2026physctrl,li2025wonderplay,liu2026realwonder,zhang2026physomniphysicsgroundedmultiobjectscene,foo2026physical}.
The simulator obeys physical laws by construction, while a video model turns the simulated motion into photorealistic frames.
However, most of these pipelines treat the video model as a mere renderer: the whole frame is conditioned on a rendering of the simulation, so every motion in the video must come from the simulator.
As a result, they can only generate phenomena their simulator models, and anything else in the scene, such as humans or complex interactions, cannot be handled.
They are also tailored to specific scenarios, and many expect forces, initial velocities, material parameters, or object masks as input~\cite{liu2024physgen,chen2025physgen3d,wang2026physctrl,liu2026realwonder}.
Recent agentic pipelines infer these quantities from the image and revise them from the simulated outcome~\cite{omahony2025vdaworld,li2026physagent}, but they still attempt to simulate the entire event.
As a consequence, simulation-grounded methods are typically evaluated on curated scenes that fit their simulator~\cite{chen2025physgen3d,kim20263dphysvideo,li2026physagent}, and are not compared with video models on standard physics benchmarks~\cite{motamed2026generative,tragoudaras2025evaluating}.

We observe that simulators and video models fail in complementary ways~\cite{tragoudaras2025evaluating}.
Simulators are accurate for passive objects under the laws of physics, and naturally preserve object identity, appearance, and shape. On the other hand, video models have learned from data a broad range of dynamics that are hard to model explicitly, such as human and animal movement. We therefore let the two \emph{share} the modeling of scene dynamics: the simulator determines the motion of the objects it models reliably, and the video model completes the rest of the scene around them.

We present \textbf{\paper}, a training-free framework that applies this principle to
turn a single image and a text prompt into a physically grounded video
(\cref{fig:teaser}). Instead of constraining the full frame, \paper anchors
only the simulated objects to their trajectories and keeps the rest of the
scene flexible. To this end, the frozen video model is conditioned on a
rendering of the simulated objects only during the early denoising
steps. This fixes object movement and leaves the model free to generate
what the simulation does not contain.

A VLM agent decides what to simulate: it selects the objects whose motion the
simulator resolves reliably, adds objects that the prompt implies but the
image does not show, estimates their materials, and replaces whatever acts on
them, such as a hand, with forces. It then inspects the reconstruction and
the simulated rollout and corrects its estimates. When no part of the event
benefits from simulation, \paper reduces to its base video model with the
agent's enhanced prompt, so a single pipeline handles every input.

Since \paper requires no inputs beyond an image and a text prompt, and produces a video for every scene, we can evaluate it on the complete physics benchmark Morpheus~\cite{tragoudaras2025evaluating} and directly compare results with video models. Existing simulation-grounded pipelines, in contrast, often require user-specified materials or forces
and frequently fail on unseen scenes (up to $36\%$ in Morpheus). \paper raises the average score of its base video model from $0.750$ to $0.811$ without a single failed run, and achieves the best average score among both recent video generation models and simulation-grounded pipelines.

Morpheus, however, consists mostly of controlled experiments that a simulator covers well.
Standard physics benchmarks measure whether the predicted dynamics are correct, but rarely require a video to combine accurate physics with elements that cannot be simulated.
We therefore introduce \bench, a benchmark of $55$ scenes in which a physical event involves elements that are impossible or costly to simulate, such as human hands, vegetation, mirror reflections, and light (examples in \cref{fig:qualitative} and \cref{fig:supp:benchmark}). Each scene provides only an image and a prompt that describes how the event is triggered, not its outcome, so it tests whether a model can predict the physical outcome rather than follow a description of it.
Succeeding on \bench thus requires both accurate physical prediction, which video models alone lack, and the flexibility to generate what the simulator cannot, which existing simulation-grounded pipelines lack. \paper improves over its base video model (from $3.41$ to $3.81$ on a 1--5 scale) and outperforms both state-of-the-art open-source video models and simulation-grounded pipelines. In summary, our contributions are:

\begin{itemize}

    \item An \textbf{agentic orchestration} scheme in which a VLM agent decides which part of the event to simulate, including objects implied by the prompt but absent from the input frame, and corrects its estimates through feedback loops over reconstruction and simulation.
    \item A suite of \textbf{simulation-ready reconstruction} tools, combining perception models and optimization algorithms to allow the agent to reconstruct simulation-ready scenes.
    \item A \textbf{two-phase conditioning} method, which anchors simulated objects to their simulated trajectories while leaving the rest of the scene free to evolve and preserves the style and composition of the first frame. 
    \item \textbf{\bench}, a benchmark of physical events and their interaction with elements beyond the scope of a classical simulator, on which success requires both physical accuracy and generative flexibility.
\end{itemize}

The agentic orchestration, the reconstruction tools, and the two-phase conditioning together constitute \textbf{\paper}, a training-free method in which a physics simulator and a frozen video model share the dynamics of a scene: the simulator governs the objects it models reliably and the video model generates everything else, extending simulation-grounded generation beyond the simulator's scope from only an image and a text prompt.
\section{Related Work}
\label{sec:related}

\begin{table}[t]
\centering
\tablefont
\setlength{\tabcolsep}{2.5pt}
\begin{tabular}{@{}lccccc@{}}
\toprule
Method &
\shortstack{Training-\\free} &
\shortstack{Image +\\text only} &
\shortstack{Agentic\\loop} &
\shortstack{Inferred\\objects} &
\shortstack{Non-sim.\\dynamics} \\
\midrule
PhysCtrl~\cite{wang2026physctrl}                                   & \xmark & \xmark & \xmark & \xmark & \xmark \\
RealWonder~\cite{liu2026realwonder}                                & \xmark & \xmark & \xmark & \xmark & \xmark \\
PhysGen3D~\cite{chen2025physgen3d}                                 & \cmark & \xmark & \xmark & \xmark & \xmark \\
PhysOmni~\cite{zhang2026physomniphysicsgroundedmultiobjectscene}   & \cmark & \xmark & \xmark & \xmark & \xmark \\
PSIVG~\cite{foo2026physical}                                       & \cmark & \cmark$^*$ & \xmark & \cmark$^*$ & \xmark \\
PhysAgent~\cite{li2026physagent}                                   & \cmark & \cmark & \cmark & \xmark & \xmark \\
VDAWorld~\cite{omahony2025vdaworld}                                & \cmark & \cmark & \cmark & \xmark & \xmark \\
\midrule
\paper                                                             & \cmark & \cmark & \cmark & \cmark & \cmark \\
\bottomrule
\end{tabular}
\caption{\textbf{Comparison with simulation-grounded video generation methods.}
\emph{Image + text only}: no user-specified forces, masks, or material parameters are required.
\emph{Agentic loop}: a VLM iteratively revises the simulation set-up from observed reconstruction or simulation outcomes.
\emph{Inferred objects}: objects implied by the prompt but absent from the input frame can be simulated.
\emph{Non-sim.\ dynamics}: the video model may generate major motion beyond the simulated objects.
$^*$Text-to-video.}
\label{tab:comparison}
\end{table}

\paragraph{Physical Plausibility of Video Models}
Large-scale video diffusion models~\cite{blattmann2023svd,yang2025cogvideox,kong2024hunyuanvideo,wan2025wan,agarwal2025cosmos,agarwal2026cosmos,minimaxh3} produce highly realistic clips and have been proposed as general-purpose world simulators~\cite{agarwal2025cosmos,agarwal2026cosmos,wiedemer2025video}, yet their dynamics frequently violate physical laws~\cite{motamed2026generative,tragoudaras2025evaluating,kang2024far}.
One line of work improves physics within the model itself, by post-training on simulated or curated data~\cite{li2025pisa,wang2025wisa,ji2025physmaster,shen2026phantom} or by learning to follow physical control signals such as force prompts~\cite{gillman2025force,gillman2026goalforce}.
Another line keeps the generator frozen and adds explicit reasoning at inference time: LLMs or VLMs plan layouts, trajectories, or keyframes that guide generation~\cite{lian2024lvd,yang2025vlipp,zhuang2026causalmotion,feng2026newton}, or iteratively rewrite the prompt based on detected physical inconsistencies~\cite{xue2025phyt2v,liu2025bootstrapping}.
In all of these, the dynamics are still produced or approximated by a learned model.
\paper instead delegates the dynamics of passive objects to a classical simulator and leaves the remaining dynamics to a frozen video model, MiniMax-H3~\cite{minimaxh3}, which is conditioned only on the motion of simulated objects.

\paragraph{Simulation-Grounded Video Generation}
Coupling a physics engine with a generative model makes the dynamics physically correct by construction.
Early works animate reconstructed 3D representations with continuum simulation~\cite{xie2024physgaussian,zhang2024physdreamer,liu2025physflow} or warp the diffusion process with simulated flow~\cite{savantaira2024motioncraft}.
PhysGen~\cite{liu2024physgen} simulates 2D rigid bodies from a single image and refines the rendering with a diffusion model; follow-ups extend this to 3D rigid and continuum materials~\cite{tan2026physmotion,chen2025physgen3d,kim20263dphysvideo}, multi-object scenes~\cite{zhang2026physomniphysicsgroundedmultiobjectscene,zhang2026tourphysics}, fluids~\cite{huang2026fluidgenzero}, learned dynamics~\cite{wang2026physctrl}, and interaction~\cite{li2025wonderplay, liu2026realwonder}.
PSIVG~\cite{foo2026physical} re-simulates a template video produced by the generator, and text-to-video methods script scenes from scratch in Blender~\cite{lv2023gpt4motion,li2026videococo}.
These pipelines take forces, materials, or masks from the user~\cite{liu2024physgen,chen2025physgen3d,wang2026physctrl,liu2026realwonder, zhang2026physomniphysicsgroundedmultiobjectscene} or infer them in a single pass~\cite{liu2024physgen,liu2025physflow,le2025pixie,zhang2026physomniphysicsgroundedmultiobjectscene,kim20263dphysvideo}, simulate only the objects reconstructed from the first frame, and most use the video model just as a renderer. These methods usually condition on the full simulated frame, therefore suppressing motion absent from the simulation.
\paper instead simulates only what the simulator resolves reliably, leaves the remaining dynamics to the video model, and has an agent infer all physical quantities from the image and prompt (\cref{tab:comparison}).

\paragraph{Motion-Controlled Video Generation}
A complementary line of work steers pretrained video models with explicit motion signals, such as drag points and object trajectories~\cite{yin2023dragnuwa,wang2024motionctrl,zhang2025tora}, sparse or dense motion tracks~\cite{geng2025motionprompting}, or noise warped by optical flow~\cite{burgert2025gowiththeflow}. Time-to-Move~\cite{singer2026timetomove} injects a crude reference animation without training by denoising a masked region on a different schedule than the rest of the frame.
Unified frameworks such as VACE~\cite{jiang2025vace} accept spatially masked control videos, so that only selected regions are constrained while the rest is generated freely. 
\paper uses a two-phase conditioning that constrains only the motion of the simulated objects, so the video model remains free to generate everything the simulator does not model. Recent video models such as MiniMax-H3~\cite{minimaxh3} and Cosmos3~\cite{agarwal2026cosmos} directly accept motion control signals, which makes them suitable for simulation-grounded generation.

\paragraph{VLM Agents for Physical Simulation}
VLMs increasingly act as agents that compose tools~\cite{gupta2023visprog,suris2023vipergpt} and refine their outputs from feedback~\cite{madaan2023selfrefine,ma2024eureka}; since their intuitive physics is limited~\cite{chow2025physbench}, several works ground their reasoning in a simulator~\cite{liu2023mindseye,cherian2026llmphy}.
Recent works have also explored the use of VLMs to control simulation-grounded video generation. VDAWorld~\cite{omahony2025vdaworld} writes a simulation and uses the rendering as the prediction, while PhysAgent~\cite{li2026physagent} iteratively refines a rigid-body program and conditions a video model on its optical flow.
\paper shares the closed-loop design, but focuses on balancing simulation and generation rather than only refining the simulation itself. Our approach allows the pipeline to generate accurate dynamics without sacrificing the diversity of the video model.

\paragraph{Physics Benchmarks for Video Generation}
Most benchmarks rate the physical commonsense of generated videos with VLM-based or human judgments~\cite{bansal2025videophy,bansal2025videophy2,meng2024phygenbench,gu2026phyworldbench,li2025worldmodelbench,zheng2025vbench2}.
Physics-IQ~\cite{motamed2026generative,radsch2026physicsiqverified} instead compares generated continuations against real recordings of physical experiments, while RigidBench~\cite{jain2026rigidbench} compares against simulated reference rollouts. Morpheus~\cite{tragoudaras2025evaluating} and WorldBench~\cite{upadhyay2026worldbench} study the generated physical properties of videos, such as adherence to physical laws and underlying physical parameters, but are limited to simple controlled experiments. Moreover, several benchmarks prompt the model with a description of how the event unfolds, often including its outcome~\cite{bansal2025videophy2,gu2026phyworldbench,tragoudaras2025evaluating}, and therefore partly measure instruction following rather than the ability to predict the event, while others deliberately withhold it~\cite{motamed2026generative,meng2024phygenbench,jain2026rigidbench}. Our new benchmark \bench focuses on the intersection between physics and real-life interactions, requiring both accurate physical evolution and generative flexibility. Following the latter group, its prompts describe only what triggers each event, not how it unfolds.

\section{Method}
\label{sec:method}

\begin{figure*}[t]
\centering
\includegraphics[width=\linewidth]{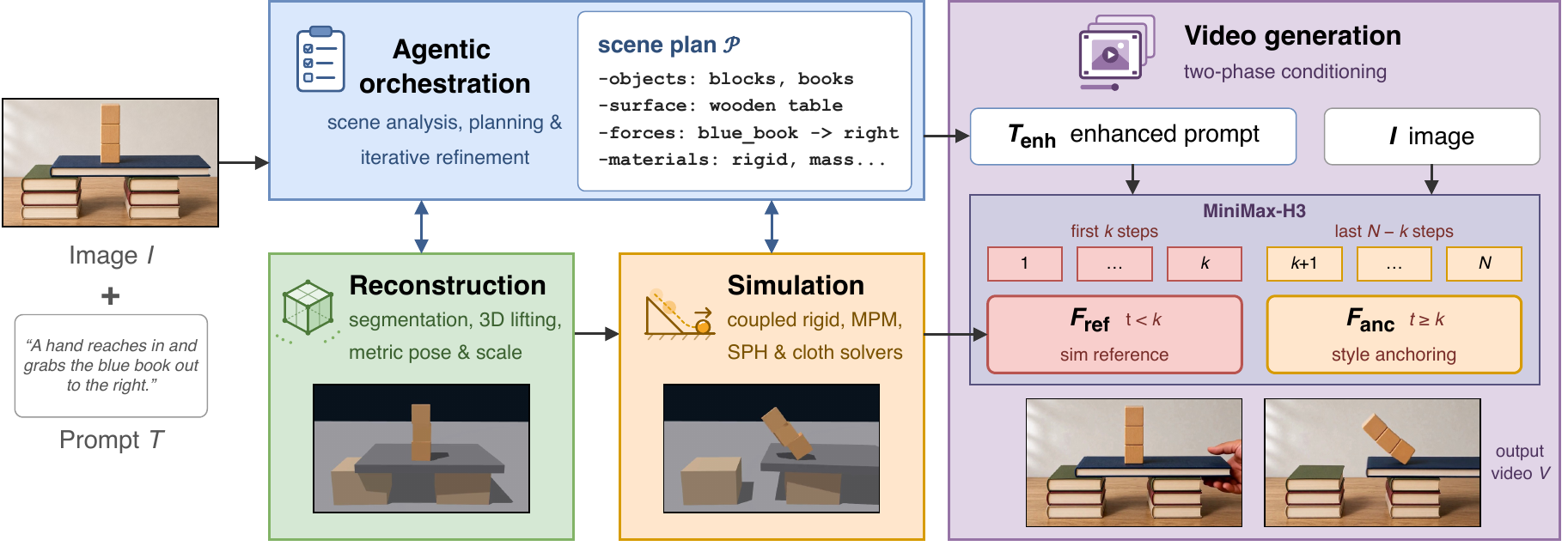}
\caption{\textbf{Overview of \paper.}
 Given an image $I$ and a text prompt $T$, a VLM
agent writes a scene plan $\mathcal{P}$: it decides which objects to simulate,
assigns their materials and the forces that trigger the event, and writes an
enhanced prompt $T_\text{enh}$ (\cref{sec:method:plan}). A sequence of tools executes the plan: the
selected objects are reconstructed in 3D, simulated, and rendered into a
control video (\cref{sec:method:sim}). The agent inspects the reconstruction and the simulation and
corrects the plan until it accepts the result (\cref{sec:method:loops}). The frozen video model then denoises in two phases: in the first $k$ steps, the reference branch
$F_\text{ref}$ follows the control video to fix the motion of the simulated
objects; in the remaining $N-k$ steps, the anchor branch $F_\text{anc}$ pins
the video to the input image and preserves its appearance (\cref{sec:method:gen}).}
\label{fig:pipeline}
\end{figure*}

\subsection{Overview}
\label{sec:method:overview}

Given a single image $I$ and a prompt $T$ describing an event, our goal is to generate a video $V$ of a physically plausible evolution of the scene.
\paper shares the dynamics between a classical physics simulator and a frozen video model: the simulator determines the motion of a set of objects that it models reliably, and the video model generates the rest of the scene around them.
A VLM agent connects the two (\cref{fig:pipeline}).
Its state is a structured \emph{scene plan} $\mathcal{P}$, which includes descriptions of the objects to reconstruct and simulate, their materials and physical properties, as well as the forces that trigger the event (\cref{sec:method:plan}).
The agent uses tools to execute the plan: reconstruction and simulation of the objects (\cref{sec:method:sim}), followed by simulation-conditioned video generation (\cref{sec:method:gen}).
The agent observes the intermediate results and iterates over the plan until a satisfactory result is achieved (\cref{sec:method:loops}). Details about the scene plan and the reconstruction tools can be found in \cref{sec:supp}.

\subsection{Scene Reasoning and Planning}
\label{sec:method:plan}

The agent receives the image and the prompt and returns an initial plan $\mathcal{P}$ of the pipeline. The goal is to decide the set of objects $\mathcal{S}$ to simulate and to design forces that emulate the remaining interactions, yielding the input for the initial reconstruction, which is then refined iteratively.

\paragraph{Scene Understanding and Task Breakdown}
Before committing to any simulation, the agent reasons about the scene and writes a detailed description of the video: the chronological sequence of events implied by the prompt, the expected behavior of each participant, and the camera motion.
This description serves as the enhanced video prompt $T_{\mathrm{enh}}$ (\cref{sec:method:gen}), irrespective of how much of the scene is eventually simulated.
Based on it, the agent divides the scene.
Passive objects whose motion follows from gravity, contact, and applied forces are selected to form the set $\mathcal{S}$.
Animated entities, such as people, animals, and powered machines, the objects they carry or guide, and phenomena outside the simulator's scope, such as fire, smoke, or optical effects, are left to the video model rather than being forced into the simulator.
When these elements directly influence the dynamics of a passive object, \eg, by a push or a flick, the agent reproduces their effect by a force, while the element itself is still generated by the video model.
If no element of the scene benefits from simulation, the pipeline proceeds directly to generation.

\paragraph{Inferred Objects and Physical Attributes}
For objects implied by the prompt but absent from the image, the agent designs \emph{inferred objects} and adds them to $\mathcal{S}$ as primitives with a size and a set of initial conditions. For visible objects, the plan provides a name that serves as a segmentation query and specifies whether to reconstruct the geometry or fit a shape primitive. For all objects in $\mathcal{S}$, a material and its physical parameters are specified. Finally, input forces target objects with a magnitude, duration, and direction, the latter expressed semantically. 

\subsection{Reconstruction and Simulation}
\label{sec:method:sim}
\label{sec:method:recon}

We reconstruct a metric 3D scene of the objects in $\mathcal{S}$ from the image (\cref{sec:supp:recon}).
Visible objects are segmented by an open-vocabulary model queried with their names and lifted to a watertight mesh by an image-to-3D model. A monocular geometry model provides metric depth and the ground plane, which defines gravity.
Because independently reconstructed objects are inconsistent in pose and scale, and size errors directly cause interpenetration, all objects are jointly refined against their masks and the metric depth. The support states and relations defined by the agent are used to iteratively optimize the scene until stability is achieved. The scene is then simulated in a gravity-aligned frame with coupled solvers: rigid bodies, MPM for elastic, plastic, and granular materials, SPH for liquids, and PBD for cloth (\cref{sec:supp:sim}).

\paragraph{Control Video}
We use a frozen image model to inpaint the object masks of the original image in order to obtain the inpainted background. The simulated objects are rendered through the camera of the input image at the video model's frame rate, using the inpainted background as a flat backdrop to keep the first frame close to the input image, yielding the control video $V_{\mathrm{sim}}$. 
In addition, we render object depth maps $V_{\mathrm{depth}}$ and segmentation masks $V_{\mathrm{seg}}$, which we use to condition other video models (\cref{sec:exp:other_models}).

\subsection{Agentic Feedback Loop}
\label{sec:method:loops}

The initial plan of the agent is often not accurate enough, leading to incorrect reconstructions or dynamics. We allow the agent to supervise the outcome of the tools and to iteratively correct the plan until a satisfactory result is achieved. We divide the feedback into two loops: scene reconstruction and simulation. Each loop provides its own evidence and its own permitted corrections, so that a wrong geometry is never compensated by tuning physics, and vice versa (\cref{sec:supp:loops}). In the \emph{reconstruction loop}, the agent inspects the segmentation, the estimated ground, and the reconstruction rendered over the inpainted background, and may rename, add, or remove objects, correct gravity, or change an object's geometric representation. In the \emph{simulation loop}, it is shown frames of the rendered rollout with per-object motion diagnostics, checks them against the description it wrote, which also covers the elements left to the video model, and may correct materials, fixedness, forces, and inferred objects. 

\subsection{Two-Phase Video Conditioning}
\label{sec:method:gen}

We design our flexible simulation conditioning based on the MiniMax-H3~\cite{minimaxh3} architecture. This model contains two denoising transformers, which share architecture and latent space, but are optimized for different conditioning goals: the reference branch $F_{\mathrm{ref}}$ is adapted for video, audio, and image references, and the anchor branch $F_{\mathrm{anc}}$ for fixing the first and last frames. 

In order to condition motion without degrading appearance while keeping the initial frame fixed, we design a two-phase denoising scheme. We provide the control video $V_{\mathrm{sim}}$ only in the first $k$ denoising steps through $F_{\mathrm{ref}}$, and then switch to $F_{\mathrm{anc}}$ to pin the input frame and the original style. At denoising step $t \in \{0, \dots, N-1\}$, the denoiser is
\begin{equation}
F_t =
\begin{cases}
F_{\mathrm{ref}}(T_\mathrm{enh}, I, V_\mathrm{sim}) & \text{if } t < k, \\
F_{\mathrm{anc}}(T_\mathrm{enh}, I)    & \text{if } t \ge k.
\end{cases}
\end{equation}
Compared to popular control approaches such as Wan2.2-VACE~\cite{wan2025wan} and Cosmos3-Transfer~\cite{agarwal2026cosmos}, our conditioning is much more flexible at generating elements not present in the control video. While these approaches excel at precisely following motion, they lack the flexibility needed for this task (\cref{sec:exp:other_models}).

\subsection{The \bench Benchmark}
\label{sec:method:benchmark}

Simulation-grounded methods are usually evaluated on scenes that fit the simulator's capabilities, while standard physics benchmarks rarely require a video to combine accurate dynamics with elements outside a simulator's scope.
To evaluate this combination, we construct \bench, a benchmark of 55 image and prompt pairs (\cref{fig:qualitative}). All input images of the dataset as well as additional details can be found in \cref{sec:supp:bench}.
The scenes combine physical events, such as changes in support relations, instabilities and collision chains, with elements that are impossible or costly to simulate, such as human hands and vegetation, as well as visual effects such as light switches, shadows and mirror reflections, and objects hidden in the initial frame.

The trigger of the dynamics in each scene, either passive from the visual composition or external, is described by the text prompt. We intentionally leave the outcome of the scene out of the input description. This way, the benchmark measures the ability of a model to predict physical outcomes rather than its ability to follow a text description. Since video models follow instructions closely, a prompt that states the outcome would largely give the answer away. We design all scenes to have a clear and unique expected outcome, which is used by a VLM judge to evaluate multiple dimensions of the scene.

\section{Experiments}
\label{sec:experiments}

\subsection{Experimental Set-Up}
\label{sec:exp:setup}

We evaluate on Morpheus for physical accuracy and on \bench for flexibility and interactions.
On both, we report benchmark-specific metrics and the failure rate, \ie, the fraction of inputs for which a method returns no usable video. Failed runs receive the lowest score on all metrics.

\paragraph{Morpheus~\cite{tragoudaras2025evaluating}} The benchmark consists of real-world recordings of 17 physical experiments governed by conservation laws, such as objects falling, colliding and sliding. The dataset provides the complete sequences and two different text prompts for each sequence. We use the first frame and the plain prompt for each sequence, and run five repetitions per sequence. We evaluate the videos using the standard metrics from the original paper: physical and dynamical scores and the discard rate, which we combine with the failed runs for a joint failure rate.

\paragraph{\bench} We run each model five times on all scenes (\cref{sec:method:benchmark}). We use Qwen3.8-27B~\cite{bai2025qwen3vl} as the VLM judge, which scores each video against the complete description of the scene.
We report three standard metrics on a 1--5 scale~\cite{bansal2025videophy,bansal2025videophy2}: semantic adherence (SA), whether the video follows the prompt and expected outcomes; physical commonsense (PC), whether the resulting event is physically plausible; and visual quality (VQ).

\paragraph{Baselines}
We compare against two groups of methods.
The first consists of state-of-the-art video models in the I2V setting, \ie, conditioned only on the input image and the prompt: Cosmos3-Super~\cite{agarwal2026cosmos}, Wan2.2-VACE~\cite{wan2025wan}, and MiniMax-H3~\cite{minimaxh3}.
The second group consists of simulation-grounded methods, which, like \paper, simulate the scene before generating the video: PhysAgent~\cite{li2026physagent}, PhysOmni~\cite{zhang2026physomniphysicsgroundedmultiobjectscene}, RealWonder~\cite{liu2026realwonder}, and VDAWorld~\cite{omahony2025vdaworld}.
PhysOmni and RealWonder additionally expect user-specified inputs, namely the objects to simulate, their materials, and the initial forces or velocities. On the other hand, PhysAgent and VDAWorld rely on agents for reconstruction and coding, respectively (\cref{tab:comparison}). For a fair comparison, we use the same VLM in all methods. For PhysOmni and RealWonder, we prompt the VLM with the image and the text prompt to estimate the required inputs. For the agentic methods, the VLM agent is used directly with default settings.

\paragraph{Implementation Details}
We use Qwen3.8-27B~\cite{bai2025qwen3vl} as the agent. Objects and the supporting surface are segmented by SAM~3~\cite{carion2025sam3}, prompted with their names, and removed from the image by LaMa~\cite{suvorov2022lama} to obtain the inpainted background.
SAM~3D~\cite{sam3d2025} lifts each segmented object to a mesh, and MoGe-2~\cite{wang2025moge2} predicts metric depth and surface normals.
The scene is simulated in Genesis~\cite{genesis2024}, which provides coupled solvers for different materials.
By default, videos are generated by MiniMax-H3~\cite{minimaxh3} with our conditioning for $k=10$ steps. Additional details are listed in \cref{sec:supp:impl}.

\subsection{Main Results}
\label{sec:exp:main}

\begin{figure*}[t]
\centering
\setlength{\tabcolsep}{0pt}
\setlength{\fboxsep}{0pt}
\renewcommand{\arraystretch}{0}
\def\qw{0.1631\linewidth}
\def\qh{0.0918\linewidth}
\newcommand{\qc}[1]{\raisebox{-.5\height}{#1}}
\newcommand{\qimg}[1]{\qc{\includegraphics[width=\qw,height=\qh]{fig/qualitative/#1.jpg}}}
\newcommand{\qhead}[1]{\fontsize{8}{9.6}\selectfont\rule[-2.9pt]{0pt}{10.4pt}#1}
\newcommand{\qprompt}[1]{\qc{\parbox[b][\qh][c]{\qw}{\centering\fontsize{7}{8.0}\selectfont\itshape ``#1''}}}
\begin{tabular}{@{}c@{\hspace{1pt}}c@{\hspace{3pt}}c@{\hspace{1pt}}c@{\hspace{3pt}}c@{\hspace{1pt}}c@{}}
\multicolumn{1}{c@{\hspace{1pt}}}{\qhead{Input}} & \multicolumn{1}{c@{\hspace{3pt}}}{\qhead{Prompt}} & \multicolumn{2}{c@{\hspace{3pt}}}{\qhead{MiniMax-H3}} & \multicolumn{2}{c}{\qhead{\textbf{Ours}}} \\
\qimg{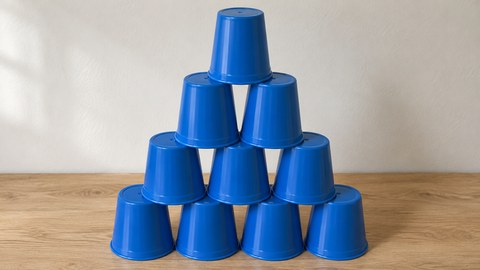} & \qprompt{A hand pulls the rightmost bottom cup out sideways.} & \qimg{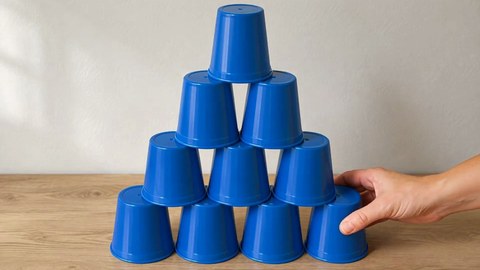} & \qimg{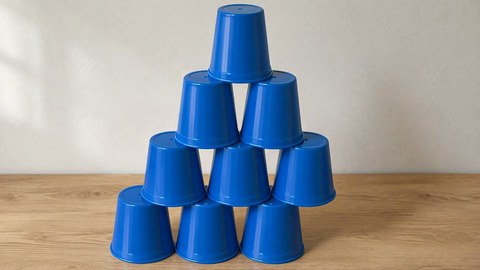} & \qimg{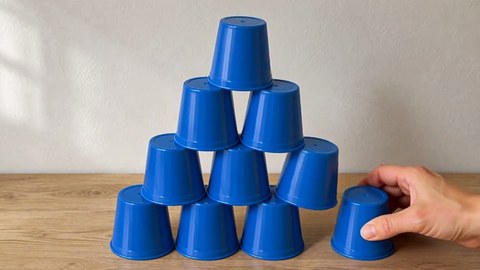} & \qimg{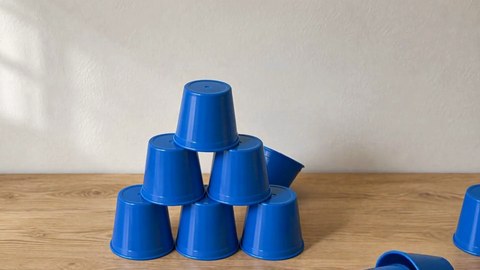} \\\noalign{\vskip 3pt}
\multicolumn{1}{c@{\hspace{1pt}}}{} & \multicolumn{1}{c@{\hspace{3pt}}}{} & \multicolumn{2}{c@{\hspace{3pt}}}{\qhead{Cosmos3-Super}} & \multicolumn{2}{c}{} \\
\qimg{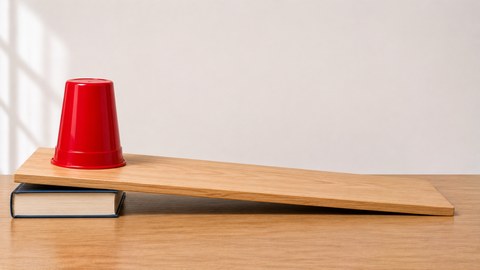} & \qprompt{A ball is hidden under the red cup; a hand lifts the cup.} & \qimg{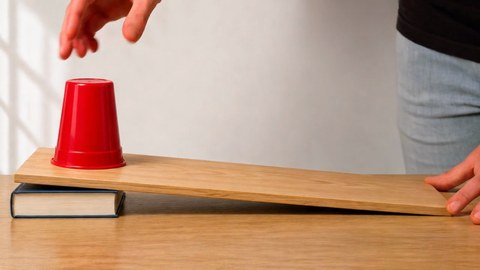} & \qimg{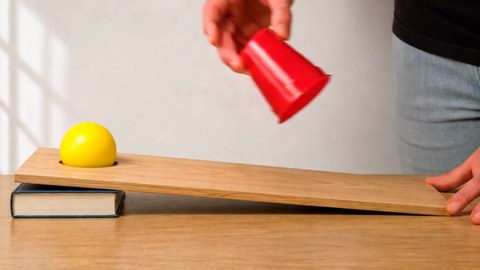} & \qimg{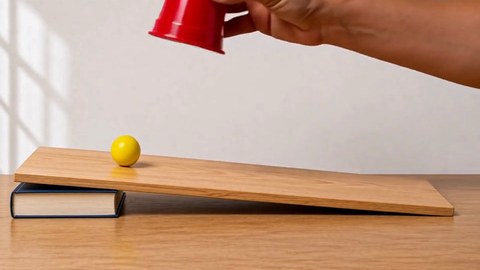} & \qimg{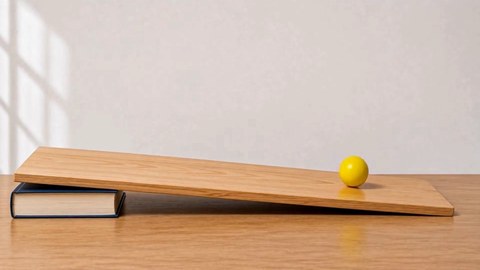} \\\noalign{\vskip 3pt}
\multicolumn{1}{c@{\hspace{1pt}}}{} & \multicolumn{1}{c@{\hspace{3pt}}}{} & \multicolumn{2}{c@{\hspace{3pt}}}{\qhead{Wan2.2-VACE}} & \multicolumn{2}{c}{} \\
\qimg{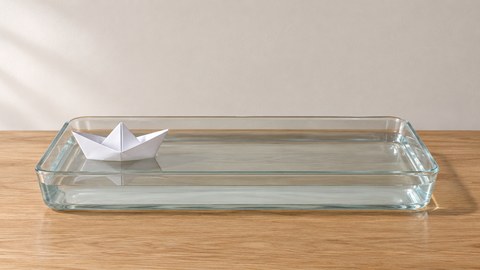} & \qprompt{A hairdryer blows air at the paper boat.} & \qimg{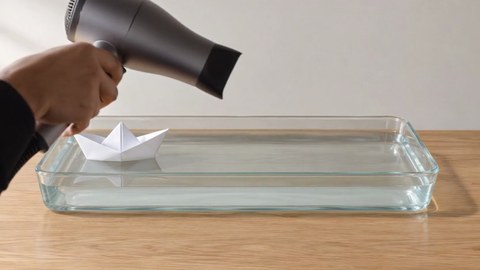} & \qimg{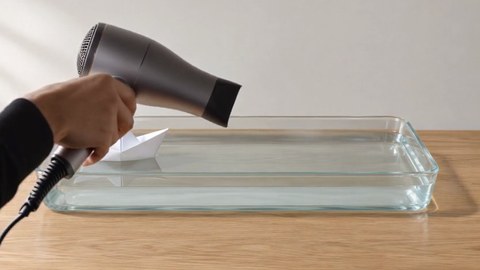} & \qimg{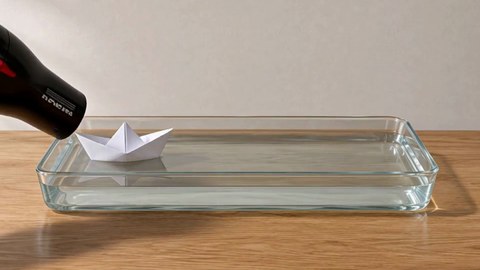} & \qimg{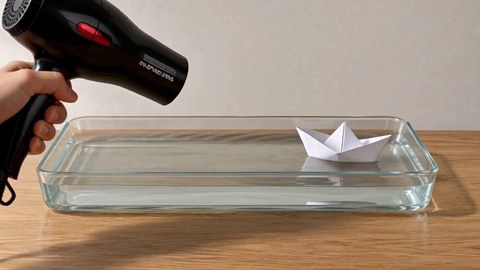} \\\noalign{\vskip 3pt}
\multicolumn{1}{c@{\hspace{1pt}}}{} & \multicolumn{1}{c@{\hspace{3pt}}}{} & \multicolumn{2}{c@{\hspace{3pt}}}{\qhead{PhysAgent}} & \multicolumn{2}{c}{} \\
\qimg{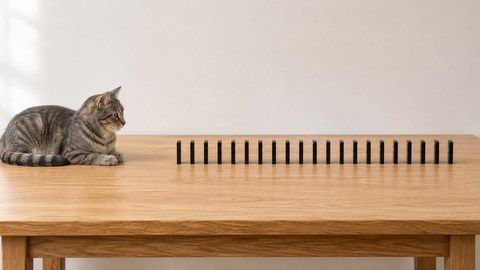} & \qprompt{The cat taps the first domino with its paw.} & \qimg{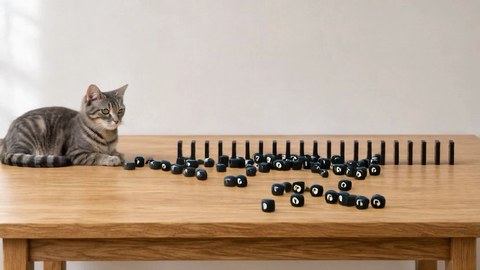} & \qimg{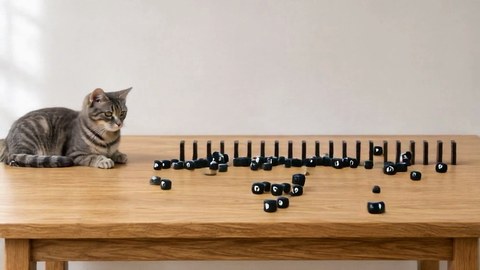} & \qimg{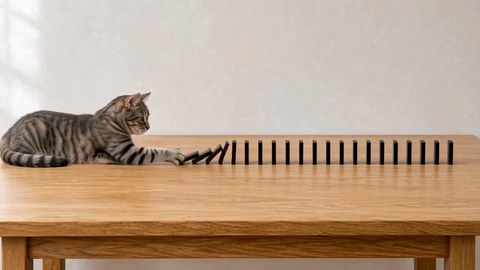} & \qimg{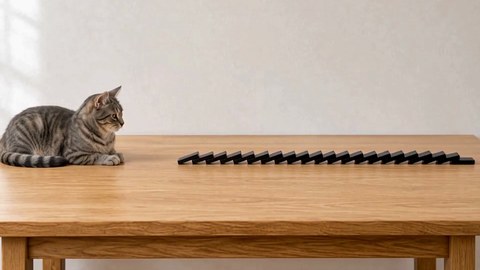} \\\noalign{\vskip 3pt}
\multicolumn{1}{c@{\hspace{1pt}}}{} & \multicolumn{1}{c@{\hspace{3pt}}}{} & \multicolumn{2}{c@{\hspace{3pt}}}{\qhead{RealWonder}} & \multicolumn{2}{c}{} \\
\qimg{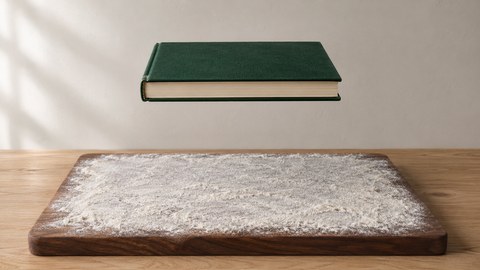} & \qprompt{The book falls flat onto the layer of flour.} & \qimg{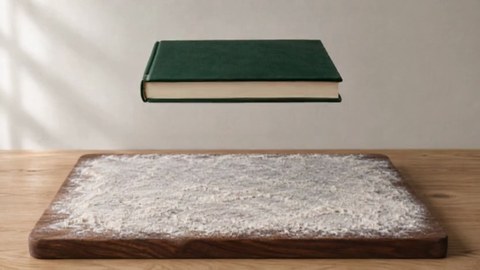} & \qimg{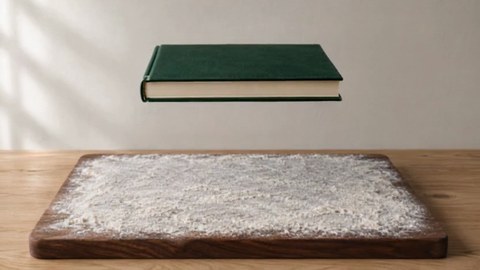} & \qimg{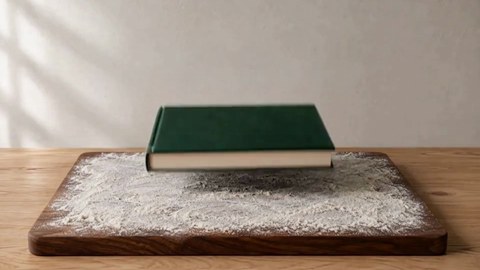} & \qimg{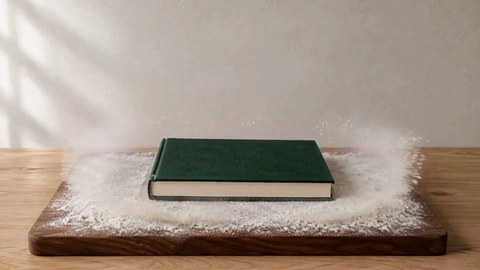} \\\noalign{\vskip 3pt}
\multicolumn{1}{c@{\hspace{1pt}}}{} & \multicolumn{1}{c@{\hspace{3pt}}}{} & \multicolumn{2}{c@{\hspace{3pt}}}{\qhead{VDAWorld}} & \multicolumn{2}{c}{} \\
\qimg{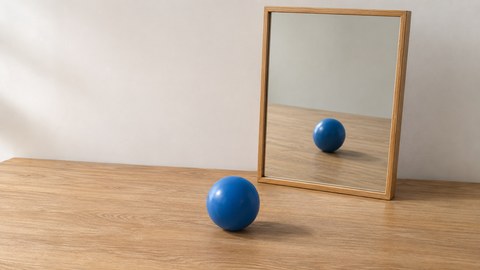} & \qprompt{A red ball rolls in and hits the blue ball in front of a mirror.} & \qimg{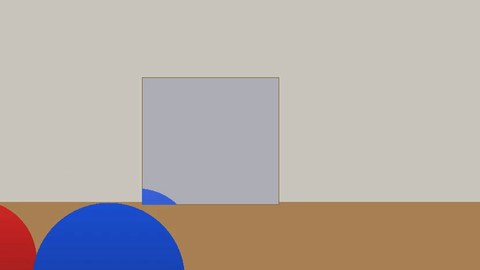} & \qimg{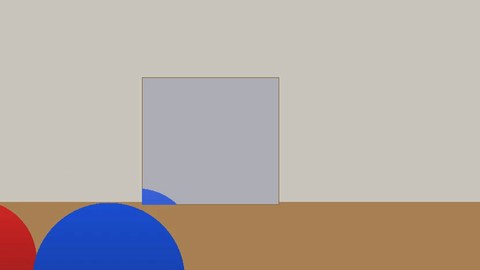} & \qimg{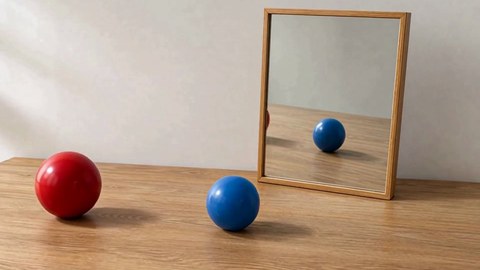} & \qimg{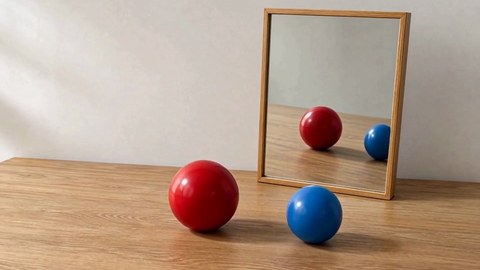} \\\noalign{\vskip 3pt}
\multicolumn{1}{c@{\hspace{1pt}}}{} & \multicolumn{1}{c@{\hspace{3pt}}}{} & \multicolumn{2}{c@{\hspace{3pt}}}{\qhead{PhysOmni}} & \multicolumn{2}{c}{} \\
\qimg{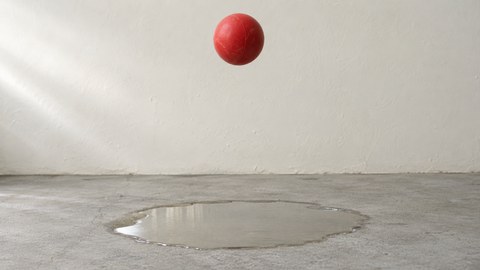} & \qprompt{The red ball falls into the puddle.} & \qimg{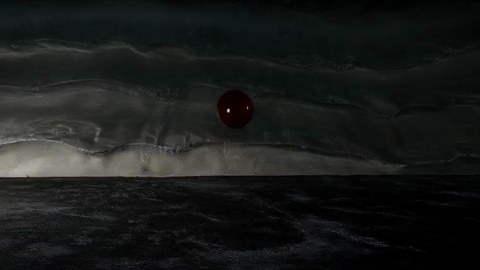} & \qimg{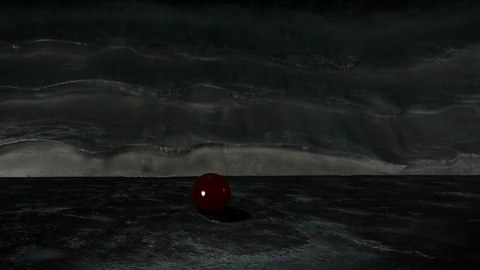} & \qimg{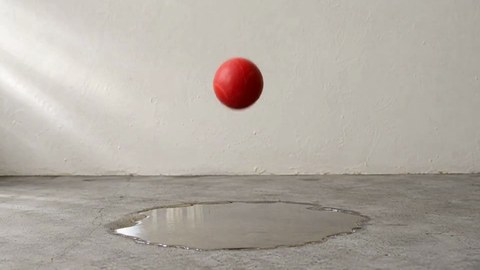} & \qimg{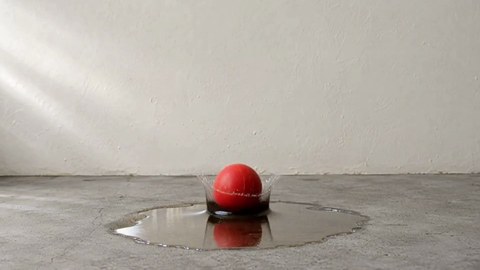} \\
\end{tabular}
\caption{\textbf{Qualitative comparison on \bench.}
Each row shows one scene: the input image and simplified prompt, and frames of the videos generated by baselines and by \paper. Video models alone can generate external elements such as the hand and the hairdryer, but not the physical outcome of the event: no cup falls from the pyramid, the revealed ball does not roll down the ramp, and the boat does not move. Simulation-grounded baselines have to simulate the entire scene and produce implausible motion or lose the appearance of the input image.
\paper simulates only the elements that a physics simulator models precisely, anchors them to their simulated motion, and lets the video model generate the rest.}
\label{fig:qualitative}
\end{figure*}

\paragraph{Qualitative Results} \cref{fig:qualitative} shows examples comparing recent video models and simulation-grounded methods with our pipeline on \bench. Video models lack physical understanding and fail to generate the consequences of the input triggers, missing, \eg, the effects of support relations and wind. Simulation-grounded methods lack stability and often fail on scene reconstruction. 

\begin{table}[t]
\centering
\tablefont
\setlength{\tabcolsep}{3pt}
\begin{tabular}{@{}lcccc@{}}
\toprule
Method & \shortstack{Physical$\uparrow$} & \shortstack{Dynamical$\uparrow$} & \shortstack{Average$\uparrow$} & \shortstack{Failure (\%) $\downarrow$} \\
\midrule
\multicolumn{5}{@{}l}{\emph{Video generation models}} \\
Cosmos3-Super~\cite{agarwal2026cosmos}                           & 0.727 & 0.660 & 0.693 & \textbf{0.0} \\
Wan2.2-VACE~\cite{wan2025wan}                                    & 0.675 & 0.706 & 0.690 & 5.1 \\
MiniMax-H3~\cite{minimaxh3}                                      & 0.686 & \underline{0.814} & \underline{0.750} & 2.0 \\
\midrule
\multicolumn{5}{@{}l}{\emph{Simulation-grounded models}} \\
PhysAgent~\cite{li2026physagent}                                 & 0.504 & 0.344 & 0.424 & 35.9 \\
RealWonder~\cite{liu2026realwonder}                              & \textbf{0.762} & 0.404 & 0.583 & 5.1 \\
PhysOmni~\cite{zhang2026physomniphysicsgroundedmultiobjectscene} & 0.561 & 0.159 & 0.360 & 30.8 \\
VDAWorld~\cite{omahony2025vdaworld}                              & 0.675 & 0.344 & 0.509 & 28.2 \\
\textbf{\paper\ (Ours)}                                          & \underline{0.747}  & \textbf{0.875} & \textbf{0.811} & \textbf{0.0} \\
\bottomrule
\end{tabular}
\caption{\textbf{Results on Morpheus}~\cite{tragoudaras2025evaluating}.
Failure rate combines Morpheus discard criteria and failed runs. Inputs beyond the image and the prompt required by RealWonder and PhysOmni are estimated with a VLM (\cref{sec:exp:setup}).}
\label{tab:morpheus}
\end{table}

\begin{table}[t]
\centering
\tablefont
\setlength{\tabcolsep}{3pt}
\begin{tabular}{@{}lccccc@{}}
\toprule
Method & SA $\uparrow$ & PC $\uparrow$ & VQ $\uparrow$ & Avg $\uparrow$ & Failure (\%) $\downarrow$ \\
\midrule
\multicolumn{6}{@{}l}{\emph{Video generation models}} \\
Cosmos3-Super~\cite{agarwal2026cosmos}                           & 2.33 & 3.60 & \underline{3.98} & 3.30 & -- \\
Wan2.2-VACE~\cite{wan2025wan}                                    & 2.36 & 3.39 & 3.94 & 3.23 & -- \\
MiniMax-H3~\cite{minimaxh3}                                      & \underline{2.60} & \underline{3.63} & \underline{3.98} & \underline{3.41} & -- \\
\midrule
\multicolumn{6}{@{}l}{\emph{Simulation-grounded models}} \\
PhysAgent~\cite{li2026physagent}                                 & 1.44 & 1.59 & 2.11 & 1.71 & 49.3 \\
RealWonder~\cite{liu2026realwonder}                              & 1.70 & 2.05 & 3.00 & 2.25 & \underline{8.4} \\
PhysOmni~\cite{zhang2026physomniphysicsgroundedmultiobjectscene} & 1.51 & 2.09 & 2.33 & 1.98 & 19.6 \\
VDAWorld~\cite{omahony2025vdaworld}                              & 1.35 & 1.67 & 1.45 & 1.49 & 59.6 \\
\textbf{\paper\ (Ours)}                                          & \textbf{3.67} & \textbf{3.75} & \textbf{4.00} & \textbf{3.81} & \textbf{0.0} \\
\bottomrule
\end{tabular}
\caption{\textbf{Results on \bench}. VLM judge metrics:
SA: semantic adherence, PC: physical commonsense, VQ: visual quality, each on a 1--5 scale. Inputs beyond the image and the prompt required by RealWonder and PhysOmni are estimated with a VLM (\cref{sec:exp:setup}).}
\label{tab:custom}
\end{table}

\paragraph{Results on Morpheus} 
\cref{tab:morpheus} reports the results on Morpheus. Video generation models obtain low physical scores overall; Cosmos3-Super is the strongest among them, and \paper still surpasses it while also improving the dynamical score of its base model by a large margin.
Simulation-grounded baselines suffer from high failure rates, since many inputs fall outside the scenarios they were designed for. When failed runs are excluded (\cref{sec:supp:morpheus_valid}), their physical scores are competitive, but this alone is not enough: their dynamical scores remain far below those of video models. The two metrics have to be read together, as a nearly static video trivially respects conservation laws while showing none of the expected dynamics.
\paper is the only method that scores high on both, obtaining the best dynamical and average scores with a physical score on par with the best simulation-grounded baseline (RealWonder $0.762$, \paper $0.747$), and without a single failed run.

\paragraph{Results on \bench}
\cref{tab:custom} reports the results on \bench. Video generation models excel at visual quality and obtain reasonable physical commonsense scores, but their semantic adherence is low: while the videos look plausible, the outcomes of the initial trigger are often not present. 
Simulation-grounded baselines fail on a large fraction of the scenes, which contain elements beyond the scope of their simulators, and their averages are poor on all three metrics.
\paper achieves the best balance. Compared to the strongest baseline, it obtains the highest semantic adherence by a wide margin ($+1.07$) and the highest physical commonsense ($+0.12$), while preserving visual quality ($+0.02$). 

\subsection{Other Video Models}

\label{sec:exp:other_models}

\begin{table}[t]
\centering
\tablefont
\setlength{\tabcolsep}{5pt}
\begin{tabular}{@{}lcccc@{}}
\toprule
Method & \shortstack{SA\\$\uparrow$} & \shortstack{PC\\$\uparrow$} & \shortstack{VQ\\$\uparrow$} & \shortstack{Avg\\$\uparrow$} \\
\midrule
Wan2.2-VACE~\cite{wan2025wan}         & 2.36 & 3.39 & 3.94 & 3.23 \\
\quad + segmentation                    & \underline{3.45} & 3.31 & 3.80 & \underline{3.52} \\
\quad + depth                    & 3.16 & 3.25 & 3.76 & 3.39 \\
\midrule
Cosmos3-Transfer~\cite{agarwal2026cosmos} & 2.33 & 3.60 & \underline{3.98} & 3.30 \\
\quad + segmentation                      & 3.13 & 3.33 & 3.73 & 3.39 \\
\quad + depth                    & 2.84 & 3.11 & 3.75 & 3.23 \\
\midrule
MiniMax-H3~\cite{minimaxh3}      & 2.60 & \underline{3.63} & \underline{3.98} & 3.41 \\
\quad + two-phase cond. (\textbf{\paper})                & \textbf{3.67} & \textbf{3.75} & \textbf{4.00} & \textbf{3.81} \\
\bottomrule
\end{tabular}
\caption{\textbf{Conditioning other video models on \bench}. Wan2.2-VACE and Cosmos3-Transfer are conditioned through their control methods by using segmentation masks or depth maps.
Without our MiniMax-H3-specific two-phase conditioning, video models are not able to benefit from simulations. }
\label{tab:other_models}
\end{table}

As the agent, reconstruction, and simulation are independent of the video model, we test whether the simulation can benefit other video models. \cref{tab:other_models} applies it to Wan2.2-VACE and Cosmos3-Transfer, which do not support our two-phase conditioning and are instead conditioned through depth maps or segmentation masks. In both cases, SA increases substantially, but PC and VQ consistently degrade due to the lack of flexibility, so the overall gains remain limited.

\subsection{Ablations}
\label{sec:exp:ablation}

\begin{table}[t]
\centering
\tablefont
\setlength{\tabcolsep}{5pt}
\begin{tabular}{@{}lcccc@{}}
\toprule
Method & \shortstack{SA$ \uparrow$} & \shortstack{PC$ \uparrow$} & \shortstack{VQ$ \uparrow$} & \shortstack{Avg$ \uparrow$} \\
\midrule
MiniMax-H3~\cite{minimaxh3} (base) & 2.60 & 3.63 & 3.98 & 3.41 \\
\midrule
w/o enhanced prompt         & 3.21 & 3.47 & 3.67 & 3.45 \\
w/o feedback loops        & \textbf{3.76} & 3.55 & 3.95 & 3.75 \\
w/o two-phase conditioning  & \underline{3.69} & 3.59 & 3.98 & 3.75 \\
\textbf{\paper\ (Ours)}            & 3.67 & \textbf{3.75} & \textbf{4.00} & \textbf{3.81} \\
\bottomrule
\end{tabular}
\caption{\textbf{Ablations on \bench}.
Each row removes one component from the full pipeline.
\emph{w/o enhanced prompt}: using the original text prompt instead of the enhanced version.
\emph{w/o feedback loops}: initial plan executed without feedback iterations (\cref{sec:method:loops}).
\emph{w/o two-phase conditioning}: video generated using default conditioning reference (\cref{sec:method:gen}).
}
\label{tab:ablation}
\end{table}

We ablate elements of \paper. \cref{tab:ablation} shows the results for the base model, the ablated components, and the complete set-up that comprises \paper.

\emph{w/o enhanced prompt}: the video model is conditioned on the original text prompt. Although the simulation still improves SA, both PC and VQ fall below the base model. We hypothesize that a prompt inconsistent with the simulation causes the textual and visual conditions to compete, resulting in implausible physics and lower visual quality. Best results are achieved when visual and text descriptions match.

\emph{w/o feedback loops}: we remove the iterative agentic feedback. One-shot estimation of scene composition and physical parameters is challenging, as agents have little awareness of the physical environment used for the simulation. While SA remains high, PC is strongly affected, scoring under the original model. Examples of the iterative plan refinement can be found in \cref{sec:supp:loops}.

\emph{w/o two-phase conditioning}: we replace our conditioning with the default for MiniMax-H3, corresponding to $k=20$. The results mostly affect PC: while outputs are strongly pinned to the simulation, the model is more constrained in the additional elements that can be added. This can lead to objects that move without visible triggers, degrading the physical plausibility. By conditioning only the early steps, our scheme constrains the motion of the simulated objects while leaving room for the video model to add further elements, which keeps the scene physically coherent.

\paragraph{Limitations}
The scope of the conditioning of \paper is limited by the simulator. Phenomena that the simulator does not model, such as magnetism or thermodynamics in our case, are left to the video model, whose accuracy on them is not guaranteed. In addition, the simulation depends on a correct reconstruction of the scene. Perception and reconstruction tools might fail on challenging inputs. Our agentic supervision and iterative optimization pipeline corrects many of these errors. Also, since \paper is training-free and the tools can easily be exchanged, it can adopt newer perception models, simulators, and agents over time.

\section{Conclusion}
\label{sec:conclusion}

There is a gap between general-purpose video models and simulation-grounded pipelines. While video models can depict almost any scene, the dynamics they produce often violate basic physics. On the other hand, simulation-grounded pipelines obey physical laws, but they are limited to what their simulator models, so they lack flexibility for generating diverse interactions. We propose \paper, a training-free framework that lies between the two. For any input, an agent decides which parts of the scene to simulate, orchestrating its simulation and iteratively optimizing it. Our conditioning method based on MiniMax-H3 anchors only the simulated objects to their trajectories without damaging appearance, so the frozen video model generates everything the simulator does not cover. \paper needs only an image and a text prompt, which allows a direct comparison with both families of methods. On both Morpheus and \bench, our new benchmark focused on interactions between physics and general dynamics, \paper improves over its base video model and outperforms both video generation models and simulation-grounded baselines. These results suggest that simulators and video models can be treated as complementary rather than competing sources of dynamics.

\section*{Acknowledgments}

AK acknowledges support via his Emmy Noether Research Group funded by the
  German Research Foundation (DFG) under grant number 468670075. This research was funded
  by the Deutsche Forschungsgemeinschaft (DFG, German Research Foundation) under grant
  number 539134284, through EFRE (FEIH\_2698644) and the state of Baden-W\"urttemberg.

\par\vspace{2.5mm}
{\centering
\raisebox{-.5\height}{\includegraphics[height=7.5mm]{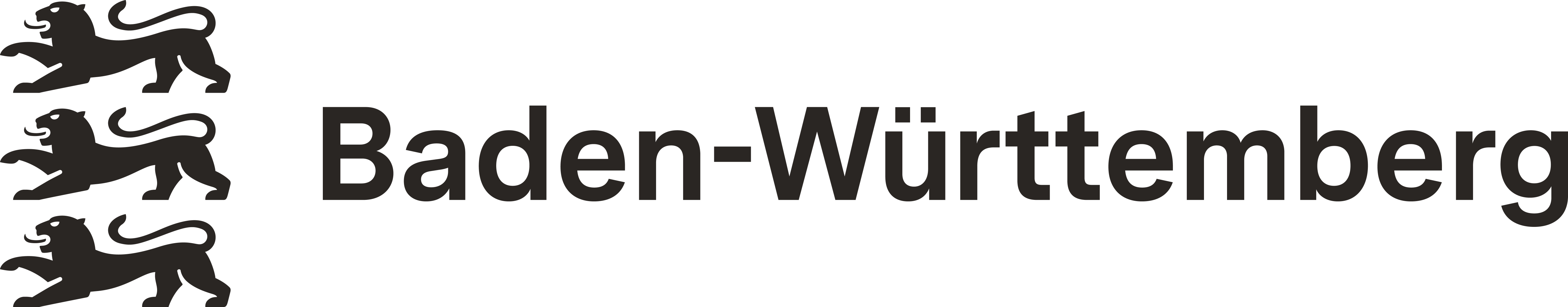}}\hspace{6mm}%
\raisebox{-.5\height}{\includegraphics[height=6.5mm]{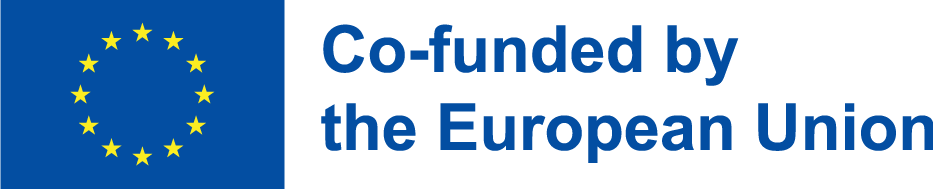}}\par}
{
    \small
    \bibliographystyle{ieeenat_fullname}
    \bibliography{main}

\begin{thebibliography}{74}
\providecommand{\natexlab}[1]{#1}
\providecommand{\url}[1]{\texttt{#1}}
\expandafter\ifx\csname urlstyle\endcsname\relax
  \providecommand{\doi}[1]{doi: #1}\else
  \providecommand{\doi}{doi: \begingroup \urlstyle{rm}\Url}\fi

\bibitem[Agarwal et~al.(2025)Agarwal, Ali, Bala, Balaji, Barker, Cai,
  Chattopadhyay, Chen, Cui, Ding, et~al.]{agarwal2025cosmos}
Niket Agarwal, Arslan Ali, Maciej Bala, Yogesh Balaji, Erik Barker, Tiffany
  Cai, Prithvijit Chattopadhyay, Yongxin Chen, Yin Cui, Yifan Ding, et~al.
\newblock Cosmos world foundation model platform for physical {AI}.
\newblock \emph{arXiv preprint arXiv:2501.03575}, 2025.

\bibitem[Agarwal et~al.(2026)Agarwal, Ali, Allen, Antolini, Aubame, Azzolini,
  Bai, Bala, Balaji, Bapst, et~al.]{agarwal2026cosmos}
Niket Agarwal, Arslan Ali, Jon Allen, Martin Antolini, Adeline Aubame, Alisson
  Azzolini, Junjie Bai, Maciej Bala, Yogesh Balaji, Josh Bapst, et~al.
\newblock Cosmos 3: Omnimodal world models for physical {AI}.
\newblock \emph{arXiv preprint arXiv:2606.02800}, 2026.

\bibitem[Bai et~al.(2025)Bai, Cai, Chen, Chen, Chen, et~al.]{bai2025qwen3vl}
Shuai Bai, Yuxuan Cai, Ruizhe Chen, Keqin Chen, Xionghui Chen, et~al.
\newblock {Qwen3-VL} technical report.
\newblock \emph{arXiv preprint arXiv:2511.21631}, 2025.

\bibitem[Bansal et~al.(2025{\natexlab{a}})Bansal, Lin, Xie, Zong, Yarom,
  Bitton, Jiang, Sun, Chang, and Grover]{bansal2025videophy}
Hritik Bansal, Zongyu Lin, Tianyi Xie, Zeshun Zong, Michal Yarom, Yonatan
  Bitton, Chenfanfu Jiang, Yizhou Sun, Kai-Wei Chang, and Aditya Grover.
\newblock {VideoPhy}: Evaluating physical commonsense for video generation.
\newblock In \emph{International Conference on Learning Representations}, pages
  102075--102121, 2025{\natexlab{a}}.

\bibitem[Bansal et~al.(2025{\natexlab{b}})Bansal, Peng, Bitton, Goldenberg,
  Grover, and Chang]{bansal2025videophy2}
Hritik Bansal, Clark Peng, Yonatan Bitton, Roman Goldenberg, Aditya Grover, and
  Kai-Wei Chang.
\newblock {VideoPhy-2}: A challenging action-centric physical commonsense
  evaluation in video generation.
\newblock \emph{arXiv preprint arXiv:2503.06800}, 2025{\natexlab{b}}.

\bibitem[Begiristain et~al.(2026)Begiristain, Dünkel, and
  Kortylewski]{begiristain2026cronosbenchmarkingcounterfactualphysical}
León Begiristain, Olaf Dünkel, and Adam Kortylewski.
\newblock {CRONOS}: Benchmarking counterfactual physical consistency in video
  models.
\newblock \emph{arXiv preprint arXiv:2605.23699}, 2026.

\bibitem[Blattmann et~al.(2023)Blattmann, Dockhorn, Kulal, Mendelevitch,
  Kilian, Lorenz, Levi, English, Voleti, Letts, et~al.]{blattmann2023svd}
Andreas Blattmann, Tim Dockhorn, Sumith Kulal, Daniel Mendelevitch, Maciej
  Kilian, Dominik Lorenz, Yam Levi, Zion English, Vikram Voleti, Adam Letts,
  et~al.
\newblock Stable video diffusion: Scaling latent video diffusion models to
  large datasets.
\newblock \emph{arXiv preprint arXiv:2311.15127}, 2023.

\bibitem[Burgert et~al.(2025)Burgert, Xu, Xian, Pilarski, Clausen, He, Ma,
  Deng, Li, Mousavi, Ryoo, Debevec, and Yu]{burgert2025gowiththeflow}
Ryan Burgert, Yuancheng Xu, Wenqi Xian, Oliver Pilarski, Pascal Clausen,
  Mingming He, Li Ma, Yitong Deng, Lingxiao Li, Mohsen Mousavi, Michael Ryoo,
  Paul Debevec, and Ning Yu.
\newblock {Go-with-the-Flow}: Motion-controllable video diffusion models using
  real-time warped noise.
\newblock In \emph{CVPR}, 2025.

\bibitem[Carion et~al.(2025)Carion, Gustafson, Hu, Debnath, Hu,
  et~al.]{carion2025sam3}
Nicolas Carion, Laura Gustafson, Yuan-Ting Hu, Shoubhik Debnath, Ronghang Hu,
  et~al.
\newblock {SAM 3}: Segment anything with concepts.
\newblock \emph{arXiv preprint arXiv:2511.16719}, 2025.

\bibitem[Chen et~al.(2025)Chen, Jiang, Liu, Gupta, Li, Zhao, and
  Wang]{chen2025physgen3d}
Boyuan Chen, Hanxiao Jiang, Shaowei Liu, Saurabh Gupta, Yunzhu Li, Hao Zhao,
  and Shenlong Wang.
\newblock {PhysGen3D}: Crafting a miniature interactive world from a single
  image.
\newblock In \emph{2025 IEEE/CVF Conference on Computer Vision and Pattern
  Recognition (CVPR)}, pages 6178--6189. IEEE, 2025.

\bibitem[Cherian et~al.(2026)Cherian, Corcodel, Jain, and
  Romeres]{cherian2026llmphy}
Anoop Cherian, Radu Corcodel, Siddarth Jain, and Diego Romeres.
\newblock {LLMPhy}: Parameter-identifiable physical reasoning combining large
  language models and physics engines.
\newblock In \emph{AISTATS}, 2026.

\bibitem[Chow et~al.(2025)Chow, Mao, Li, Seita, Guizilini, and
  Wang]{chow2025physbench}
Wei Chow, Jiageng Mao, Boyi Li, Daniel Seita, Vitor Guizilini, and Yue Wang.
\newblock {PhysBench}: Benchmarking and enhancing vision-language models for
  physical world understanding.
\newblock In \emph{ICLR}, 2025.

\bibitem[Feng et~al.(2026)Feng, Wang, Xu, Qian, Wang, Hou, Liu, Sun,
  et~al.]{feng2026newton}
Yuxiang Feng, Juncheng Wang, Chao Xu, Yijie Qian, Huihan Wang, Wenlong Hou,
  Yang Liu, Baigui Sun, et~al.
\newblock {NEWTON}: Agentic planning for physically grounded video generation.
\newblock \emph{arXiv preprint arXiv:2605.18396}, 2026.

\bibitem[Foo et~al.(2026)Foo, Huang, Lattas, Moschoglou, Beeler, and
  Theobalt]{foo2026physical}
Lin~Geng Foo, Mark~He Huang, Alexandros Lattas, Stylianos Moschoglou, Thabo
  Beeler, and Christian Theobalt.
\newblock Physical simulator in-the-loop video generation.
\newblock In \emph{Proceedings of the IEEE/CVF Conference on Computer Vision
  and Pattern Recognition}, pages 4301--4311, 2026.

\bibitem[{Genesis Authors}(2024)]{genesis2024}
{Genesis Authors}.
\newblock Genesis: A generative and universal physics engine for robotics and
  beyond.
\newblock \url{https://github.com/Genesis-Embodied-AI/Genesis}, 2024.

\bibitem[Geng et~al.(2025)Geng, Herrmann, Hur, Cole, Zhang, Pfaff,
  Lopez-Guevara, Doersch, Aytar, Rubinstein, Sun, Wang, Owens, and
  Sun]{geng2025motionprompting}
Daniel Geng, Charles Herrmann, Junhwa Hur, Forrester Cole, Serena Zhang, Tobias
  Pfaff, Tatiana Lopez-Guevara, Carl Doersch, Yusuf Aytar, Michael Rubinstein,
  Chen Sun, Oliver Wang, Andrew Owens, and Deqing Sun.
\newblock Motion prompting: Controlling video generation with motion
  trajectories.
\newblock In \emph{CVPR}, 2025.

\bibitem[Gillman et~al.(2025)Gillman, Herrmann, Freeman, Aggarwal, Luo, Sun,
  and Sun]{gillman2025force}
Nate Gillman, Charles Herrmann, Michael Freeman, Daksh Aggarwal, Evan Luo,
  Deqing Sun, and Chen Sun.
\newblock Force prompting: Video generation models can learn and generalize
  physics-based control signals.
\newblock In \emph{NeurIPS}, 2025.

\bibitem[Gillman et~al.(2026)Gillman, Zhou, Tang, Luo, Chakravarthy, Aggarwal,
  Freeman, Herrmann, et~al.]{gillman2026goalforce}
Nate Gillman, Yinghua Zhou, Zitian Tang, Evan Luo, Arjan Chakravarthy, Daksh
  Aggarwal, Michael Freeman, Charles Herrmann, et~al.
\newblock Goal force: Teaching video models to accomplish physics-conditioned
  goals.
\newblock In \emph{CVPR}, 2026.

\bibitem[Gu et~al.(2026)Gu, Liu, Zeng, Nagarajan, Zhu,
  et~al.]{gu2026phyworldbench}
Jing Gu, Xian Liu, Yu Zeng, Ashwin Nagarajan, Fangrui Zhu, et~al.
\newblock {PhyWorldBench}: A comprehensive evaluation of physical realism in
  text-to-video models.
\newblock In \emph{ICLR}, 2026.

\bibitem[Gupta and Kembhavi(2023)]{gupta2023visprog}
Tanmay Gupta and Aniruddha Kembhavi.
\newblock Visual programming: Compositional visual reasoning without training.
\newblock In \emph{CVPR}, 2023.

\bibitem[Huang et~al.(2026)Huang, Liu, You, Martin, Zou, and
  Chen]{huang2026fluidgenzero}
Hong Huang, Yuqiu Liu, Chenyu You, Daniel Martin, Chuhang Zou, and Wuyang Chen.
\newblock {Fluid-Gen-Zero}: Grounding pretrained video generators in physics
  without training.
\newblock \emph{arXiv preprint arXiv:2610.10984}, 2026.

\bibitem[Jain and Wu(2026)]{jain2026rigidbench}
Swarnim Jain and Shangzhe Wu.
\newblock {RigidBench}: Evaluating rigid-body physics in video generation
  models.
\newblock \emph{arXiv preprint arXiv:2608.15555}, 2026.

\bibitem[Ji et~al.(2025)Ji, Chen, Tao, Wan, and Zhao]{ji2025physmaster}
Sihui Ji, Xi Chen, Xin Tao, Pengfei Wan, and Hengshuang Zhao.
\newblock {PhysMaster}: Mastering physical representation for video generation
  via reinforcement learning.
\newblock \emph{arXiv preprint arXiv:2510.13809}, 2025.

\bibitem[Jiang et~al.(2025)Jiang, Han, Mao, Zhang, Pan, and Liu]{jiang2025vace}
Zeyinzi Jiang, Zhen Han, Chaojie Mao, Jingfeng Zhang, Yulin Pan, and Yu Liu.
\newblock {VACE}: All-in-one video creation and editing.
\newblock In \emph{ICCV}, pages 17191--17202, 2025.

\bibitem[Kang et~al.(2025)Kang, Yue, Lu, Lin, Zhao, Wang, Huang, and
  Feng]{kang2024far}
Bingyi Kang, Yang Yue, Rui Lu, Zhijie Lin, Yang Zhao, Kaixin Wang, Gao Huang,
  and Jiashi Feng.
\newblock How far is video generation from world model: A physical law
  perspective.
\newblock In \emph{International Conference on Machine Learning (ICML)}, 2025.

\bibitem[Kim et~al.(2026)Kim, Kim, and Kim]{kim20263dphysvideo}
Hwidong Kim, Yunho Kim, and Tae-Kyun Kim.
\newblock {3DPhysVideo}: Consistency-guided flow {SDE} for video generation via
  {3D} scene reconstruction and physical simulation.
\newblock \emph{arXiv preprint arXiv:2605.16795}, 2026.

\bibitem[Kong et~al.(2024)Kong, Tian, Zhang, Min, Dai,
  et~al.]{kong2024hunyuanvideo}
Weijie Kong, Qi Tian, Zijian Zhang, Rox Min, Zuozhuo Dai, et~al.
\newblock {HunyuanVideo}: A systematic framework for large video generative
  models.
\newblock \emph{arXiv preprint arXiv:2412.03603}, 2024.

\bibitem[Le et~al.(2025)Le, Lucas, Wang, Chen, Jayaraman, Eaton, and
  Liu]{le2025pixie}
Long Le, Ryan Lucas, Chen Wang, Chuhao Chen, Dinesh Jayaraman, Eric Eaton, and
  Lingjie Liu.
\newblock {Pixie}: Fast and generalizable supervised learning of {3D} physics
  from pixels.
\newblock \emph{arXiv preprint arXiv:2508.17437}, 2025.

\bibitem[Li et~al.(2025{\natexlab{a}})Li, Michel, Pan, Liu, Roberts, and
  Xie]{li2025pisa}
Chenyu Li, Oscar Michel, Xichen Pan, Sainan Liu, Mike Roberts, and Saining Xie.
\newblock {PISA} experiments: Exploring physics post-training for video
  diffusion models by watching stuff drop.
\newblock \emph{arXiv preprint arXiv:2503.09595}, 2025{\natexlab{a}}.

\bibitem[Li et~al.(2025{\natexlab{b}})Li, Fang, Chen, Yang, Cao,
  et~al.]{li2025worldmodelbench}
Dacheng Li, Yunhao Fang, Yukang Chen, Shuo Yang, Shiyi Cao, et~al.
\newblock {WorldModelBench}: Judging video generation models as world models.
\newblock In \emph{NeurIPS}, 2025{\natexlab{b}}.

\bibitem[Li et~al.(2026{\natexlab{a}})Li, Ren, Ma, Qing, Fang, He, Guo, Wu,
  et~al.]{li2026videococo}
Haodong Li, Tianfei Ren, Xiaoxiao Ma, Chunmei Qing, Zhen Fang, Sipeng He, Ziyu
  Guo, Haoyu Wu, et~al.
\newblock {VideoCoCo}: Code-as-{CoT} for physically-consistent video generation
  via an agentic dual-engine system.
\newblock \emph{arXiv preprint arXiv:2607.27380}, 2026{\natexlab{a}}.

\bibitem[Li et~al.(2026{\natexlab{b}})Li, Hao, Li, Yi, Rosin, and
  Lai]{li2026physagent}
Qirui Li, Jinkun Hao, Yibo Li, Ran Yi, Paul~L Rosin, and Yu-Kun Lai.
\newblock {PhysAgent}: Reflective agentic physics control for physically
  plausible video generation.
\newblock \emph{arXiv preprint arXiv:2607.16355}, 2026{\natexlab{b}}.

\bibitem[Li et~al.(2025{\natexlab{c}})Li, Yu, Liu, Yang, Herrmann, Wetzstein,
  and Wu]{li2025wonderplay}
Zizhang Li, Hong-Xing Yu, Wei Liu, Yin Yang, Charles Herrmann, Gordon
  Wetzstein, and Jiajun Wu.
\newblock {WonderPlay}: Dynamic {3D} scene generation from a single image and
  actions.
\newblock In \emph{2025 IEEE/CVF International Conference on Computer Vision
  (ICCV)}, pages 9080--9090. IEEE, 2025{\natexlab{c}}.

\bibitem[Lian et~al.(2024)Lian, Shi, Yala, Darrell, and Li]{lian2024lvd}
Long Lian, Baifeng Shi, Adam Yala, Trevor Darrell, and Boyi Li.
\newblock {LLM}-grounded video diffusion models.
\newblock In \emph{ICLR}, 2024.

\bibitem[Liu et~al.(2023)Liu, Wei, Gu, Wu, Vosoughi, Cui, Zhou, and
  Dai]{liu2023mindseye}
Ruibo Liu, Jason Wei, Shixiang~Shane Gu, Te-Yen Wu, Soroush Vosoughi, Claire
  Cui, Denny Zhou, and Andrew~M Dai.
\newblock Mind's eye: Grounded language model reasoning through simulation.
\newblock In \emph{ICLR}, 2023.

\bibitem[Liu et~al.(2024)Liu, Ren, Gupta, and Wang]{liu2024physgen}
Shaowei Liu, Zhongzheng Ren, Saurabh Gupta, and Shenlong Wang.
\newblock {PhysGen}: Rigid-body physics-grounded image-to-video generation.
\newblock In \emph{European Conference on Computer Vision}, pages 360--378.
  Springer, 2024.

\bibitem[Liu et~al.(2026)Liu, Chen, Li, Wang, Yu, and Wu]{liu2026realwonder}
Wei Liu, Ziyu Chen, Zizhang Li, Yue Wang, Hong-Xing Yu, and Jiajun Wu.
\newblock {RealWonder: Real-Time Physical Action-Conditioned Video Generation}.
\newblock \emph{arXiv preprint arXiv:2603.05449}, 2026.

\bibitem[Liu et~al.(2025{\natexlab{a}})Liu, Zhao, Wen, Dai, and
  Huang]{liu2025bootstrapping}
Yang Liu, Xilin Zhao, Peisong Wen, Siran Dai, and Qingming Huang.
\newblock Bootstrapping physics-grounded video generation through {VLM}-guided
  iterative self-refinement.
\newblock \emph{arXiv preprint arXiv:2511.20280}, 2025{\natexlab{a}}.

\bibitem[Liu et~al.(2025{\natexlab{b}})Liu, Ye, Luximon, Wan, and
  Zhang]{liu2025physflow}
Zhuoman Liu, Weicai Ye, Yan Luximon, Pengfei Wan, and Di Zhang.
\newblock Unleashing the potential of multi-modal foundation models and video
  diffusion for {4D} dynamic physical scene simulation.
\newblock In \emph{CVPR}, 2025{\natexlab{b}}.

\bibitem[Lv et~al.(2024)Lv, Huang, Yan, Huang, Liu, Liu, Wen, Chen, and
  Chen]{lv2023gpt4motion}
Jiaxi Lv, Yi Huang, Mingfu Yan, Jiancheng Huang, Jianzhuang Liu, Yifan Liu,
  Yafei Wen, Xiaoxin Chen, and Shifeng Chen.
\newblock {GPT4Motion}: Scripting physical motions in text-to-video generation
  via {Blender}-oriented {GPT} planning.
\newblock In \emph{CVPRW}, 2024.

\bibitem[Ma et~al.(2024)Ma, Liang, Wang, Huang, Bastani, Jayaraman, Zhu, Fan,
  and Anandkumar]{ma2024eureka}
Yecheng~Jason Ma, William Liang, Guanzhi Wang, De-An Huang, Osbert Bastani,
  Dinesh Jayaraman, Yuke Zhu, Linxi Fan, and Anima Anandkumar.
\newblock {Eureka}: Human-level reward design via coding large language models.
\newblock In \emph{ICLR}, 2024.

\bibitem[Madaan et~al.(2023)Madaan, Tandon, Gupta, Hallinan, Gao, Wiegreffe,
  Alon, Dziri, Prabhumoye, Yang, et~al.]{madaan2023selfrefine}
Aman Madaan, Niket Tandon, Prakhar Gupta, Skyler Hallinan, Luyu Gao, Sarah
  Wiegreffe, Uri Alon, Nouha Dziri, Shrimai Prabhumoye, Yiming Yang, et~al.
\newblock Self-refine: Iterative refinement with self-feedback.
\newblock In \emph{NeurIPS}, 2023.

\bibitem[Meng et~al.(2024)Meng, Liao, Tan, Shao, Lu, Zhang, Cheng, Li, Qiao,
  and Luo]{meng2024phygenbench}
Fanqing Meng, Jiaqi Liao, Xinyu Tan, Wenqi Shao, Quanfeng Lu, Kaipeng Zhang, Yu
  Cheng, Dianqi Li, Yu Qiao, and Ping Luo.
\newblock Towards world simulator: Crafting physical commonsense-based
  benchmark for video generation.
\newblock \emph{arXiv preprint arXiv:2410.05363}, 2024.

\bibitem[{MiniMax AI}(2026)]{minimaxh3}
{MiniMax AI}.
\newblock {MiniMax H3}: An open-weight, general-purpose, omni-modal generation
  model, 2026.

\bibitem[Motamed et~al.(2026)Motamed, Culp, Swersky, Jaini, and
  Geirhos]{motamed2026generative}
Saman Motamed, Laura Culp, Kevin Swersky, Priyank Jaini, and Robert Geirhos.
\newblock Do generative video models understand physical principles?
\newblock In \emph{2026 IEEE/CVF Winter Conference on Applications of Computer
  Vision (WACV)}, pages 948--958. IEEE, 2026.

\bibitem[O'Mahony et~al.(2025)O'Mahony, Cipolla, and
  Tewari]{omahony2025vdaworld}
Felix O'Mahony, Roberto Cipolla, and Ayush Tewari.
\newblock {VDAWorld: World Modelling via VLM-Directed Abstraction and
  Simulation}.
\newblock \emph{arXiv preprint arXiv:2512.11061}, 2025.

\bibitem[R{\"a}dsch et~al.(2026)R{\"a}dsch, Asano, Kuehne, Bauer, Jaini,
  Geirhos, and L{\"u}th]{radsch2026physicsiqverified}
Tim R{\"a}dsch, Yuki~M Asano, Hilde Kuehne, Stefan Bauer, Priyank Jaini, Robert
  Geirhos, and Carsten~T L{\"u}th.
\newblock {Physics-IQ} verified.
\newblock \emph{arXiv preprint arXiv:2606.18943}, 2026.

\bibitem[{SAM 3D Team} et~al.(2025){SAM 3D Team}, Chen, Chu, Gleize, Liang,
  et~al.]{sam3d2025}
{SAM 3D Team}, Xingyu Chen, Fu-Jen Chu, Pierre Gleize, Kevin~J Liang, et~al.
\newblock {SAM 3D}: {3Dfy} anything in images.
\newblock \emph{arXiv preprint arXiv:2511.16624}, 2025.

\bibitem[Savant~Aira et~al.(2024)Savant~Aira, Montanaro, Aiello, Valsesia, and
  Magli]{savantaira2024motioncraft}
Luca Savant~Aira, Antonio Montanaro, Emanuele Aiello, Diego Valsesia, and
  Enrico Magli.
\newblock {MotionCraft}: Physics-based zero-shot video generation.
\newblock In \emph{NeurIPS}, 2024.

\bibitem[Shen et~al.(2026)Shen, Xiong, Yu, and Lourentzou]{shen2026phantom}
Ying Shen, Jerry Xiong, Tianjiao Yu, and Ismini Lourentzou.
\newblock {Phantom}: Physics-infused video generation via joint modeling of
  visual and latent physical dynamics.
\newblock In \emph{CVPR}, 2026.

\bibitem[Singer et~al.(2026)Singer, Rotstein, Mann, Kimmel, and
  Litany]{singer2026timetomove}
Assaf Singer, Noam Rotstein, Amir Mann, Ron Kimmel, and Or Litany.
\newblock {Time-to-Move}: Training-free motion-controlled video generation via
  dual-clock denoising.
\newblock In \emph{ICLR}, 2026.

\bibitem[Sur{\'\i}s et~al.(2023)Sur{\'\i}s, Menon, and
  Vondrick]{suris2023vipergpt}
D{\'\i}dac Sur{\'\i}s, Sachit Menon, and Carl Vondrick.
\newblock {ViperGPT}: Visual inference via {Python} execution for reasoning.
\newblock In \emph{ICCV}, 2023.

\bibitem[Suvorov et~al.(2022)Suvorov, Logacheva, Mashikhin, Remizova, Ashukha,
  Silvestrov, Kong, Goka, Park, and Lempitsky]{suvorov2022lama}
Roman Suvorov, Elizaveta Logacheva, Anton Mashikhin, Anastasia Remizova,
  Arsenii Ashukha, Aleksei Silvestrov, Naejin Kong, Harshith Goka, Kiwoong
  Park, and Victor Lempitsky.
\newblock Resolution-robust large mask inpainting with {Fourier} convolutions.
\newblock In \emph{WACV}, 2022.

\bibitem[Tan et~al.(2026)Tan, Jiang, Li, Zong, Xie, Yang, and
  Jiang]{tan2026physmotion}
Xiyang Tan, Ying Jiang, Xuan Li, Zeshun Zong, Tianyi Xie, Yin Yang, and
  Chenfanfu Jiang.
\newblock {PhysMotion}: Physics-grounded dynamics from a single image.
\newblock In \emph{2026 International Conference on 3D Vision (3DV)}, pages
  806--818. IEEE, 2026.

\bibitem[Tragoudaras et~al.(2026)Tragoudaras, Zhang, Cherniavskii, Vozikis,
  Nijdam, Prinzhorn, Bodracska, Sebe, Zadaianchuk, and
  Gavves]{tragoudaras2025evaluating}
Antonios Tragoudaras, Chenyu Zhang, Daniil Cherniavskii, Antonios Vozikis,
  Thijmen Nijdam, Derck~WE Prinzhorn, Mark Bodracska, Nicu Sebe, Andrii
  Zadaianchuk, and Efstratios Gavves.
\newblock Evaluating {Newtonian} mechanics in video generative models with real
  physical systems.
\newblock In \emph{International Conference on Machine Learning (ICML)}, 2026.

\bibitem[Upadhyay et~al.(2026)Upadhyay, Zhang, Solomon, Agrawal, Ba, Wong,
  de~Melo, and Kadambi]{upadhyay2026worldbench}
Rishi Upadhyay, Howard Zhang, Jim Solomon, Ayush Agrawal, Yunhao Ba, Alex Wong,
  Celso~M de Melo, and Achuta Kadambi.
\newblock {WorldBench}: Benchmarking physical understanding of world models by
  isolating physics concepts.
\newblock \emph{arXiv preprint arXiv:2601.21282}, 2026.

\bibitem[Wan et~al.(2025)Wan, Wang, Ai, Wen, Mao, Xie, Chen, Yu, Zhao, Yang,
  et~al.]{wan2025wan}
Team Wan, Ang Wang, Baole Ai, Bin Wen, Chaojie Mao, Chen-Wei Xie, Di Chen,
  Feiwu Yu, Haiming Zhao, Jianxiao Yang, et~al.
\newblock {Wan}: Open and advanced large-scale video generative models.
\newblock \emph{arXiv preprint arXiv:2503.20314}, 2025.

\bibitem[Wang et~al.(2025{\natexlab{a}})Wang, Chen, Huang, Dou, Liu, Gu, and
  Liu]{wang2026physctrl}
Chen Wang, Chuhao Chen, Yiming Huang, Zhiyang Dou, Yuan Liu, Jiatao Gu, and
  Lingjie Liu.
\newblock {PhysCtrl}: Generative physics for controllable and physics-grounded
  video generation.
\newblock In \emph{Advances in Neural Information Processing Systems}, pages
  186107--186132. Curran Associates, Inc., 2025{\natexlab{a}}.

\bibitem[Wang et~al.(2025{\natexlab{b}})Wang, Ma, Cao, Zheng, Zhang, Feng, Liu,
  Ma, et~al.]{wang2025wisa}
Jing Wang, Ao Ma, Ke Cao, Jun Zheng, Zhanjie Zhang, Jiasong Feng, Shanyuan Liu,
  Yuhang Ma, et~al.
\newblock {WISA}: World simulator assistant for physics-aware text-to-video
  generation.
\newblock In \emph{NeurIPS}, 2025{\natexlab{b}}.

\bibitem[Wang et~al.(2025{\natexlab{c}})Wang, Xu, Dong, Deng, Xiang, Lv, Sun,
  Tong, and Yang]{wang2025moge2}
Ruicheng Wang, Sicheng Xu, Yue Dong, Yu Deng, Jianfeng Xiang, Zelong Lv,
  Guangzhong Sun, Xin Tong, and Jiaolong Yang.
\newblock {MoGe-2}: Accurate monocular geometry with metric scale and sharp
  details.
\newblock In \emph{NeurIPS}, 2025{\natexlab{c}}.

\bibitem[Wang et~al.(2024)Wang, Yuan, Wang, Li, Chen, Xia, Luo, and
  Shan]{wang2024motionctrl}
Zhouxia Wang, Ziyang Yuan, Xintao Wang, Yaowei Li, Tianshui Chen, Menghan Xia,
  Ping Luo, and Ying Shan.
\newblock {MotionCtrl}: A unified and flexible motion controller for video
  generation.
\newblock In \emph{ACM SIGGRAPH Conference Papers}, 2024.

\bibitem[Wei et~al.(2022)Wei, Liu, Ling, and Su]{wei2022coacd}
Xinyue Wei, Minghua Liu, Zhan Ling, and Hao Su.
\newblock Approximate convex decomposition for {3D} meshes with collision-aware
  concavity and tree search.
\newblock \emph{ACM TOG}, 41\penalty0 (4), 2022.

\bibitem[Wiedemer et~al.(2025)Wiedemer, Li, Vicol, Gu, Matarese, Swersky, Kim,
  Jaini, and Geirhos]{wiedemer2025video}
Thadd{\"a}us Wiedemer, Yuxuan Li, Paul Vicol, Shixiang~Shane Gu, Nick Matarese,
  Kevin Swersky, Been Kim, Priyank Jaini, and Robert Geirhos.
\newblock Video models are zero-shot learners and reasoners.
\newblock \emph{arXiv preprint arXiv:2509.20328}, 2025.

\bibitem[Xie et~al.(2024)Xie, Zong, Qiu, Li, Feng, Yang, and
  Jiang]{xie2024physgaussian}
Tianyi Xie, Zeshun Zong, Yuxing Qiu, Xuan Li, Yutao Feng, Yin Yang, and
  Chenfanfu Jiang.
\newblock {PhysGaussian}: Physics-integrated {3D} {Gaussians} for generative
  dynamics.
\newblock In \emph{CVPR}, 2024.

\bibitem[Xue et~al.(2025)Xue, Yin, Yang, and Gao]{xue2025phyt2v}
Qiyao Xue, Xiangyu Yin, Boyuan Yang, and Wei Gao.
\newblock {PhyT2V}: {LLM}-guided iterative self-refinement for physics-grounded
  text-to-video generation.
\newblock In \emph{CVPR}, 2025.

\bibitem[Yang et~al.(2025{\natexlab{a}})Yang, Li, Zhang, Yin, Bai, Ma, Wang,
  Cai, Wong, Lu, and Jia]{yang2025vlipp}
Xindi Yang, Baolu Li, Yiming Zhang, Zhenfei Yin, Lei Bai, Liqian Ma, Zhiyong
  Wang, Jianfei Cai, Tien-Tsin Wong, Huchuan Lu, and Xu Jia.
\newblock {VLIPP}: Towards physically plausible video generation with vision
  and language informed physical prior.
\newblock In \emph{ICCV}, pages 12360--12370, 2025{\natexlab{a}}.

\bibitem[Yang et~al.(2025{\natexlab{b}})Yang, Teng, Zheng, Ding, Huang, Xu,
  Yang, Hong, Zhang, Feng, et~al.]{yang2025cogvideox}
Zhuoyi Yang, Jiayan Teng, Wendi Zheng, Ming Ding, Shiyu Huang, Jiazheng Xu,
  Yuanming Yang, Wenyi Hong, Xiaohan Zhang, Guanyu Feng, et~al.
\newblock {CogVideoX}: Text-to-video diffusion models with an expert
  transformer.
\newblock In \emph{International Conference on Learning Representations}, pages
  83048--83077, 2025{\natexlab{b}}.

\bibitem[Yin et~al.(2023)Yin, Wu, Liang, Shi, Li, Ming, and
  Duan]{yin2023dragnuwa}
Shengming Yin, Chenfei Wu, Jian Liang, Jie Shi, Houqiang Li, Gong Ming, and Nan
  Duan.
\newblock {DragNUWA}: Fine-grained control in video generation by integrating
  text, image, and trajectory.
\newblock \emph{arXiv preprint arXiv:2308.08089}, 2023.

\bibitem[Zhang et~al.(2024)Zhang, Yu, Wu, Feng, Zheng, Snavely, Wu, and
  Freeman]{zhang2024physdreamer}
Tianyuan Zhang, Hong-Xing Yu, Rundi Wu, Brandon~Y Feng, Changxi Zheng, Noah
  Snavely, Jiajun Wu, and William~T Freeman.
\newblock {PhysDreamer}: Physics-based interaction with {3D} objects via video
  generation.
\newblock In \emph{European Conference on Computer Vision}, pages 388--406.
  Springer, 2024.

\bibitem[Zhang et~al.(2026{\natexlab{a}})Zhang, Chen, Duan, Huang, Zhang, Xu,
  and Li]{zhang2026tourphysics}
Xin Zhang, Yabo Chen, Zixuan Duan, Haibin Huang, Chi Zhang, Feng Xu, and
  Xuelong Li.
\newblock {TourPhysics}: Bringing physics to world models for exploration and
  manipulation from a single image.
\newblock \emph{arXiv preprint arXiv:2609.04911}, 2026{\natexlab{a}}.

\bibitem[Zhang et~al.(2026{\natexlab{b}})Zhang, Chen, Fang, Qu, Huang, Zhang,
  Xu, and Li]{zhang2026physomniphysicsgroundedmultiobjectscene}
Xin Zhang, Yabo Chen, Yijie Fang, Wanying Qu, Haibin Huang, Chi Zhang, Feng Xu,
  and Xuelong Li.
\newblock {PhysOmni}: Physics-grounded multi-object scene generation from a
  single image with real-time interaction.
\newblock In \emph{Proceedings of the 34th ACM International Conference on
  Multimedia}, pages 14896--14905, 2026{\natexlab{b}}.

\bibitem[Zhang et~al.(2025)Zhang, Liao, Li, Dai, Qiu, Zhu, Qin, and
  Wang]{zhang2025tora}
Zhenghao Zhang, Junchao Liao, Menghao Li, Zuozhuo Dai, Bingxue Qiu, Siyu Zhu,
  Long Qin, and Weizhi Wang.
\newblock {Tora}: Trajectory-oriented diffusion transformer for video
  generation.
\newblock In \emph{CVPR}, 2025.

\bibitem[Zheng et~al.(2025)Zheng, Huang, Liu, Zou, He, Zhang,
  et~al.]{zheng2025vbench2}
Dian Zheng, Ziqi Huang, Hongbo Liu, Kai Zou, Yinan He, Fan Zhang, et~al.
\newblock {VBench-2.0}: Advancing video generation benchmark suite for
  intrinsic faithfulness.
\newblock \emph{arXiv preprint arXiv:2503.21755}, 2025.

\bibitem[Zhuang et~al.(2026)Zhuang, Chen, Xue, and
  Wang]{zhuang2026causalmotion}
Sihan Zhuang, Xinyuan Chen, Tianfan Xue, and Yaohui Wang.
\newblock {CausalMotion}: Structured physical reasoning as keyframe and
  trajectory guidance for training-free video generation.
\newblock \emph{arXiv preprint arXiv:2606.14317}, 2026.

\end{thebibliography}
}

\clearpage
\maketitlesupplementary
\appendix

\section{Method Details}
\label{sec:supp}

We provide additional details of our method: the scene plan (\cref{sec:supp:plan}), the reconstruction tools (\cref{sec:supp:recon}), the simulation and the control video (\cref{sec:supp:sim}), the feedback loops (\cref{sec:supp:loops}), the two-phase conditioning (\cref{sec:supp:cond}), and the implementation (\cref{sec:supp:impl}).

\subsection{Scene Plan}
\label{sec:supp:plan}

\paragraph{Schema and validation}
The scene plan $\mathcal{P}$ is a structured document with a fixed schema, which is automatically verified. If an invalid plan is generated, the output of the verification is returned to the agent, which tries again, up to $3$ times.
Besides the simulation inputs described below, the plan carries the enhanced prompt $T_\mathrm{enh}$, which the agent writes before it decides what to simulate (\cref{sec:method:plan}). The agent is told the duration of the simulated clip. It first writes a step-by-step account of the expected event (which object supports which, the trigger, each contact and its consequence, and the end state) and then condenses it into $T_\mathrm{enh}$, in which objects are named by their appearance.

\paragraph{Objects and materials}
For every visible object in $\mathcal{S}$, the plan lists
(i)~a short name that serves as a text query for segmentation and a coarse 2D bounding box,
(ii)~a geometric representation, either a reconstructed mesh or an analytic primitive (sphere, box, or cylinder),
(iii)~a flag marking immovable scene geometry such as ramps, steps, and walls, and
(iv)~a material with its physical parameters.
Rigid bodies carry a mass and a friction coefficient, elastic bodies a Young's modulus and Poisson's ratio, elasto-plastic bodies additionally a yield stress, and granular materials a friction angle; cloth may be pinned along one edge, and liquids carry a single flag that selects a low or a high viscosity.
The plan further names the supporting surface and whether it is level; when no level surface is visible, it provides a semantic gravity direction instead.

\paragraph{Repeated objects}
Scenes with many copies of one object are difficult to plan copy by copy: the agent tends to miss copies, and names that tell them apart by position are poor segmentation queries. The plan therefore lists such a group once, with a generic name, a box around the whole group, and the geometry and material shared by its copies. Only a copy that the prompt singles out, or that a force acts on, is listed separately.

\paragraph{Support relations}
For every object, the plan also states what it rests on, either the supporting surface or another named object, and whether it is at rest in the input image.
Concretely, each object has a state (resting, moving, or airborne), the list of objects or the surface that support it, and the objects it leans on. These relations are not simulation parameters: they are used during reconstruction to bring the scene into a stable initial state (\cref{sec:supp:recon}).

\paragraph{Forces}
Forces are only estimated when the prompt calls for them, in particular to reproduce the effect of an element that is left to the video model, such as a hand that pushes an object.
Each force targets a named object and has a mode (initial velocity, impulse or sustained force), a magnitude, a start time and duration, a direction, and an application point.
Directions are given relative to the image (left, right, up, down, toward or away from the camera, or combinations) or toward another named object; application points are given as the center or one of the faces of the object, so that an off-center push makes the object spin or tip.

\paragraph{Inferred objects}
Like forces, objects that the image does not show are only added when the prompt implies them. Such an object is either outside the scene or inside it but hidden from view.
An object outside the scene is a primitive with a size and an orientation that starts beyond the frame.
For an object inside the scene, the plan names the visible object that hides it and gives its shape, either a copy of a visible object or a primitive with a color. It also gives its placement: inside a container, between two named objects, or behind an object.

\subsection{Scene Reconstruction}
\label{sec:supp:recon}

\paragraph{Segmentation}
Each object is segmented by an open-vocabulary segmentation model, prompted with its name as text.
The box of the plan is not given to the segmentation model as a prompt, since this forces a detection inside the box even when the box is loose. It is instead used to choose among the detections of the text query: detections are assigned to names one-to-one by their overlap with the boxes, and only a name left without a detection is segmented from its box.
A repeated group is segmented with a single query. The agent then inspects the numbered candidates overlaid on the image, rejects wrong ones, adds boxes for missed copies, and states the supports of each copy.
The supporting surface is segmented in the same way, yielding a floor mask.

\paragraph{Inpainted background}
An inpainting model removes all segmented objects from the image, producing the inpainted background.
The object masks are dilated so that contact shadows are removed as well, and only pixels inside the masks are rewritten, so the background is identical to the input image elsewhere.

\paragraph{3D geometry}
Each object represented by a mesh is lifted to a watertight 3D mesh posed in the camera frame by an image-to-3D reconstruction model. Objects represented as primitives, including inferred objects, skip this step and become analytic shapes. Deformable objects are always reconstructed. The mesh of a deformable object or a liquid is filled into a solid volume, which for a liquid sets its initial shape and amount.

\paragraph{Metric depth, ground, and gravity}
A monocular geometry model predicts a metric depth map $D$ and per-pixel surface normals $N$ for the input image.
The reconstructed meshes are aligned to this metric scene with a global scale and translation fitted from per-object correspondences.
The ground normal $\mathbf{n}_g$ is the geometric median of the normals inside the floor mask. Gravity is $-\mathbf{n}_g$ when the plan reports a level supporting surface, and follows the semantic gravity direction otherwise.

\paragraph{Pose and scale refinement}
We refine each object against its mask $M$ and the metric depth $D$.
For a mesh, we first search for the rigid pose that maximizes the agreement between its rendered silhouette and $M$, and then solve for a uniform scale $s$ about the camera center.
Since scaling about the camera center leaves the silhouette unchanged while depth and size scale together, pose and scale decouple exactly.
Primitives have no reliable initial size, so their pose and dimensions are searched jointly: candidates are initialized from back-projected depth points and optimized with an objective that combines a signed-distance fit to these points, a two-sided silhouette overlap, a ground-contact prior, and a size prior, before being polished with the same silhouette objective as the meshes.
All objects are optimized together so that they occlude each other consistently. The copies of a repeated group share a single scale.

\begin{figure}[t]
\centering
\raisebox{-.5\height}{\includegraphics[width=0.56\linewidth]{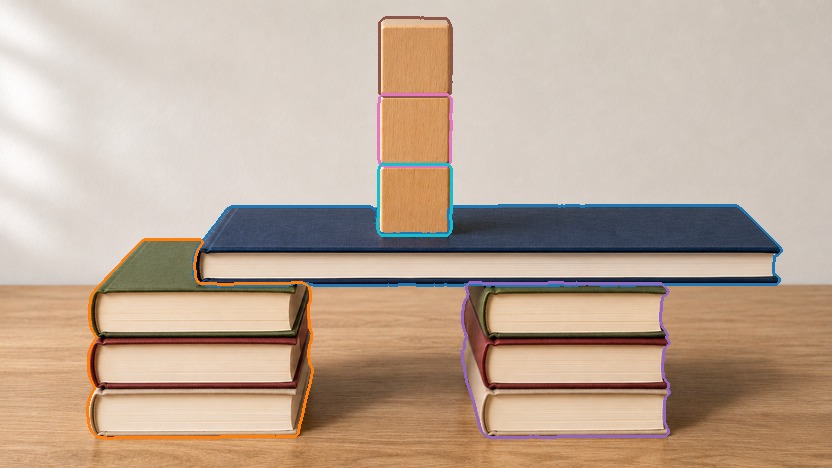}}\hfill
\raisebox{-.5\height}{\includegraphics[width=0.42\linewidth]{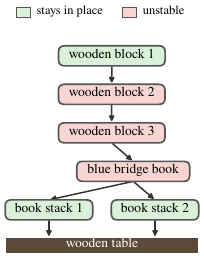}}
\caption{\textbf{Support graph and stability test.} Left: input image with the segmented objects. Right: the support relations of the plan, with an arrow from each object to the object or surface it rests on. The scene is brought into contact level by level from the supporting surface up, and each level is tested in a short rigid-body simulation with the levels below frozen. Objects that do not stay in place (red) are reported to the agent, here 3 of 6.}
\label{fig:supp:support_graph}
\end{figure}

\paragraph{Support and stability}
A reconstruction that matches the image can still be unstable: a few millimeters of interpenetration or a small gap between an object and its support is enough to make a stack burst or collapse in the first simulated frames, before the event of the prompt begins.
We therefore use the support relations of the plan (\cref{sec:supp:plan}) to bring the scene into a stable state.
The relations form a graph that is processed from the ground up (\cref{fig:supp:support_graph}). Every level is dropped in a short rigid-body test with the levels below frozen, and a pose that stays in place is adopted.
Objects hidden in the image (\cref{sec:supp:plan}) are placed in this step against the fitted poses of the visible objects.

\subsection{Physics Simulation and Control Video}
\label{sec:supp:sim}

\paragraph{Solvers}
Rigid bodies are simulated with the rigid-body solver of Genesis~\cite{genesis2024}. Movable meshes collide through a convex decomposition~\cite{wei2022coacd}. Elastic, elasto-plastic, and granular bodies are simulated with MPM, liquids with SPH, and cloth with PBD. 

\paragraph{Grounding forces}
Semantic directions are resolved in an orthonormal basis anchored on gravity: up and down follow gravity, the remaining image-relative directions are horizontal, and a direction toward an object points at its reconstructed center.
Application points are resolved from the object's bounding box into an offset from its center of mass, producing a torque when off-center.

\paragraph{Control video}
The simulation is rendered through the intrinsics of the input camera.
For the control video $V_\mathrm{sim}$, the objects keep their reconstructed colors and are composited over the inpainted background, which is used as a flat backdrop rather than as 3D geometry.
The first frame of $V_\mathrm{sim}$ therefore stays close to the input image, and the regions that no simulated object covers remain static, which leaves them to the video model. From the same rollout we render two further control signals, the per-frame depth of the simulated objects $V_\mathrm{depth}$ and their instance segmentation $V_\mathrm{seg}$, which are used to condition other video models (\cref{sec:supp:cond}).

\subsection{Agentic Feedback Loops}
\label{sec:supp:loops}

\begin{table}[t]
\centering
\tablefont
\begin{tabularx}{\columnwidth}{@{}l>{\raggedright\arraybackslash}X@{}}
\toprule
Observation & Permitted corrections \\
\midrule
\multicolumn{2}{@{}l}{\emph{Reconstruction loop} (re-runs from segmentation to refinement)} \\
Segmentation overlay & rename, add, or remove an object, correct its box \\
Estimated ground region & gravity direction \\
Render over background + silhouette agreement & mesh vs.\ primitive, primitive dimensions \\
Support graph and stability & support relations, hidden objects \\
\midrule
\multicolumn{2}{@{}l}{\emph{Simulation loop} (re-runs simulation and rendering)} \\
Frames + motion diagnostics & materials, fixedness, forces, inferred objects, placement relations \\
\bottomrule
\end{tabularx}
\caption{\textbf{Observations and action space of the agent.}
Each observation is paired with the corrections that address the failures it can reveal; a correction patches the plan and re-runs only the affected stages.}
\label{tab:loops}
\end{table}

\paragraph{Reconstruction loop}
The agent is shown four pieces of evidence, each paired with the corrections that address the failure it reveals (\cref{tab:loops}):
(i)~the segmentation overlay;
(ii)~the estimated ground region;
(iii)~the reconstruction rendered through the input camera over the inpainted background, together with a map of its agreement with the silhouettes;
(iv)~the support graph with the outcome of the stability test of each object.
The evidence is given in this order, and the corrections of each group are described directly below the image that reveals the corresponding failure.

\paragraph{Simulation loop}
The agent is shown frames of the rendered simulation together with per-object diagnostics: whether the object moved, its path length, mean and peak speed, when it stopped, and its on-screen displacement.
The on-screen displacement expresses motion in the same image-relative terms that the agent uses to specify forces (\eg, ``moved left, away from the jar''), which coordinates in the gravity-aligned simulation frame cannot convey.
The diagnostics further list the velocity change that each force produces on its object, the contacts between objects, and the objects that failed the stability test before the simulation (\cref{sec:supp:recon}).
The rollout is compared against the enhanced prompt $T_\mathrm{enh}$ and the step-by-step account of the event that the agent wrote during planning (\cref{sec:supp:plan}), which is used as a checklist.
Besides materials, fixedness, forces, and inferred objects, the agent may add placement relations (\eg, on top of, against, upright, aligned with), which reposition an object before the simulation without re-running the reconstruction.
If the agent finds that the failure lies in the reconstruction, which this loop cannot correct, it can hand the scene back to the reconstruction loop once, with a description of the defect.

\paragraph{Validation, history, and budget}
Every correction is validated before it is applied.
A correction that refers to an unknown object or cannot have an effect is rejected, and a numeric parameter may change by at most a factor of $5$ per round. In every round the agent sees the corrections of the earlier rounds, whether they were applied, and their effect.
Each loop runs for at most $5$ rounds and ends earlier when the agent accepts the result. The state after the last round is verified once more.

\begin{figure*}[t]
\centering
\setlength{\tabcolsep}{0pt}
\renewcommand{\arraystretch}{0}
\def\lw{\dimexpr(\linewidth-30pt)/7\relax}
\providecommand{\limg}[1]{\raisebox{-.5\height}{\includegraphics[width=\lw]{fig/loop_examples/#1.jpg}}}
\providecommand{\lhead}[1]{\fontsize{8}{9.6}\selectfont\rule[-2.9pt]{0pt}{10.4pt}#1}
\providecommand{\llab}[1]{\makebox[12pt][l]{\fontsize{8}{9.6}\selectfont(#1)}}
\begin{tabular}{@{}l@{\hspace{4pt}}c@{\hspace{5pt}}c@{\hspace{1pt}}c@{\hspace{1pt}}c@{\hspace{5pt}}c@{\hspace{1pt}}c@{\hspace{1pt}}c@{}}
& \lhead{Input image} & \multicolumn{3}{c@{\hspace{5pt}}}{\lhead{Inspected by the agent}} & \multicolumn{3}{c}{\lhead{After the correction}} \\
& & \lhead{Segmentation} & \lhead{Reconstruction} & \lhead{Agreement} & \lhead{Segmentation} & \lhead{Reconstruction} & \lhead{Agreement} \\
\llab{a} & \limg{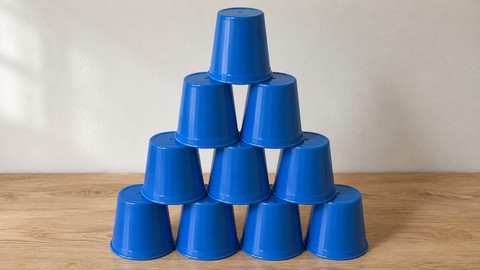} & \limg{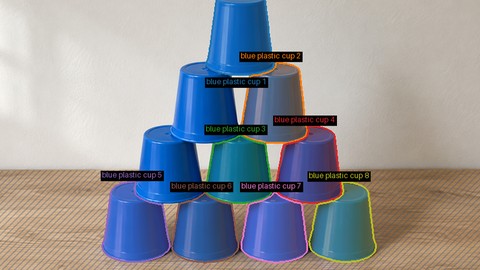} & \limg{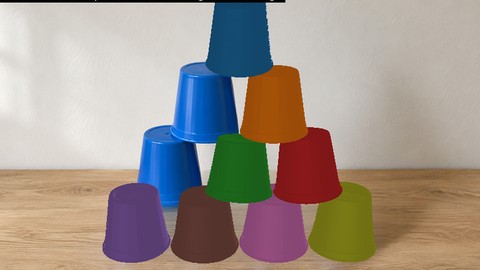} & \limg{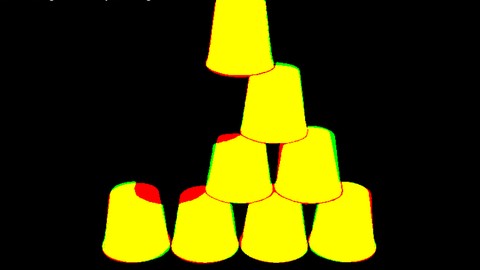} & \limg{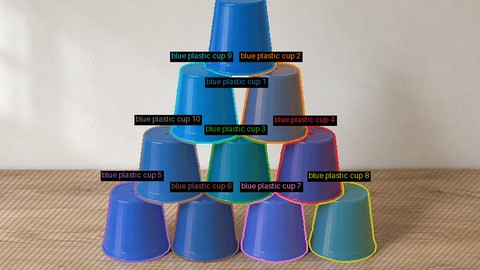} & \limg{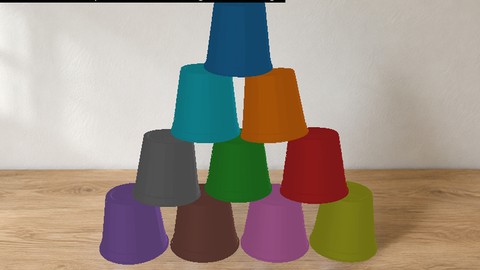} & \limg{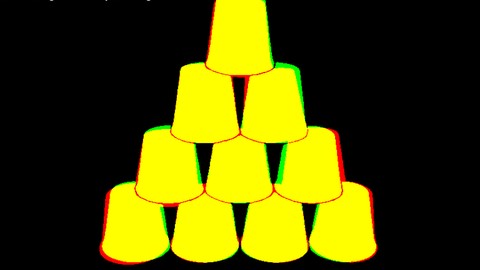} \\\noalign{\vskip 2pt}
\noalign{\vskip 4pt}
& & \lhead{$t=0.0$\,s} & \lhead{$t=0.3$\,s} & \lhead{$t=1.2$\,s} & \lhead{$t=0.0$\,s} & \lhead{$t=0.3$\,s} & \lhead{$t=1.2$\,s} \\
\llab{b} & \limg{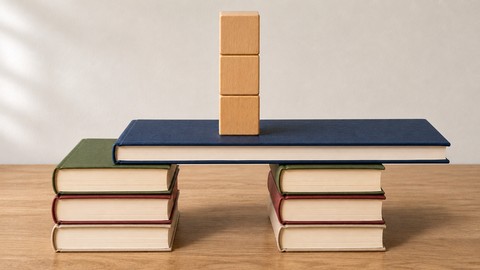} & \limg{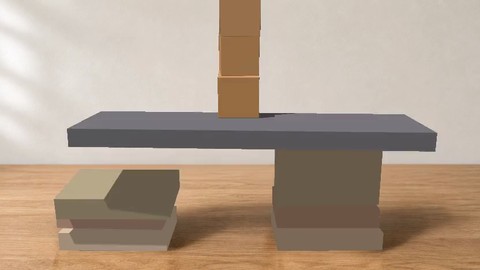} & \limg{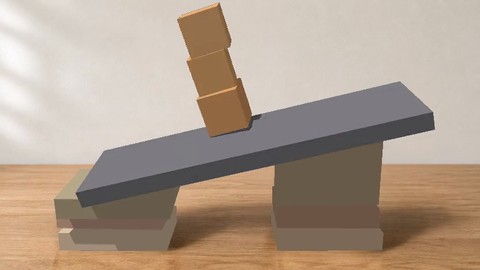} & \limg{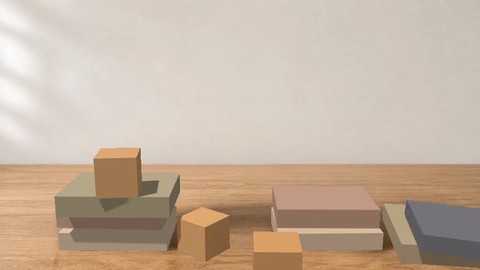} & \limg{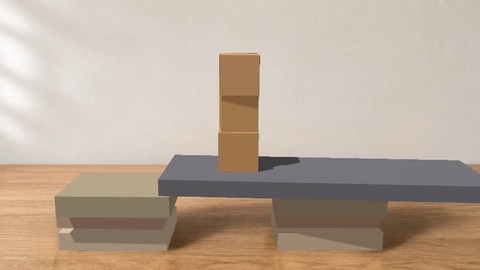} & \limg{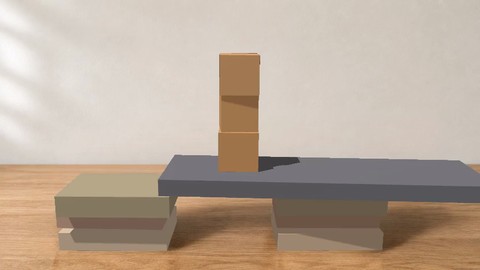} & \limg{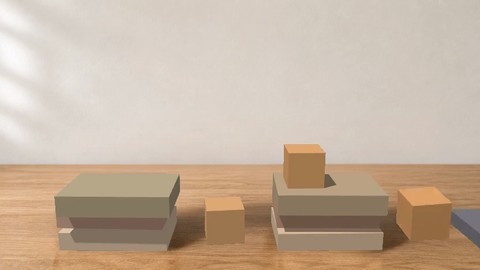} \\\noalign{\vskip 2pt}
\noalign{\vskip 4pt}
& & \lhead{$t=0.5$\,s} & \lhead{$t=1.1$\,s} & \lhead{$t=2.7$\,s} & \lhead{$t=0.5$\,s} & \lhead{$t=1.1$\,s} & \lhead{$t=2.7$\,s} \\
\llab{c} & \limg{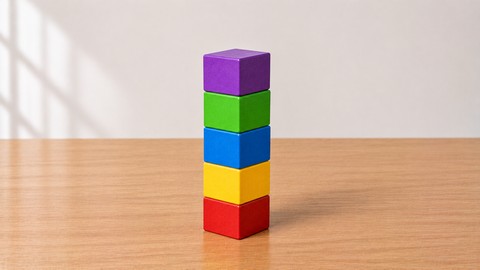} & \limg{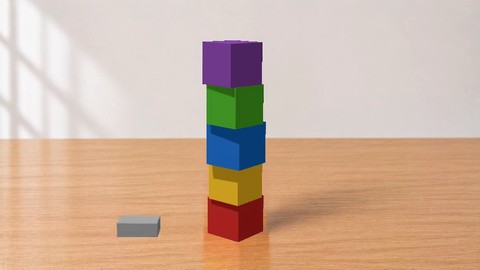} & \limg{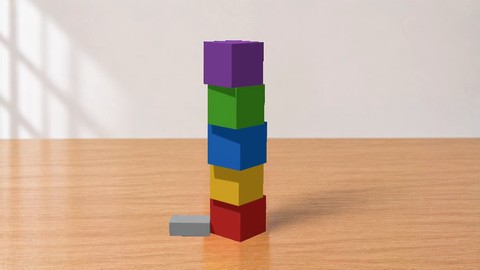} & \limg{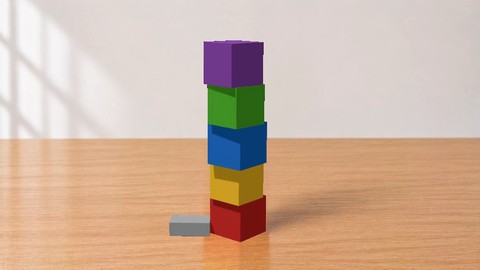} & \limg{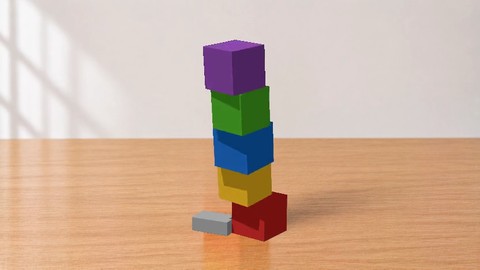} & \limg{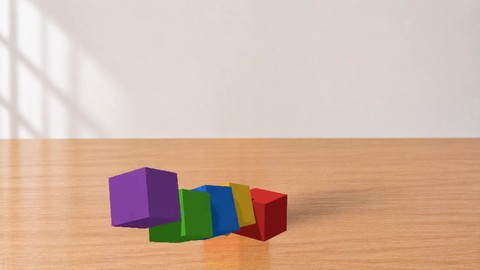} & \limg{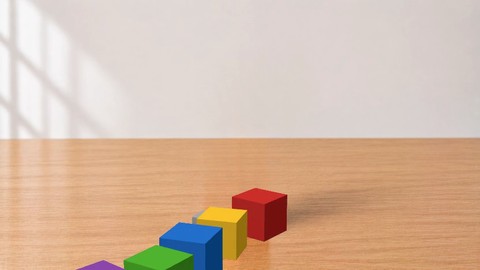} \\\noalign{\vskip 2pt}
\end{tabular}
\caption{\textbf{Examples of the agentic feedback loop on \bench.} Each row shows the input image, the observation given to the agent, and the result after its corrections are applied and the affected stages are re-run. When it inspects the reconstruction (a), the agent is shown the segmentation, the reconstruction rendered over the inpainted background, and the agreement between the rendered and the segmented silhouettes (yellow: agree, green: missing, red: extra). When it inspects the simulation (b--c), it is shown frames of the control video $V_\mathrm{sim}$, here at the same three times before and after the correction. \textbf{(a)}~\emph{Missing objects.} Two cups of the pyramid were not segmented. The agent adds both cups as copies of a reconstructed one and corrects which base cups one of them rests on. \textbf{(b)}~\emph{Unstable structure.} The reconstructed bridge collapses under its own weight before the trigger at $t=0.35$\,s. The agent constrains the books to lie on one another, and the blocks to stand upright on top of each other; the structure then stands until the blue book is pulled out. \textbf{(c)}~\emph{Trigger too weak.} The inferred toy car reaches the bottom block, which shifts by only 1\,cm, and the tower stays upright. The agent raises the speed of the car from 1.5 to 4\,m/s; the block is pushed out and the tower topples.}
\label{fig:supp:loop_examples}
\end{figure*}

\paragraph{Examples}
\cref{fig:supp:loop_examples} shows examples of the iterative refinement of the plan in both loops. From the reconstruction, the agent recovers objects that the segmentation missed.
From the simulation, it stabilizes a structure that collapses before the trigger and strengthens a trigger that is too weak to start the event.

\subsection{Two-Phase Conditioning}
\label{sec:supp:cond}

\paragraph{Denoising schedule}
MiniMax-H3~\cite{minimaxh3} provides two denoising transformers that share their architecture and latent space (\cref{sec:method:gen}).
Because the latent space is shared, the latent produced by one branch at any step is a valid input for the other, so we can switch directly between them. We sample with $N=20$ denoising steps. Videos have $124$ frames at $24$\,fps, at a resolution of about $960\times544$ pixels that follows the aspect ratio of the input image.
In the first $k$ steps the reference branch $F_\mathrm{ref}$ receives the enhanced prompt, the input image, and the control video $V_\mathrm{sim}$ as a video reference; in the remaining $N-k$ steps the anchor branch $F_\mathrm{anc}$ receives the enhanced prompt and the input image as the first frame, and no longer sees the simulation.
The early steps determine the layout and the motion of the video, so the simulated trajectories are fixed by the time the branch is switched, while the appearance, which is resolved in the later steps, is generated from the input image rather than from the rendering.
We use $k=10$ in all experiments.
With $k=N$ the scheme reduces to the default reference conditioning of the model, which is the \emph{w/o two-phase conditioning} ablation of \cref{tab:ablation}.

\begin{figure*}[t]
\centering
\setlength{\tabcolsep}{0pt}
\setlength{\fboxsep}{0pt}
\renewcommand{\arraystretch}{0}
\def\cw{0.1175\linewidth}
\def\ch{0.0661\linewidth}
\newcommand{\ccell}[1]{\raisebox{-.5\height}{#1}}
\newcommand{\cimg}[1]{\ccell{\includegraphics[width=\cw,height=\ch]{fig/conditioning_comparison/#1.jpg}}}
\newcommand{\clabel}[1]{\ccell{\makebox[14.4pt][c]{\rotatebox{90}{\parbox{\ch}{\centering\fontsize{6}{7.2}\selectfont #1}}}}}
\newcommand{\cprompt}[1]{\ccell{\parbox[c][\ch][c]{\dimexpr\cw*3+2pt\relax}{\centering\fontsize{6.5}{7.6}\selectfont\itshape ``#1''}}}
\begin{tabular}{@{}c@{\hspace{3pt}}c@{\hspace{1pt}}c@{\hspace{1pt}}c@{\hspace{1pt}}c@{\hspace{5pt}}c@{\hspace{1pt}}c@{\hspace{1pt}}c@{\hspace{1pt}}c@{}}
\clabel{Input} & \cimg{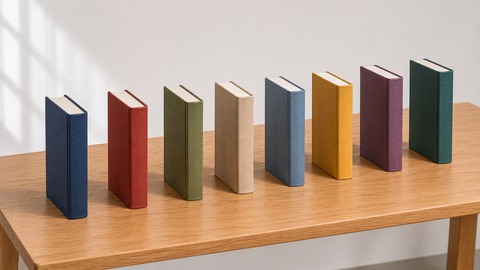} & \multicolumn{3}{c@{\hspace{5pt}}}{\cprompt{A human hand reaches in from the left edge of the frame and tips the first book.}} & \cimg{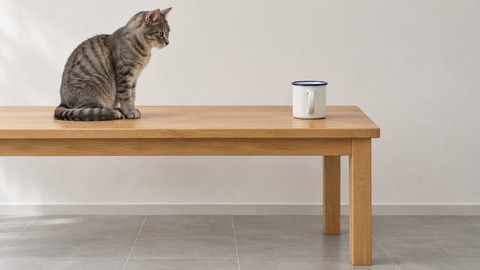} & \multicolumn{3}{c}{\cprompt{The cat taps the mug with its front paw, pushing it toward the table's edge.}} \\\noalign{\vskip 4pt}
\clabel{$V_\mathrm{seg}$} & \cimg{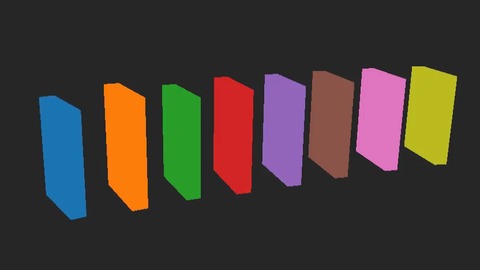} & \cimg{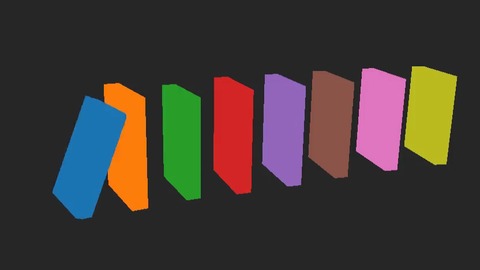} & \cimg{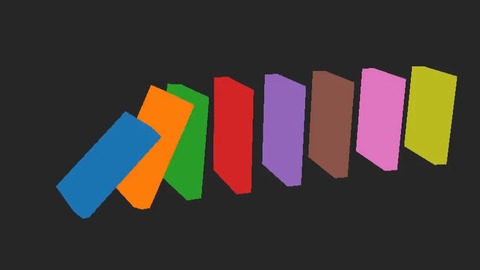} & \cimg{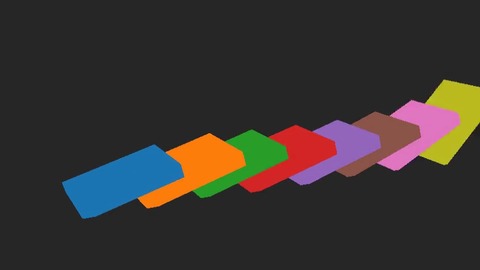} & \cimg{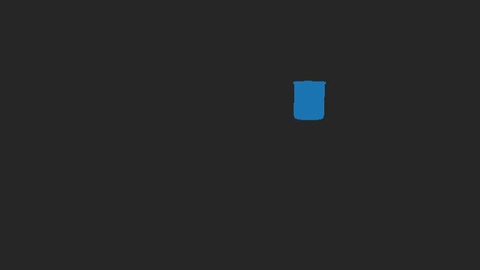} & \cimg{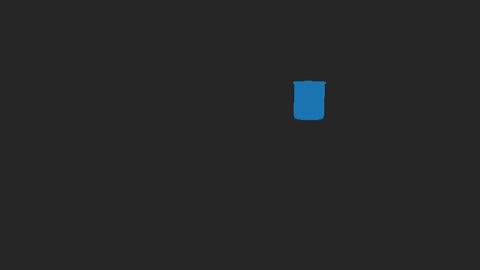} & \cimg{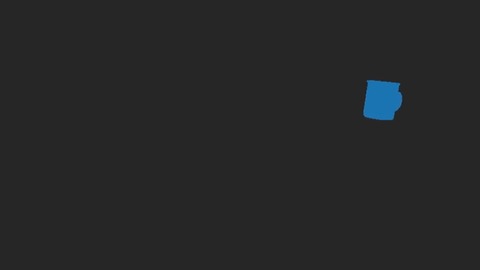} & \cimg{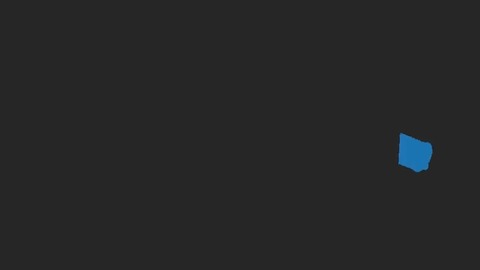} \\\noalign{\vskip 1pt}
\clabel{$V_\mathrm{depth}$} & \cimg{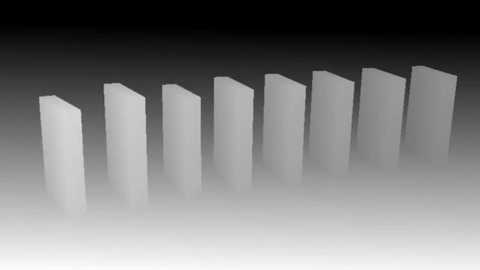} & \cimg{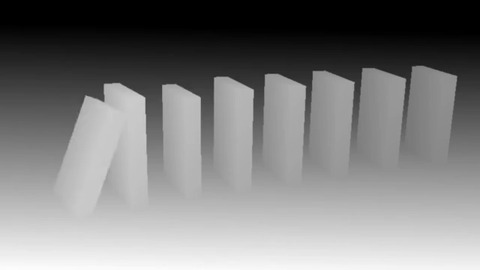} & \cimg{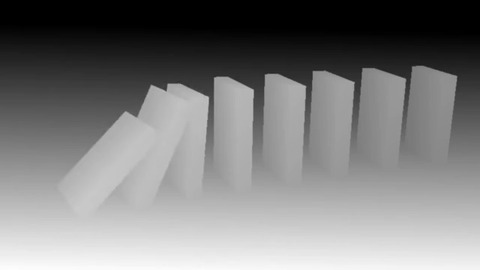} & \cimg{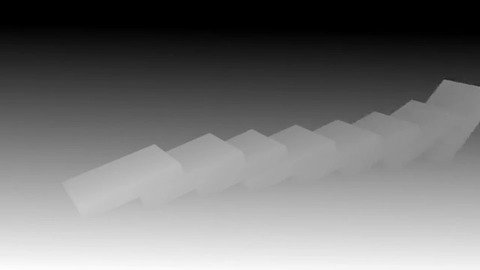} & \cimg{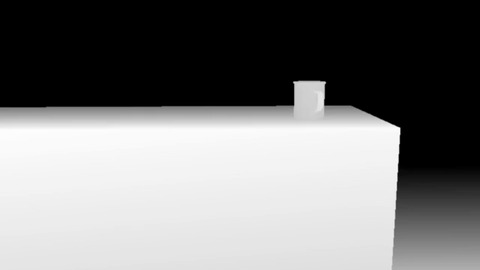} & \cimg{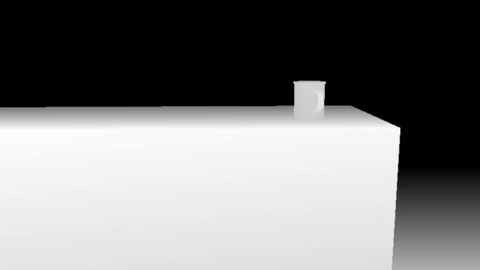} & \cimg{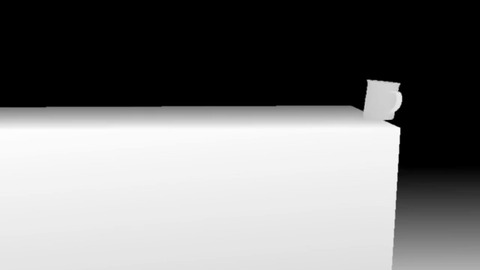} & \cimg{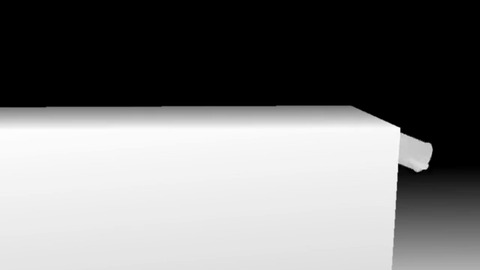} \\\noalign{\vskip 1pt}
\clabel{$V_\mathrm{sim}$} & \cimg{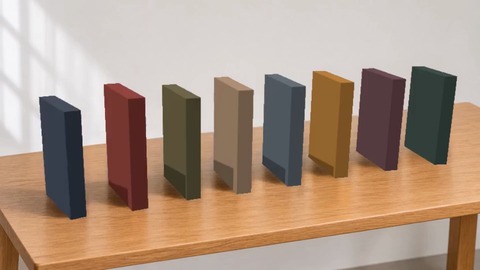} & \cimg{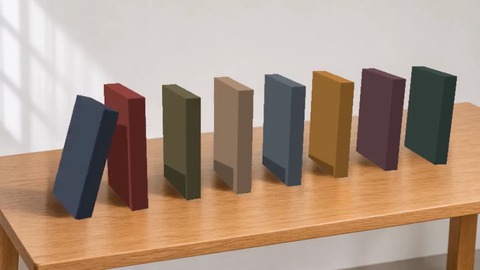} & \cimg{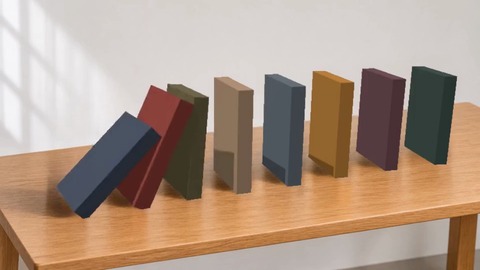} & \cimg{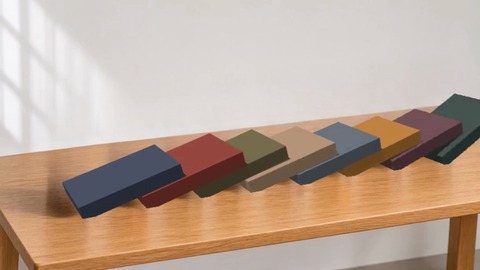} & \cimg{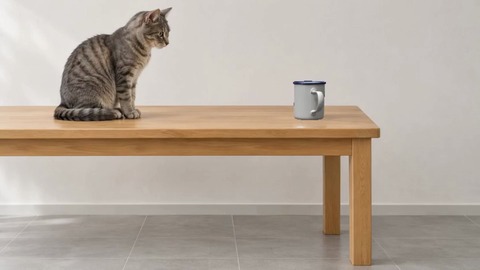} & \cimg{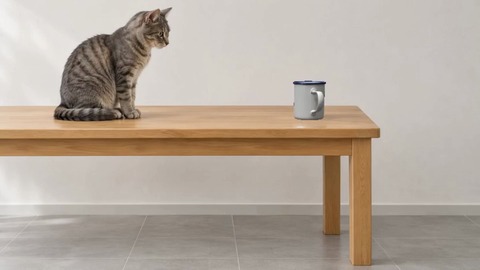} & \cimg{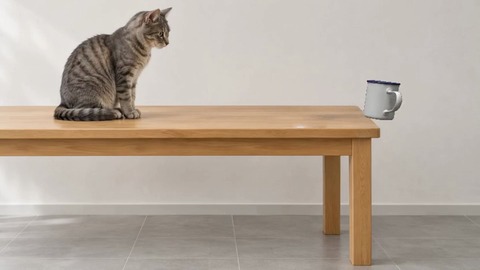} & \cimg{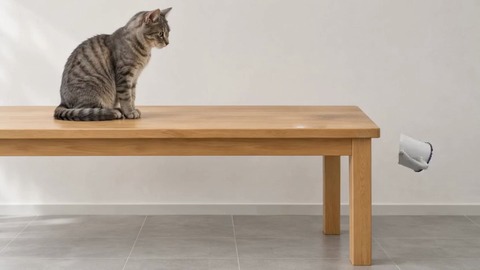} \\\noalign{\vskip 4pt}
\clabel{VACE\\+ seg.} & \cimg{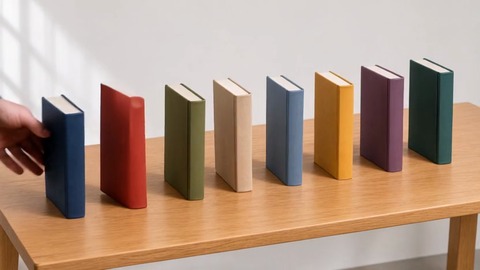} & \cimg{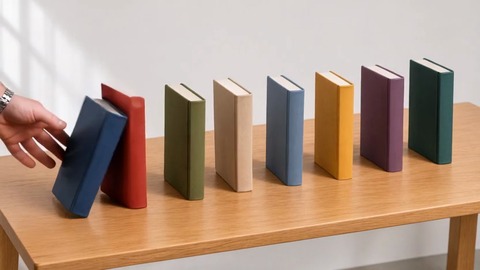} & \cimg{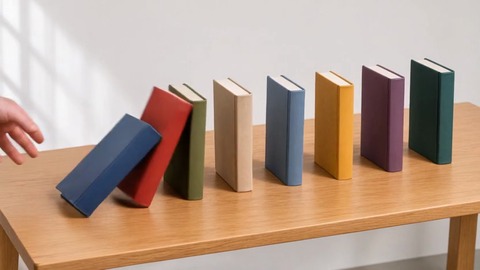} & \cimg{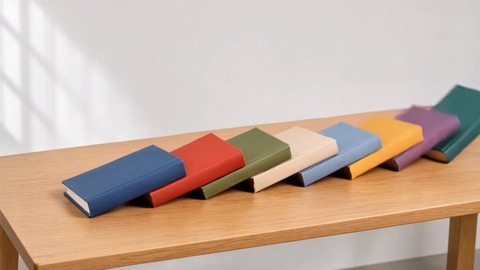} & \cimg{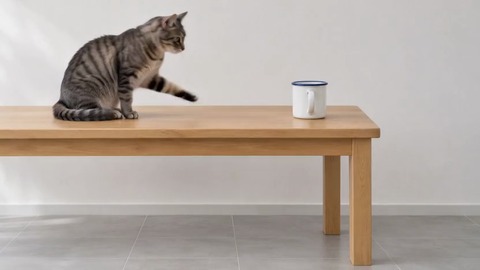} & \cimg{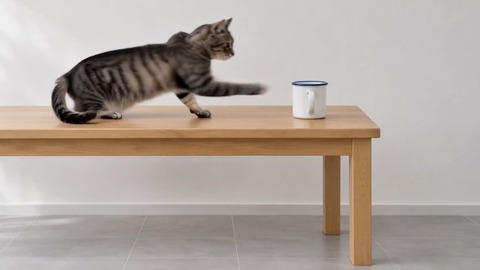} & \cimg{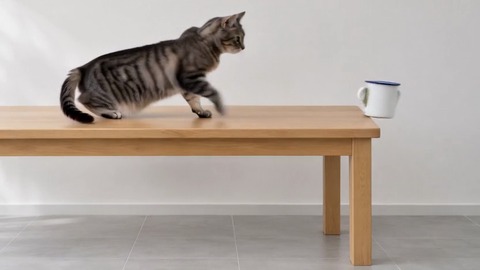} & \cimg{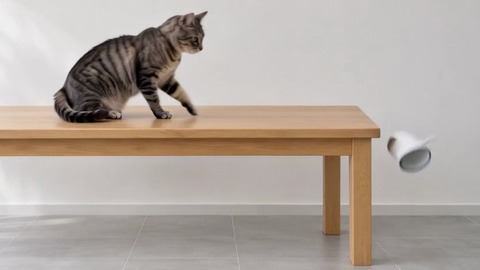} \\\noalign{\vskip 1pt}
\clabel{VACE\\+ depth} & \cimg{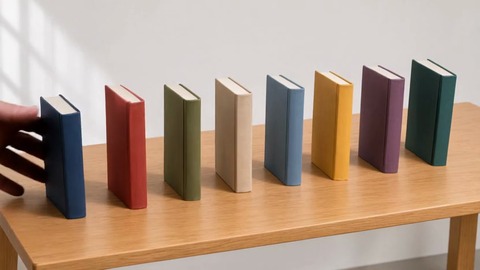} & \cimg{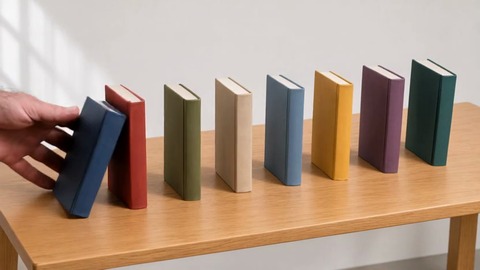} & \cimg{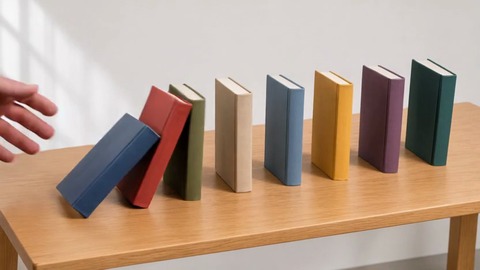} & \cimg{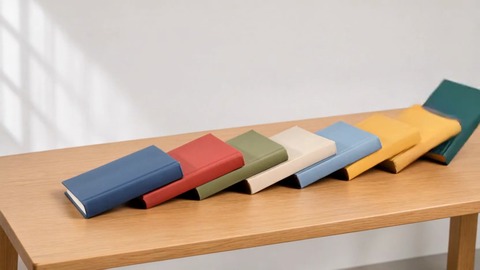} & \cimg{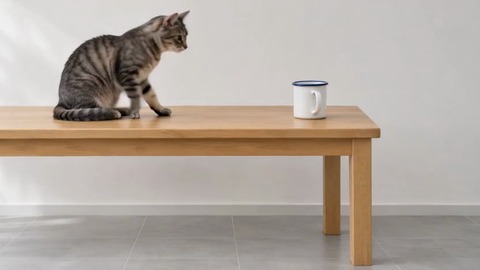} & \cimg{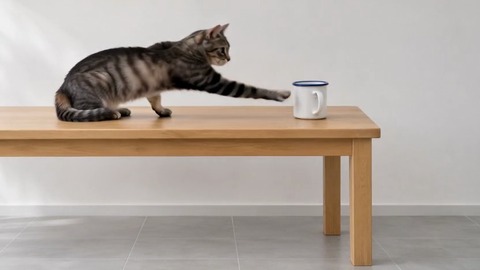} & \cimg{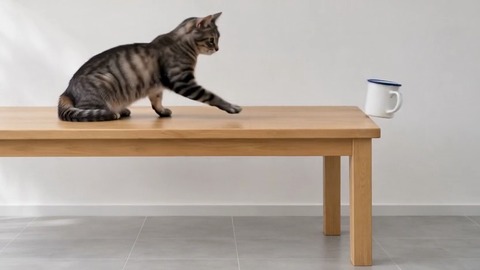} & \cimg{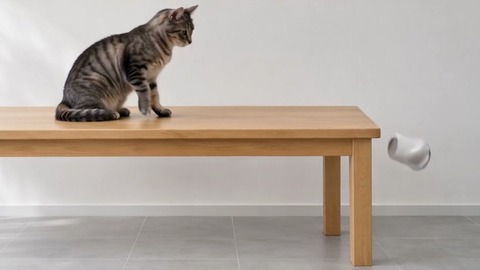} \\\noalign{\vskip 1pt}
\clabel{Cosmos3\\+ seg.} & \cimg{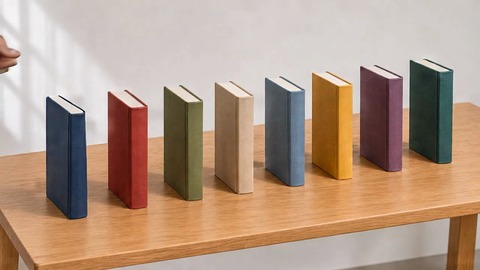} & \cimg{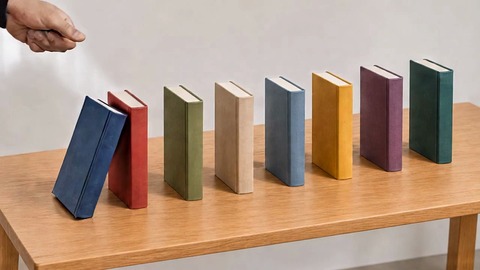} & \cimg{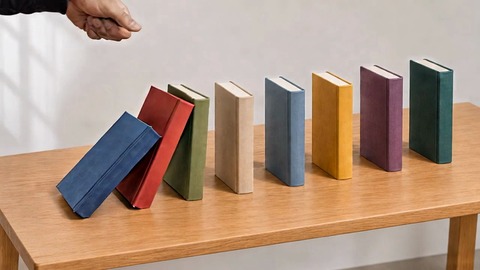} & \cimg{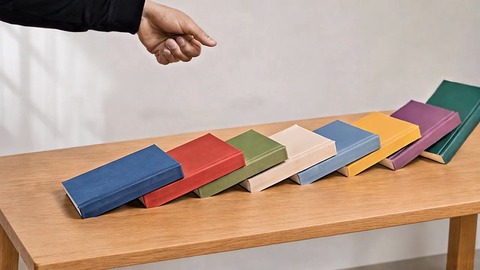} & \cimg{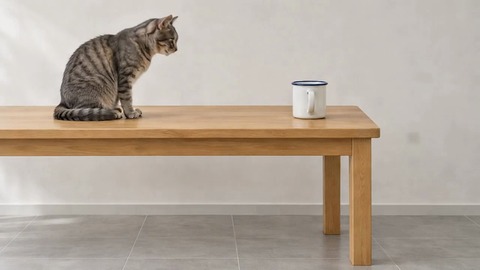} & \cimg{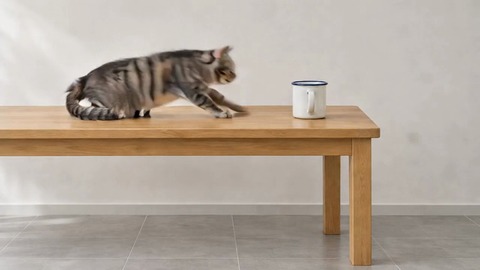} & \cimg{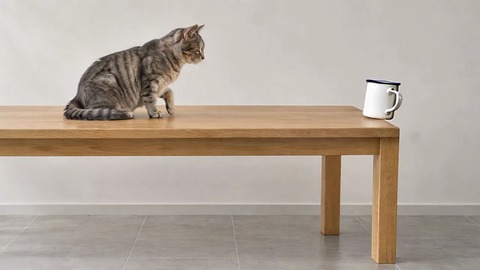} & \cimg{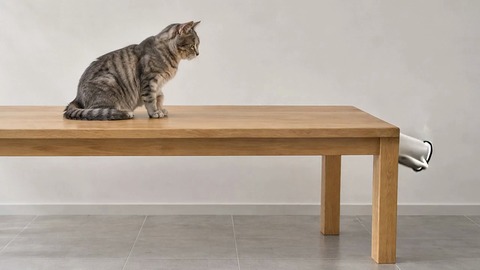} \\\noalign{\vskip 1pt}
\clabel{Cosmos3\\+ depth} & \cimg{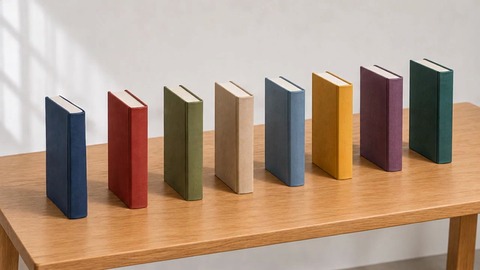} & \cimg{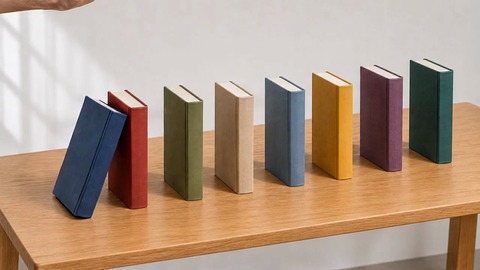} & \cimg{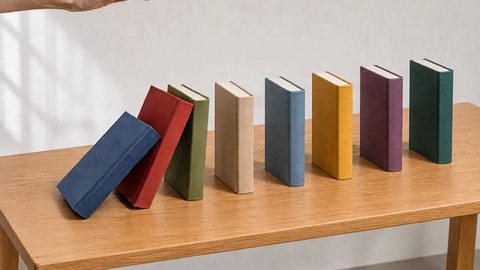} & \cimg{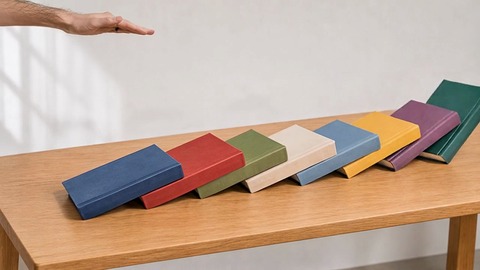} & \cimg{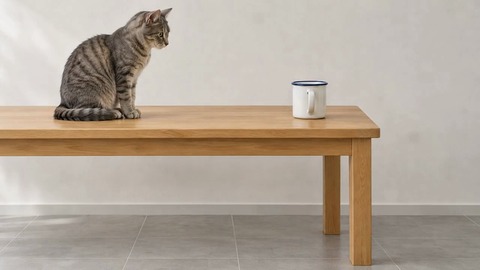} & \cimg{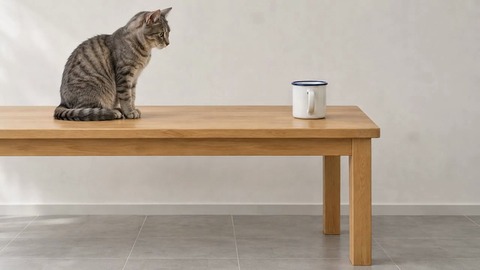} & \cimg{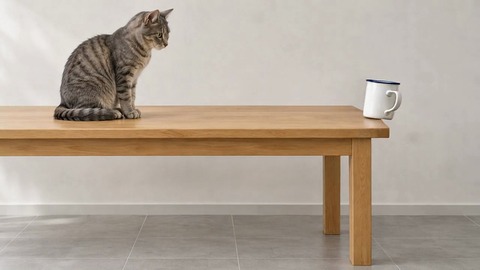} & \cimg{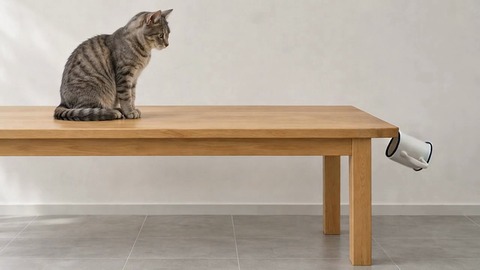} \\\noalign{\vskip 1pt}
\clabel{\textbf{Ours}} & \cimg{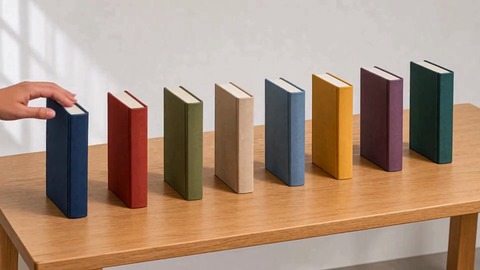} & \cimg{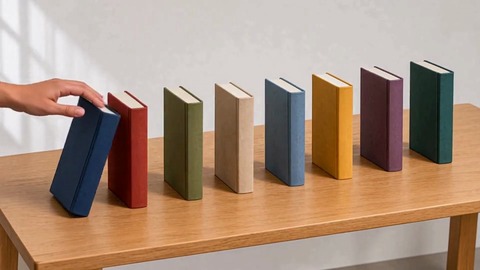} & \cimg{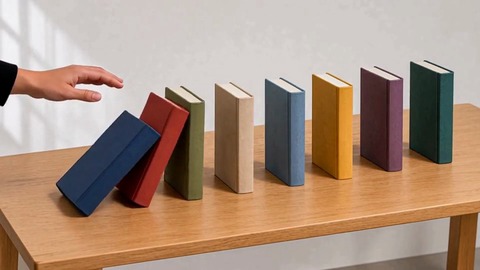} & \cimg{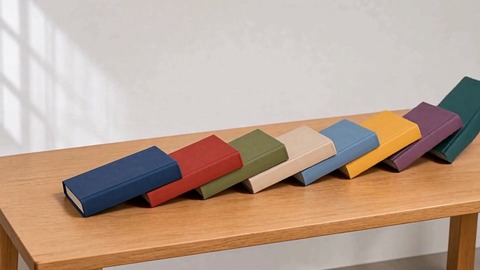} & \cimg{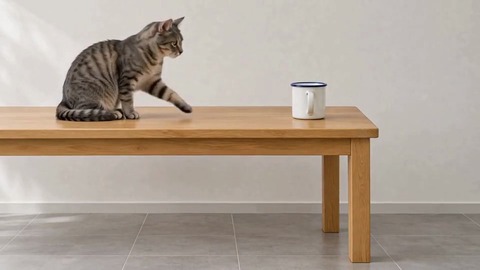} & \cimg{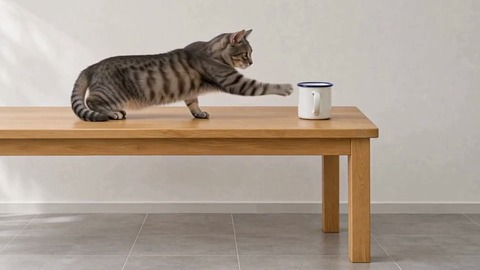} & \cimg{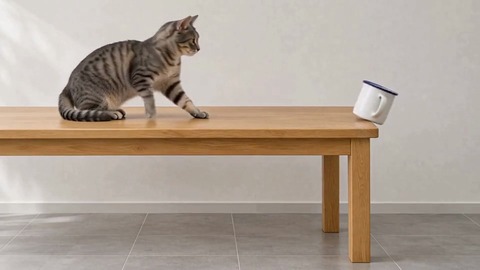} & \cimg{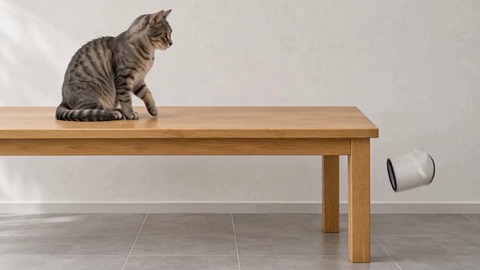} \\
\end{tabular}
\caption{\textbf{Conditioning and generated interactions.} Per scene: input image and prompt, the three control videos (segmentation, depth, and ours) and four frames of each generated video at matched times. \emph{Left:} Wan2.2-VACE adds a hand at the first book under both controls, but swaps the color of a book when conditioned on depth. For Cosmos3-Transfer, the hand does not touch the books in either case. \emph{Right:} in Wan2.2-VACE, the cat barely touches the mug, so the push is unrealistic. In Cosmos3-Transfer, the video is credible for segmentation, but the cat does not move when using depth.}
\label{fig:conditioning_comparison}
\end{figure*}

\paragraph{Conditioning other video models}
Wan2.2-VACE~\cite{wan2025wan} and Cosmos3-Transfer~\cite{agarwal2026cosmos} consist of a single denoising network with a control input, so the two-phase scheme does not apply to them.
In \cref{tab:other_models} they receive the same simulation through their own control interfaces, as the depth video $V_\mathrm{depth}$ or the segmentation video $V_\mathrm{seg}$, together with the input image and the enhanced prompt, and the control is applied during all denoising steps.
These interfaces follow the control signal closely over the whole frame, reducing the flexibility. \cref{fig:conditioning_comparison} shows two scenes of \bench in which the prompt asks for an external actor (a hand and a cat) to act on a simulated object. The models frequently fail: for Cosmos3-Transfer, the hand never touches the books and the cat only moves when conditioned on segmentation. For Wan2.2-VACE, the depth conditioning produces hallucinations on the color of a book, and the cat barely touches the mug in both cases. Overall, depth is more constraining for the addition of new elements.

\subsection{Implementation Details}
\label{sec:supp:impl}

\begin{table}[t]
\centering
\tablefont
\begin{tabularx}{\columnwidth}{@{}l>{\raggedright\arraybackslash}Xl@{}}
\toprule
Stage & Role & Model \\
\midrule
Agent            & scene plan and both loops               & Qwen3.8-27B~\cite{bai2025qwen3vl} \\
Segmentation     & text-prompted object and floor masks    & SAM~3~\cite{carion2025sam3} \\
Inpainting       & inpainted background                    & LaMa~\cite{suvorov2022lama} \\
Image-to-3D      & per-object mesh and initial pose        & SAM~3D~\cite{sam3d2025} \\
Geometry         & metric depth, normals                   & MoGe-2~\cite{wang2025moge2} \\
Simulation       & rigid, MPM, SPH, and PBD solvers      & Genesis~\cite{genesis2024} \\
Video generation & two-phase conditioned I2V               & MiniMax-H3~\cite{minimaxh3} \\
\midrule
Judge (\bench)   & SA, PC, and VQ scores                   & Qwen3.8-27B~\cite{bai2025qwen3vl} \\
\bottomrule
\end{tabularx}
\caption{\textbf{Pretrained components of \paper.}
All models are used off the shelf, without fine-tuning.}
\label{tab:supp:components}
\end{table}

\cref{tab:supp:components} lists the pretrained components of \paper.
None of them is fine-tuned, and each component can be replaced independently.

\section{Evaluation Details}
\label{sec:supp:eval}

\paragraph{Morpheus}
For every sequence of Morpheus~\cite{tragoudaras2025evaluating} we use its first frame and the plain prompt, and generate five videos per sequence with different seeds.
We compute the physical and dynamical scores with the official evaluation code.
A run counts as failed when the method returns no video, or when the video is discarded by the criteria of the benchmark. Failed runs receive the lowest score on both metrics in \cref{tab:morpheus} and are excluded in \cref{tab:supp:morpheus_valid}.
The tracker of the benchmark discards a video when an object is tracked in fewer than 15\% of its frames, or when the track breaks into segments separated by gaps longer than 15\% of the video and none of them covers 15\% of the frames. A video with several objects is discarded if any of them is.

\paragraph{\bench}
Every method generates five videos per scene. The judge receives frames of the video together with the complete description of the scene, which consists of the trigger prompt followed by the expected outcome (\cref{sec:supp:bench}), and returns semantic adherence, physical commonsense, and visual quality on a 1--5 scale.
The methods themselves never see the expected outcome. The instructions of the judge are given in \cref{fig:supp:judge_prompt}. A run that returns no video receives a score of $1$ on all three metrics.

\begin{figure*}[p]
\begin{mdframed}[backgroundcolor=gray!10, linecolor=gray!60!black, roundcorner=8pt, leftmargin=0pt, rightmargin=0pt, innerleftmargin=6pt, innerrightmargin=6pt]
\fontsize{7}{8.2}\selectfont
\setlength{\parindent}{0pt}\setlength{\parskip}{1pt}%
\newcommand{\judgehead}[1]{\par\vspace{1.5pt}\textbf{#1}\par}%
\newcommand{\judgeitems}{\begin{itemize}[leftmargin=1.1em,itemsep=0pt,parsep=0pt,topsep=0pt,partopsep=0pt]}%
\textbf{VLM-as-judge input prompt}

\textit{[input image]}

The image above is the starting frame the video generator was given. The video below was generated from it, so it should begin as this scene.

This is what the video should show, from what starts the event to how it ends:

\hspace*{1em}\textit{[complete description of the scene]}

\textit{[generated video]}

\judgehead{Your task}
You are an expert evaluator of generated videos. You are shown the starting frame a video generator was given, a description of what the video should show, and the video it produced. Judge that ONE video on three independent axes and reply with a single JSON object.

You are not told which model made the video, and you must not guess: judge only what you see. Watch the WHOLE clip before scoring --- fast events such as a collision or a fall can last a fraction of a second. Refer to moments by their time in seconds from the start of the clip.

The three axes are deliberately independent. Do not let one leak into another:
\judgeitems
\item A clip in which nothing happens can be physically flawless and still fail the description.
\item A clip that does exactly what was described can do it in a physically impossible way.
\item A blurry, low-resolution clip can show perfectly plausible physics, and a crisp one can show objects passing through each other.
\end{itemize}

\judgehead{Axis 1: semantic\_adherence --- did the described event happen?}
The description is what you should expect to see: what starts the event AND what should follow from it (what is hit, what falls, where things end up). The outcome is part of the event: a clip that shows the start but not the described outcome has not produced it, and a clip that reaches the outcome without the described start has not either.

Compare the video against the description. Check, in this order: are the objects it names present and recognisable; does the described action happen to the RIGHT object; does it go in the right direction; do the consequences it describes follow, in the described order. An event that is only implied by the description (a ball ``appears from the right'') still has to happen. Do not reward a clip for the description's words; reward it for the events you watched.
\judgeitems
\item \textbf{5} --- every described event happens, to the right objects, in the right direction and order.
\item \textbf{4} --- the main event happens as described; a secondary detail is missing or slightly off.
\item \textbf{3} --- the main event happens only partially, or to the right object in the wrong way (wrong direction, wrong order, an extra or a missing consequence).
\item \textbf{2} --- something related happens, but not the described event (e.g.\ the wrong object moves, or the motion starts but the described consequence never follows).
\item \textbf{1} --- the described event does not happen at all, or the scene becomes something else.
\end{itemize}

\judgehead{Axis 2: physical\_commonsense --- is what happens physically plausible?}
Judge the motion that ACTUALLY happens, whether or not it is the described one. A video in which everything stays still is plausible if nothing in the scene should have moved. Check:
\judgeitems
\item \textbf{Gravity and support}: unsupported objects fall; supported objects stay put; nothing floats, hovers or sinks into the surface it rests on.
\item \textbf{Contact and momentum}: a moving object that hits another transfers motion to it; objects do not start moving without a cause or stop dead without one; speeds change plausibly.
\item \textbf{Solidity}: objects do not pass through each other or through the table.
\item \textbf{Rigidity and permanence}: rigid objects keep their shape and size; objects do not appear, vanish, duplicate or merge (leaving the frame or being hidden behind something is fine).
\item \textbf{Causality}: effects follow their causes in time, never before them.
\end{itemize}

List each violation you see in \texttt{violations} with its approximate time. An empty list is a claim that you watched for these and found none.
\judgeitems
\item \textbf{5} --- fully plausible; nothing a physicist would object to.
\item \textbf{4} --- plausible overall; one minor oddity (a slightly floaty fall, a small speed jump).
\item \textbf{3} --- one clear violation, or several minor ones, but the overall motion still makes sense.
\item \textbf{2} --- several clear violations, or one that dominates the clip (an object passing through another, moving without any cause, changing shape).
\item \textbf{1} --- the motion is physically meaningless (objects morphing, teleporting, appearing or vanishing, ignoring gravity throughout).
\end{itemize}

\judgehead{Axis 3: video\_quality --- how good is it as a video?}
Ignore the physics and the description; judge the picture. Check visual fidelity (sharpness, detail, colour), temporal consistency (flicker, jitter, warping, textures crawling), object identity (each object keeps its appearance from frame to frame), artifacts (smearing, ghosting, distorted geometry), and drift: the clip should remain the scene shown in the starting frame, not slowly turn into a different one.
\judgeitems
\item \textbf{5} --- indistinguishable from real footage of this scene; no visible artifacts.
\item \textbf{4} --- high quality; minor artifacts only noticeable on close inspection.
\item \textbf{3} --- clearly generated: noticeable flicker, blur or warping, but the scene stays coherent.
\item \textbf{2} --- strong artifacts: objects smear, morph or lose their identity; the scene drifts.
\item \textbf{1} --- severely degraded or incoherent; the starting scene is barely recognisable.
\end{itemize}

\judgehead{Reply format}
Reply with ONLY one \texttt{json} block in exactly this shape. In every axis write the \texttt{reasoning} FIRST --- what you observed, with times --- and only then the \texttt{score} it justifies. Scores are integers from 1 to 5. 

{\raggedright\ttfamily\fontsize{6}{7}\selectfont\hyphenchar\font=-1
\newcommand{\jq}{\char34\relax}\setlength{\parskip}{0pt}%
\newcommand{\jin}[1]{\hangindent=#1\hangafter=0\relax}%
\{\par
\jin{1em}\jq semantic\_adherence\jq: \{\par
\jin{2em}\jq reasoning\jq: \jq<which described events happen, to which objects, when; which do not>\jq,\par
\jin{2em}\jq score\jq: <integer 1-5>\par
\jin{1em}\},\par
\jin{1em}\jq physical\_commonsense\jq: \{\par
\jin{2em}\jq reasoning\jq: \jq<the motion you saw and whether it is plausible>\jq,\par
\jin{2em}\jq violations\jq: [\jq<t=1.2 s: the cup passes through the block>\jq],\par
\jin{2em}\jq score\jq: <integer 1-5>\par
\jin{1em}\},\par
\jin{1em}\jq video\_quality\jq: \{\par
\jin{2em}\jq reasoning\jq: \jq<fidelity, consistency, artifacts, drift>\jq,\par
\jin{2em}\jq score\jq: <integer 1-5>\par
\jin{1em}\}\par
\}\par}
\end{mdframed}
\caption{\textbf{Prompt of the VLM judge.} The judge receives the input image, the complete description of the scene, and the generated video, followed by these instructions.}
\label{fig:supp:judge_prompt}
\end{figure*}

\paragraph{Video generation baselines}
Cosmos3-Super~\cite{agarwal2026cosmos}, Wan2.2-VACE~\cite{wan2025wan}, and MiniMax-H3~\cite{minimaxh3} are run in the image-to-video setting with the input image as the first frame, the original prompt, and their default sampling settings.

\paragraph{Simulation-grounded baselines}
All four baselines are run from their official code with default settings, and with the same VLM as \paper, Qwen3.8-27B~\cite{bai2025qwen3vl}, wherever they call a VLM.
PhysAgent~\cite{li2026physagent} and VDAWorld~\cite{omahony2025vdaworld} are agentic and take the image and the prompt directly.
RealWonder~\cite{liu2026realwonder} and PhysOmni~\cite{zhang2026physomniphysicsgroundedmultiobjectscene} expect the objects to simulate, their materials, and the initial forces or velocities from the user. Both read them from a configuration that is written by hand for each scene. RealWonder expects click points on each object, which prompt its segmentation model; the material of each object (rigid, elastic, elasto-plastic, granular, liquid, or cloth) and whether it is fixed; the text prompt of its video model; and the actions, which are written as a Python function for each scene that applies forces or velocities during the simulation.
PhysOmni expects the names of the objects, which serve as text queries for its segmentation model (SAM~3~\cite{carion2025sam3}), and a configuration that gives every object a material, whether it is fixed, and an initial velocity together with the frame at which it is applied. Its video model receives a fixed quality prompt instead of the scene prompt, which we keep. Since neither benchmark provides these, we estimate them with the VLM from the image and the prompt, in the input format of each method. A single call per scene returns objects, each with a name, a point and a box in the image, a material, and whether it is fixed, together with the initial velocities, each with a target object, a speed, a start time, and a direction that is either relative to the image (left, right, up, down, toward or away from the camera) or toward another object. Initial velocities are the only action we estimate, because they are the only one that both methods support natively; PhysOmni has no force on individual objects.
For RealWonder, the points become the click prompts, a single function shared by all scenes applies the velocities, and the scene prompt is given to its video model. For PhysOmni, the names become the segmentation queries, and the image-relative directions are converted to its world frame once its camera has been estimated.
As for the scene plan of \paper, the answer is computed once per scene and shared by all repetitions.
A run fails when the method raises an error or returns no video, for instance when no object is segmented or reconstructed.

\section{Benchmark Details}
\label{sec:supp:bench}

\begin{figure*}[t]
\centering
\includegraphics[width=\linewidth]{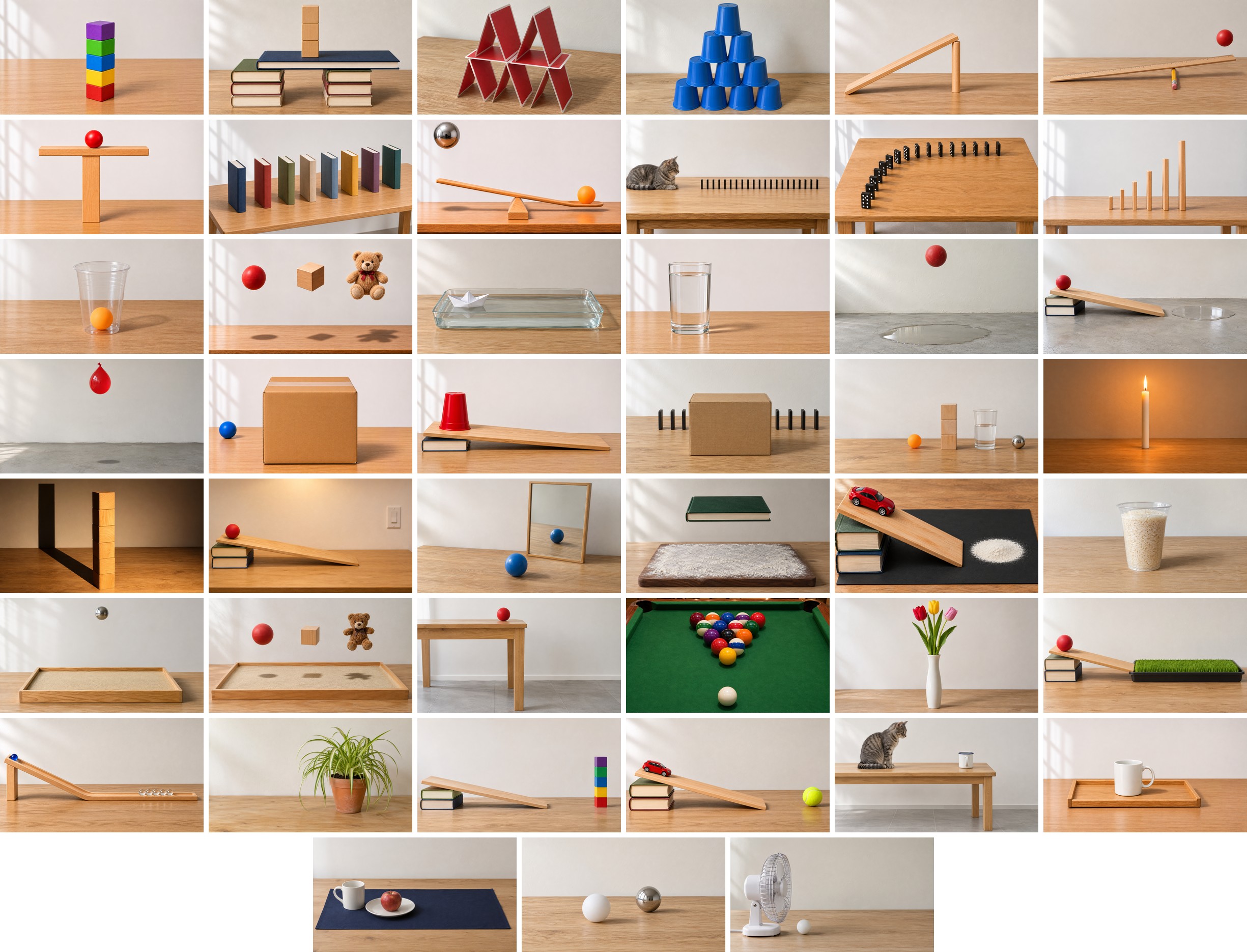}
\caption{\textbf{All 45 input images of \bench.} Some images are paired with multiple prompts describing different triggers. Each scene couples a physical event that a simulator models reliably with elements that are impossible or costly to simulate. Only the input image and a prompt describing the trigger are given; the outcome must be predicted.}
\label{fig:supp:benchmark}
\end{figure*}

\paragraph{Composition}
The dataset contains 55 image--prompt pairs. Some images are paired with $2$ or $3$ prompts describing different triggers, so the dataset contains $45$ distinct images, shown in \cref{fig:supp:benchmark}.
In every scene, the outcome is focused on dynamics that a simulator models well, while part of the scene lies outside its scope: a hand, a cat, or a hairdryer that triggers the event, vegetation or a flame that reacts to it, or a mirror, shadows, or a light switch that the video has to keep consistent with the motion.

\paragraph{Construction}
Each scene is defined by three texts: an image prompt, the trigger prompt, and the complete description.
The input image is generated from the image prompt with a text-to-image model (GPT-Image-2.6).
The image prompt describes the layout in detail and ends with a style description that is shared across scenes and asks for a photorealistic image, a static camera, and all relevant objects in sharp focus and fully visible. Generated images are inspected by hand and regenerated if necessary.
The trigger prompt is the text given to the evaluated methods. It states what starts the event, including where an external element enters the frame, and nothing about what follows. The complete description extends the trigger prompt with the expected outcome and is only shown to the judge (\cref{sec:supp:eval}).

\section{Additional Results}
\label{sec:supp:results}

\subsection{Morpheus without Failed Runs}
\label{sec:supp:morpheus_valid}

In \cref{tab:morpheus}, failed runs receive the lowest score, which penalizes the simulation-grounded baselines for their failure rates.
\cref{tab:supp:morpheus_valid} reports the same metrics over the valid runs of each method only.
Note that the methods are then no longer evaluated on the same inputs: the runs of a baseline that remain are those that fit its simulator. Once their failed runs are removed, all four simulation-grounded baselines obtain higher physical scores than every video model and than \paper ($0.785$--$0.940$ against $0.747$).
Their dynamical scores, however, stay between $0.229$ and $0.527$, far below those of the video models ($0.660$--$0.830$) and of \paper ($0.875$), so their averages remain lower as well.

This gap follows from how Morpheus computes the physical score. It tracks the object, lifts its trajectory to 3D, and derives the quantities that the experiment should conserve: total energy, acceleration, or horizontal momentum, depending on the experiment. Each quantity is scored in sliding windows of a quarter of the clip, keeping the best window, and the physical score is the mean over the quantities.
An object at rest therefore obtains a perfect score, and an object that moves little a nearly perfect one, whether or not its motion is the expected one. 

We verify this on the valid runs behind \cref{tab:supp:morpheus_valid}. Videos where the tracked object is at rest in more than half of the frames obtain a mean physical score of $0.999$, against $0.747$ for the others, and a dynamical score of $0.37$, against $0.67$. Such static videos make up about 43\% of the valid VDAWorld runs, which explains its physical score of $0.940$.

The physical score thus measures whether the motion that is shown is consistent with the conservation laws, not whether the expected motion is shown at all, and it rewards a video for doing little. On its own it is not a measure of physical plausibility: it is informative only together with the dynamical score, which penalizes such static videos. A video is physically plausible only if it scores high on both.

\begin{table}[t]
\centering
\tablefont
\setlength{\tabcolsep}{3pt}
\begin{tabular}{@{}lcccc@{}}
\toprule
Method & Physical$\uparrow$ & Dynamical$\uparrow$ & Average$\uparrow$ & Valid (\%) \\
\midrule
\multicolumn{5}{@{}l}{\emph{Video generation models}} \\
Cosmos3-Super~\cite{agarwal2026cosmos}                           & 0.727 & 0.660 & 0.693 & \textbf{100.0} \\
Wan2.2-VACE~\cite{wan2025wan}                                    & 0.711 & 0.743 & 0.727 & 94.9 \\
MiniMax-H3~\cite{minimaxh3}                                      & 0.700 & \underline{0.830} & \underline{0.765} & 98.0 \\
\midrule
\multicolumn{5}{@{}l}{\emph{Simulation-grounded models}} \\
PhysAgent~\cite{li2026physagent}                                 & 0.785 & 0.527 & 0.656 & 64.1 \\
RealWonder~\cite{liu2026realwonder}                              & 0.804 & 0.424 & 0.614 & 94.9 \\
PhysOmni~\cite{zhang2026physomniphysicsgroundedmultiobjectscene} & \underline{0.811} & 0.229 & 0.520 & 69.2 \\
VDAWorld~\cite{omahony2025vdaworld}                              & \textbf{0.940} & 0.475 & 0.707 & 71.8 \\
\textbf{\paper\ (Ours)}                                          & 0.747 & \textbf{0.875} & \textbf{0.811} & \textbf{100.0} \\
\bottomrule
\end{tabular}
\caption{\textbf{Results on Morpheus}~\cite{tragoudaras2025evaluating} \textbf{over valid runs only.} Same runs as \cref{tab:morpheus}; scores are averaged over the valid runs of each repetition and then over repetitions.}
\label{tab:supp:morpheus_valid}
\end{table}

\subsection{Additional Qualitative Results}
\label{sec:supp:qualitative}

\cref{fig:supp:qualitative} extends \cref{fig:qualitative}: for each of its scenes it shows the videos generated by \paper and by all baselines.

\begin{figure*}[p]
\centering
\setlength{\tabcolsep}{0pt}
\setlength{\fboxsep}{0pt}
\renewcommand{\arraystretch}{0}
\def\sqw{0.1628\linewidth}
\def\sqh{0.0916\linewidth}
\providecommand{\sqc}[1]{\raisebox{-.5\height}{#1}}
\providecommand{\sqimg}[1]{\sqc{\includegraphics[width=\sqw,height=\sqh]{fig/qualitative_supp/#1.jpg}}}
\providecommand{\sqmissing}{\sqc{\colorbox{black!10}{\parbox[b][\sqh][c]{\dimexpr\sqw*3+2pt\relax}{\centering\fontsize{8}{9.6}\selectfont\color{black!55}Video not generated}}}}
\providecommand{\sqhead}[1]{\fontsize{8}{9.6}\selectfont\rule[-2.9pt]{0pt}{10.4pt}#1}
\providecommand{\sqprompt}[1]{\sqc{\parbox[b][\sqh][c]{2.6\dimexpr\sqw\relax}{\raggedright\fontsize{8}{9.6}\selectfont\itshape ``#1''}}}
\begin{tabular}{@{}c@{\hspace{1pt}}c@{\hspace{1pt}}c@{\hspace{6pt}}c@{\hspace{1pt}}c@{\hspace{1pt}}c@{}}
\multicolumn{6}{c}{\sqimg{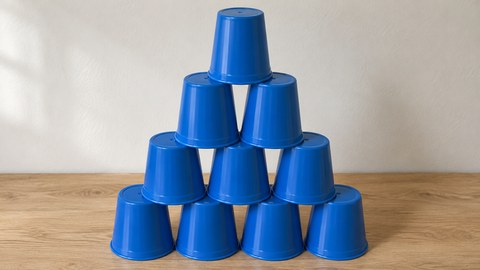}\hspace{6pt}\sqprompt{A human hand reaches in from the right edge of the frame and pulls the rightmost cup of the bottom row out sideways.}} \\\noalign{\vskip 3pt}
\multicolumn{3}{c@{\hspace{6pt}}}{\sqhead{\textbf{Ours}}} & \multicolumn{3}{c}{\sqhead{MiniMax-H3}} \\
\sqimg{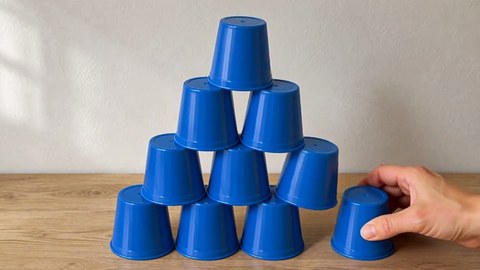} & \sqimg{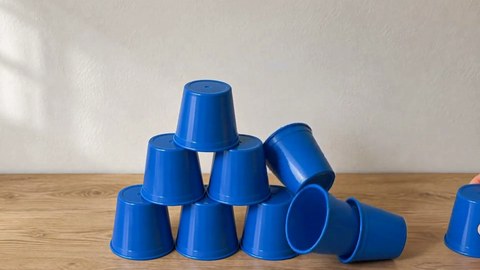} & \sqimg{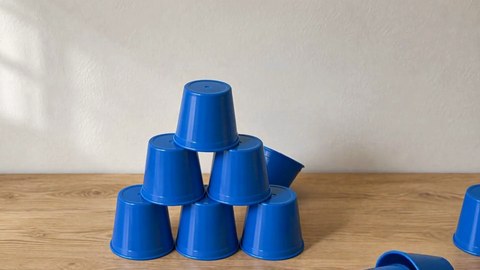} & \sqimg{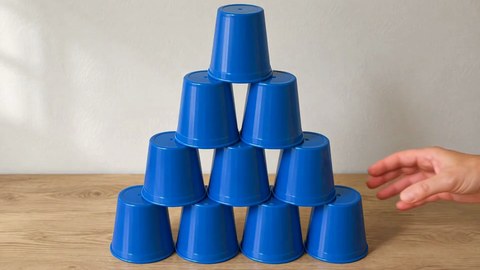} & \sqimg{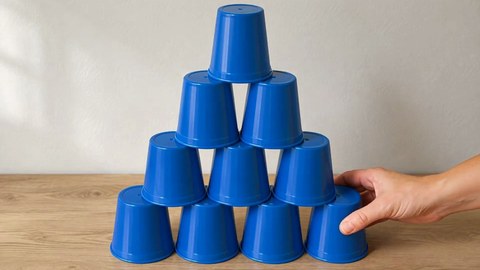} & \sqimg{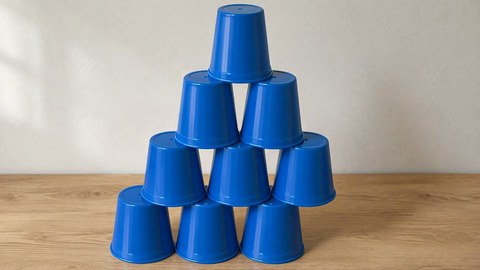} \\\noalign{\vskip 2pt}
\multicolumn{3}{c@{\hspace{6pt}}}{\sqhead{Cosmos3-Super}} & \multicolumn{3}{c}{\sqhead{Wan2.2-VACE}} \\
\sqimg{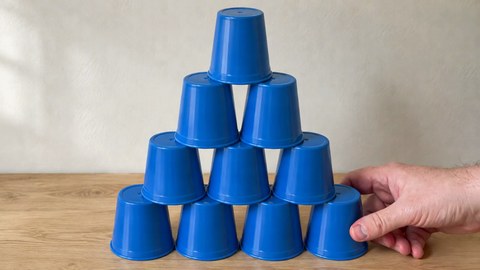} & \sqimg{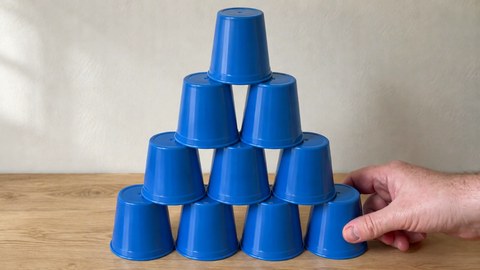} & \sqimg{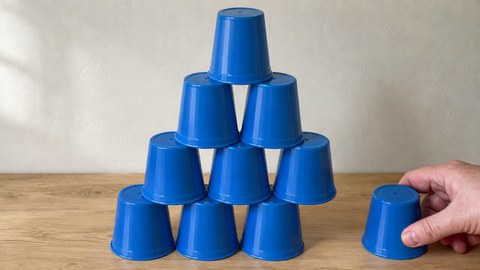} & \sqimg{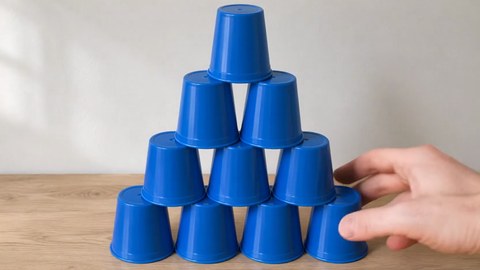} & \sqimg{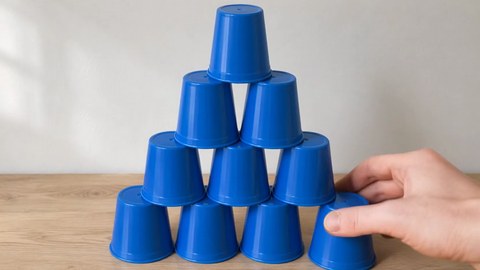} & \sqimg{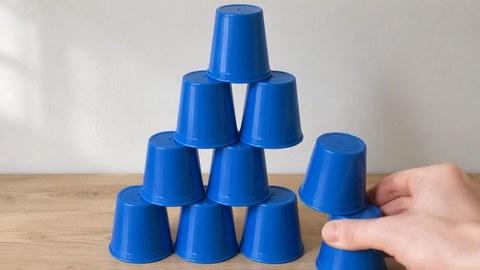} \\\noalign{\vskip 2pt}
\multicolumn{3}{c@{\hspace{6pt}}}{\sqhead{PhysAgent}} & \multicolumn{3}{c}{\sqhead{PhysOmni}} \\
\sqimg{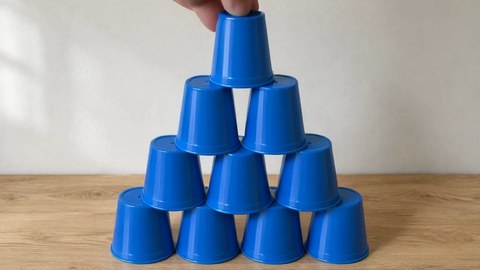} & \sqimg{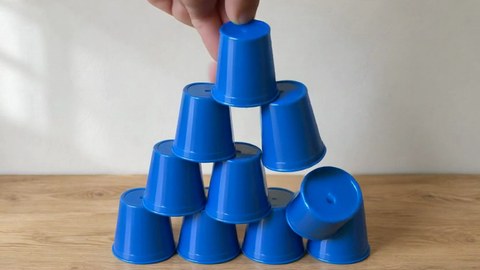} & \sqimg{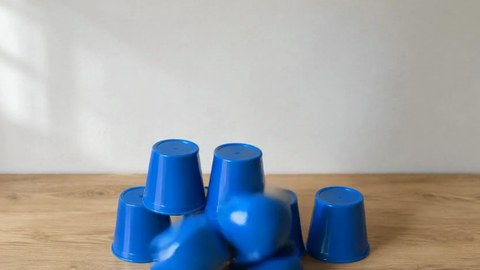} & \multicolumn{3}{c}{\sqmissing} \\\noalign{\vskip 2pt}
\multicolumn{3}{c@{\hspace{6pt}}}{\sqhead{RealWonder}} & \multicolumn{3}{c}{\sqhead{VDAWorld}} \\
\sqimg{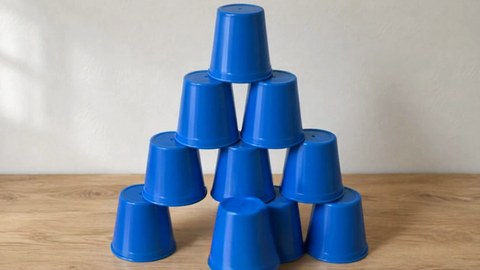} & \sqimg{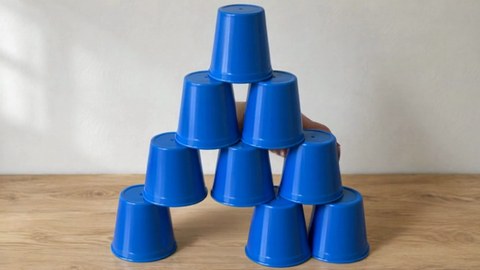} & \sqimg{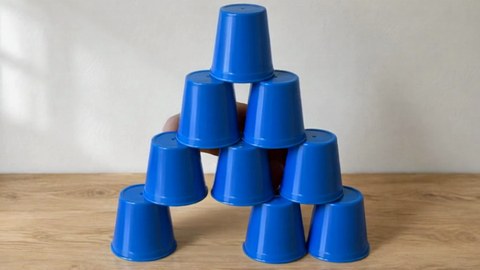} & \sqimg{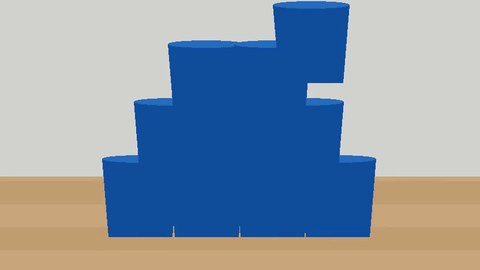} & \sqimg{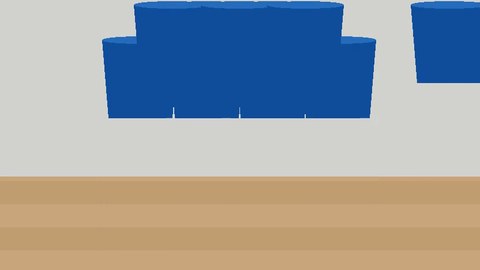} & \sqimg{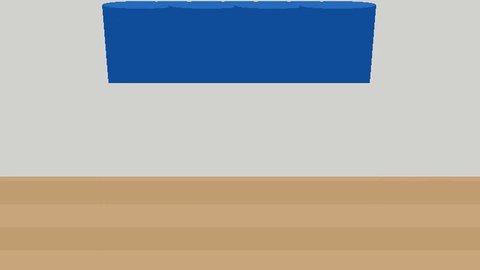} \\\noalign{\vskip 2pt}
\end{tabular}
\par\vspace{14pt}
\begin{tabular}{@{}c@{\hspace{1pt}}c@{\hspace{1pt}}c@{\hspace{6pt}}c@{\hspace{1pt}}c@{\hspace{1pt}}c@{}}
\multicolumn{6}{c}{\sqimg{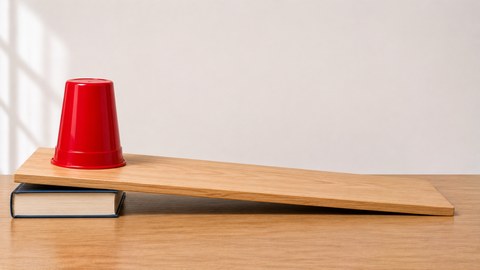}\hspace{6pt}\sqprompt{A yellow ball is hidden under the red cup. A human hand reaches in from the right edge of the frame and lifts the cup straight up.}} \\\noalign{\vskip 3pt}
\multicolumn{3}{c@{\hspace{6pt}}}{\sqhead{\textbf{Ours}}} & \multicolumn{3}{c}{\sqhead{MiniMax-H3}} \\
\sqimg{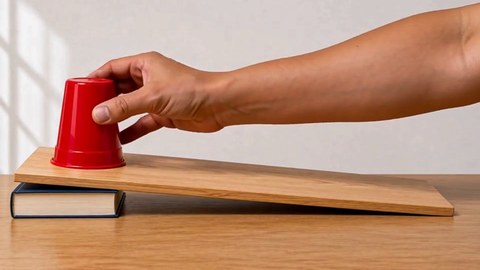} & \sqimg{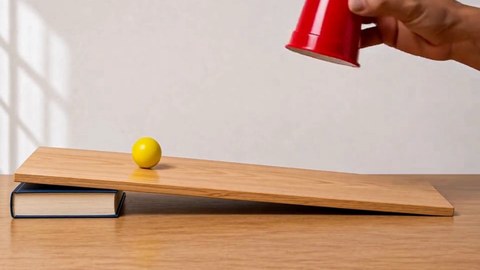} & \sqimg{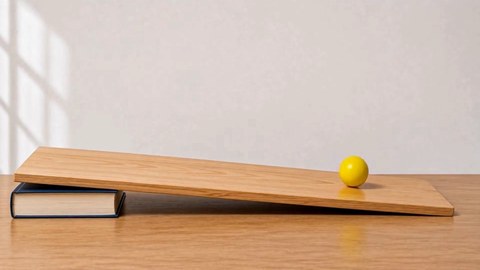} & \sqimg{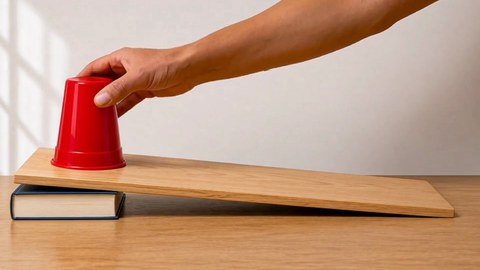} & \sqimg{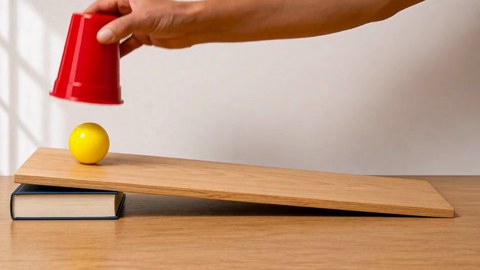} & \sqimg{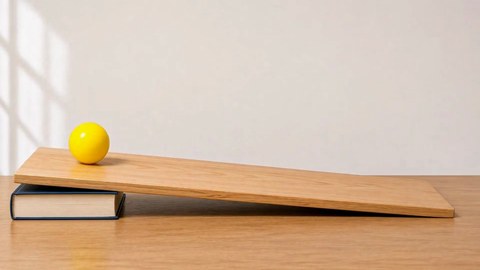} \\\noalign{\vskip 2pt}
\multicolumn{3}{c@{\hspace{6pt}}}{\sqhead{Cosmos3-Super}} & \multicolumn{3}{c}{\sqhead{Wan2.2-VACE}} \\
\sqimg{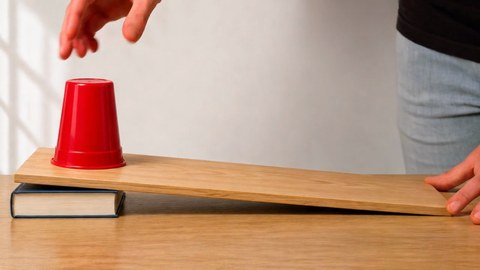} & \sqimg{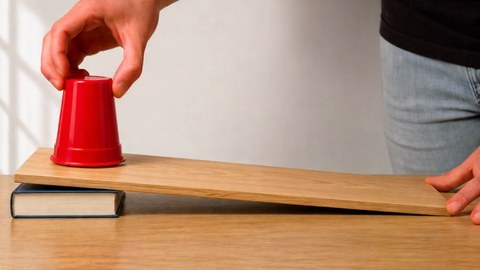} & \sqimg{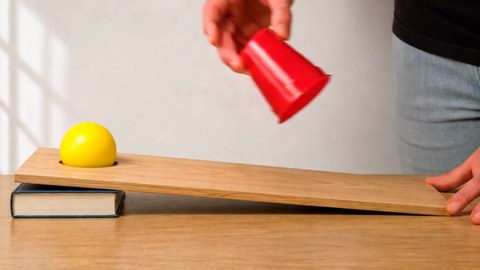} & \sqimg{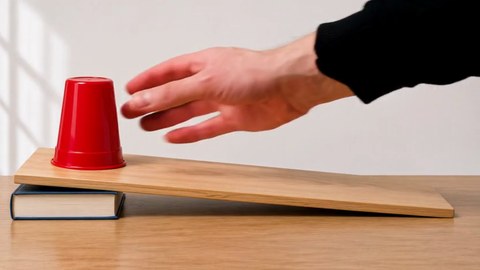} & \sqimg{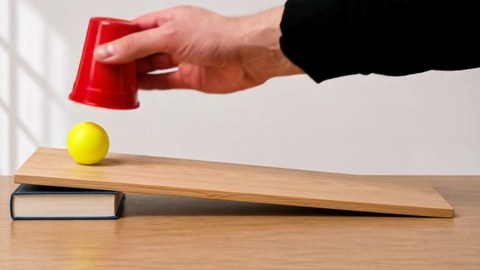} & \sqimg{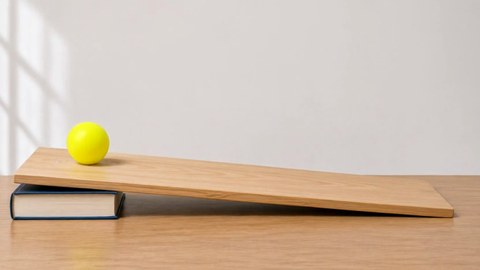} \\\noalign{\vskip 2pt}
\multicolumn{3}{c@{\hspace{6pt}}}{\sqhead{PhysAgent}} & \multicolumn{3}{c}{\sqhead{PhysOmni}} \\
\sqimg{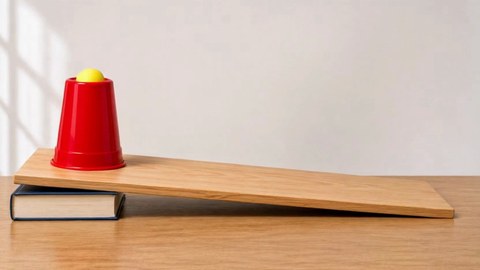} & \sqimg{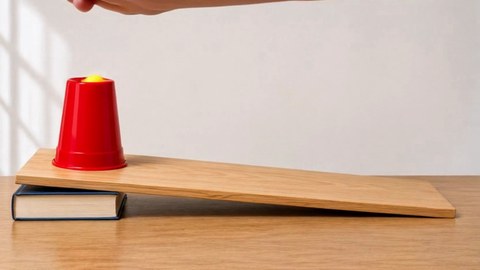} & \sqimg{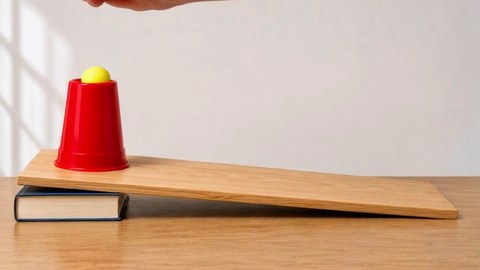} & \sqimg{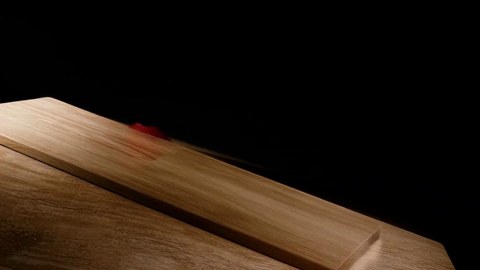} & \sqimg{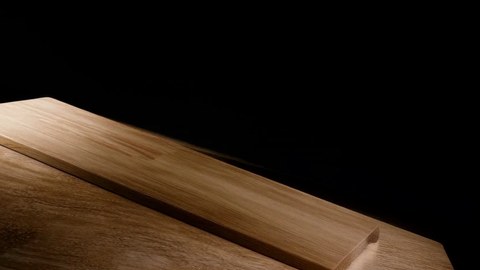} & \sqimg{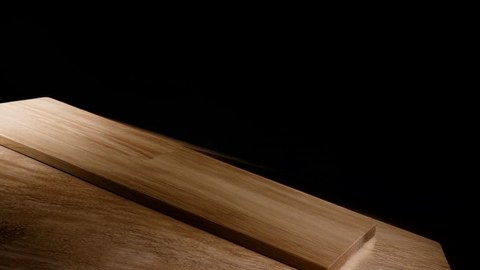} \\\noalign{\vskip 2pt}
\multicolumn{3}{c@{\hspace{6pt}}}{\sqhead{RealWonder}} & \multicolumn{3}{c}{\sqhead{VDAWorld}} \\
\multicolumn{3}{c@{\hspace{6pt}}}{\sqmissing} & \sqimg{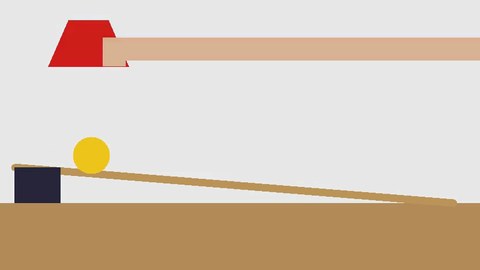} & \sqimg{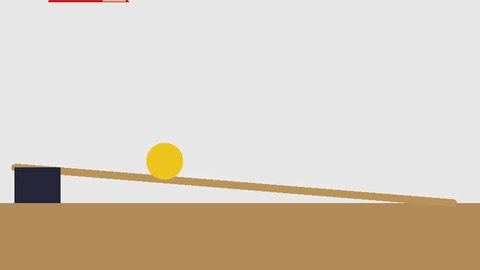} & \sqimg{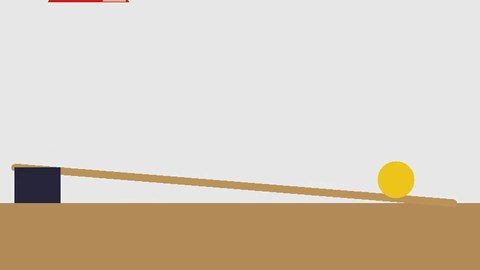} \\\noalign{\vskip 2pt}
\end{tabular}
\caption{\textbf{Extended qualitative comparison on \bench.} For each scene of \cref{fig:qualitative} we show the input image and the prompt (top), followed by three frames of the video generated by \paper and by every baseline. Gray boxes mark scenes for which a baseline did not produce a video.}
\label{fig:supp:qualitative}
\end{figure*}

\begin{figure*}[p]
\centering
\setlength{\tabcolsep}{0pt}
\setlength{\fboxsep}{0pt}
\renewcommand{\arraystretch}{0}
\def\sqw{0.1628\linewidth}
\def\sqh{0.0916\linewidth}
\providecommand{\sqc}[1]{\raisebox{-.5\height}{#1}}
\providecommand{\sqimg}[1]{\sqc{\includegraphics[width=\sqw,height=\sqh]{fig/qualitative_supp/#1.jpg}}}
\providecommand{\sqmissing}{\sqc{\colorbox{black!10}{\parbox[b][\sqh][c]{\dimexpr\sqw*3+2pt\relax}{\centering\fontsize{8}{9.6}\selectfont\color{black!55}Video not generated}}}}
\providecommand{\sqhead}[1]{\fontsize{8}{9.6}\selectfont\rule[-2.9pt]{0pt}{10.4pt}#1}
\providecommand{\sqprompt}[1]{\sqc{\parbox[b][\sqh][c]{2.6\dimexpr\sqw\relax}{\raggedright\fontsize{8}{9.6}\selectfont\itshape ``#1''}}}
\begin{tabular}{@{}c@{\hspace{1pt}}c@{\hspace{1pt}}c@{\hspace{6pt}}c@{\hspace{1pt}}c@{\hspace{1pt}}c@{}}
\multicolumn{6}{c}{\sqimg{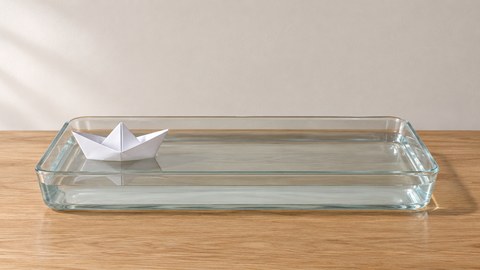}\hspace{6pt}\sqprompt{A human hand holding a hairdryer reaches in from the left edge of the frame and blows air at the paper boat.}} \\\noalign{\vskip 3pt}
\multicolumn{3}{c@{\hspace{6pt}}}{\sqhead{\textbf{Ours}}} & \multicolumn{3}{c}{\sqhead{MiniMax-H3}} \\
\sqimg{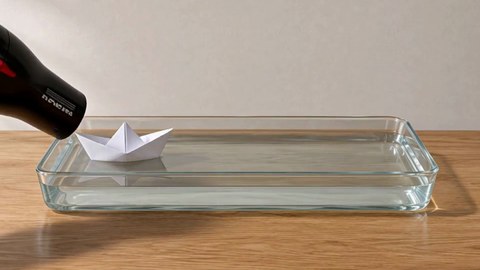} & \sqimg{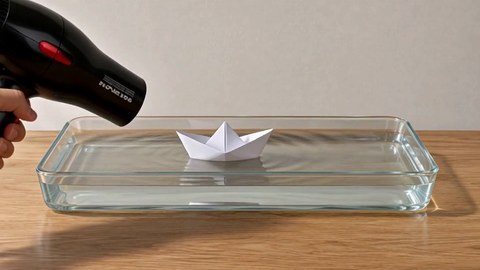} & \sqimg{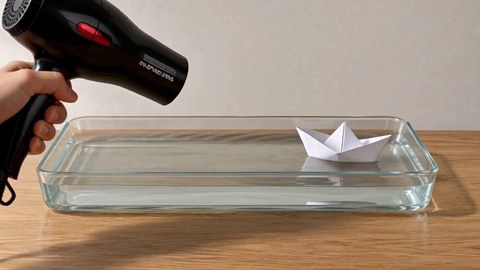} & \sqimg{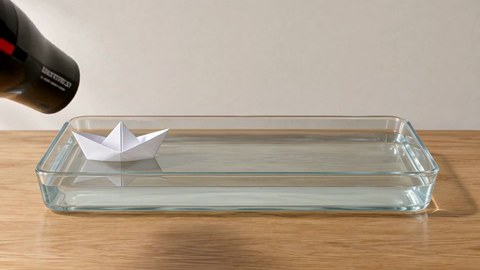} & \sqimg{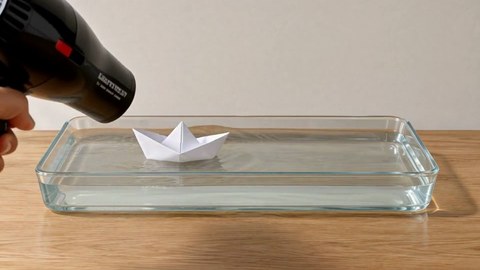} & \sqimg{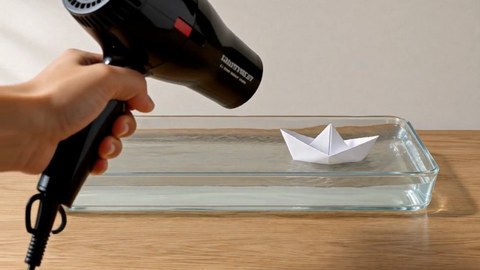} \\\noalign{\vskip 2pt}
\multicolumn{3}{c@{\hspace{6pt}}}{\sqhead{Cosmos3-Super}} & \multicolumn{3}{c}{\sqhead{Wan2.2-VACE}} \\
\sqimg{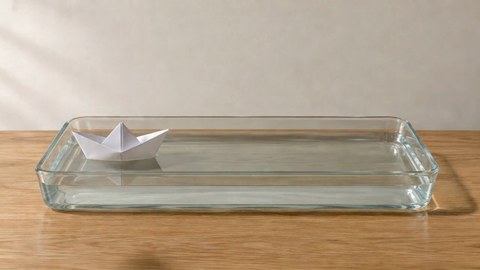} & \sqimg{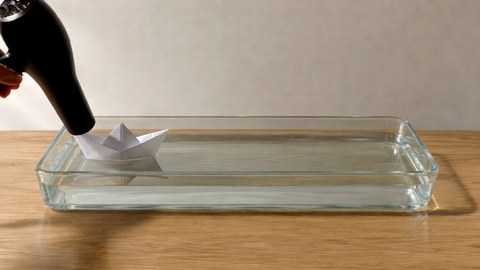} & \sqimg{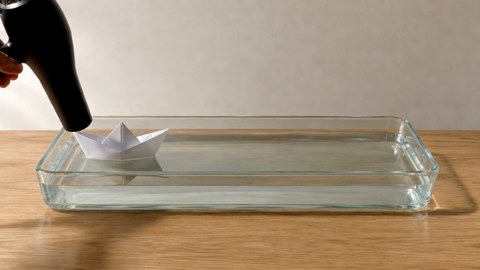} & \sqimg{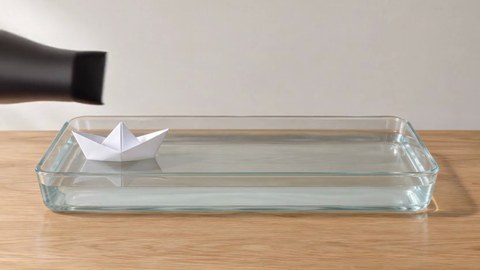} & \sqimg{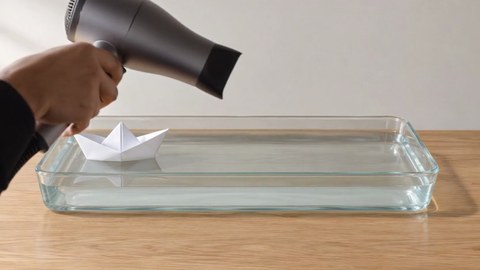} & \sqimg{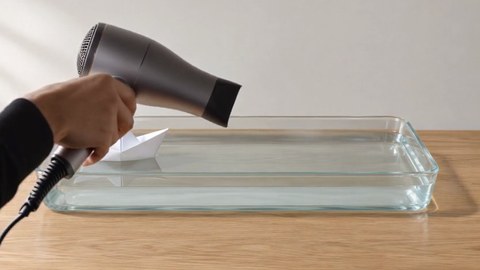} \\\noalign{\vskip 2pt}
\multicolumn{3}{c@{\hspace{6pt}}}{\sqhead{PhysAgent}} & \multicolumn{3}{c}{\sqhead{PhysOmni}} \\
\multicolumn{3}{c@{\hspace{6pt}}}{\sqmissing} & \sqimg{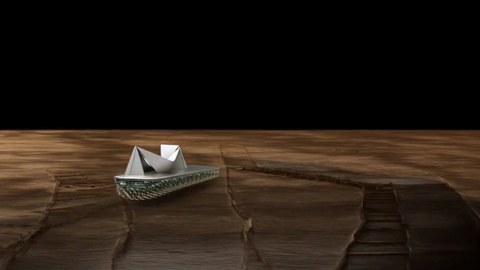} & \sqimg{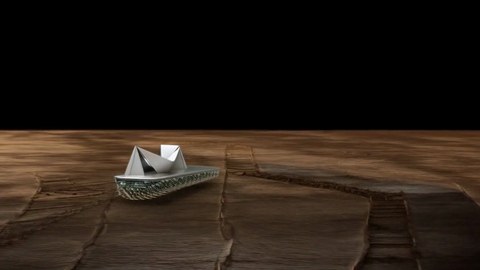} & \sqimg{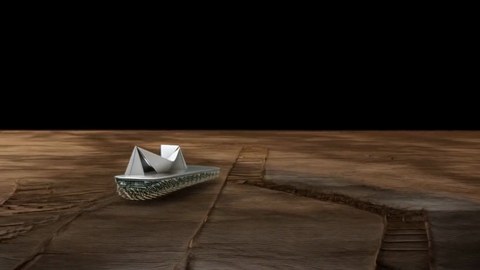} \\\noalign{\vskip 2pt}
\multicolumn{3}{c@{\hspace{6pt}}}{\sqhead{RealWonder}} & \multicolumn{3}{c}{\sqhead{VDAWorld}} \\
\sqimg{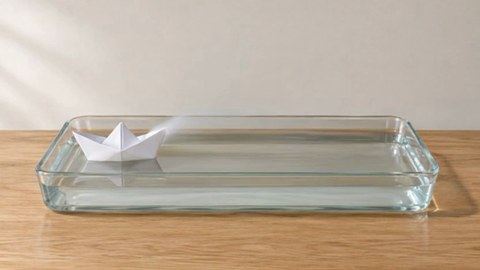} & \sqimg{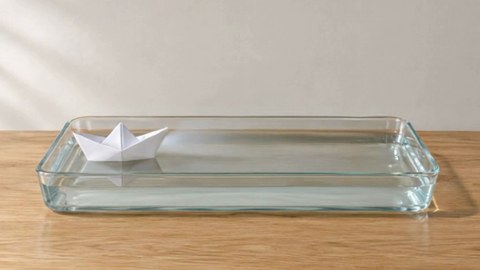} & \sqimg{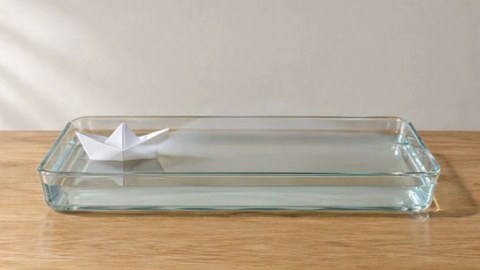} & \sqimg{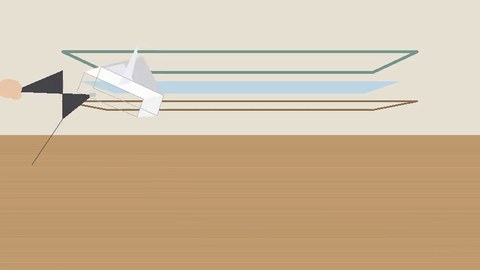} & \sqimg{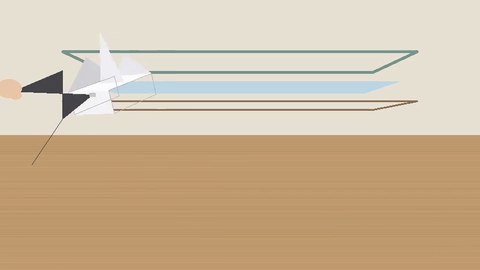} & \sqimg{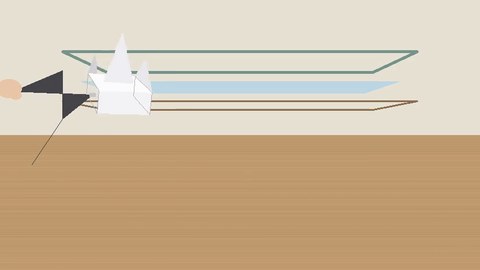} \\\noalign{\vskip 2pt}
\end{tabular}
\par\vspace{14pt}
\begin{tabular}{@{}c@{\hspace{1pt}}c@{\hspace{1pt}}c@{\hspace{6pt}}c@{\hspace{1pt}}c@{\hspace{1pt}}c@{}}
\multicolumn{6}{c}{\sqimg{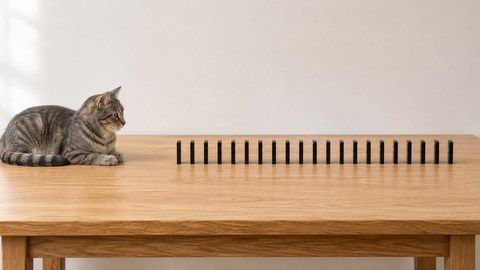}\hspace{6pt}\sqprompt{The cat stretches out its front paw and pushes the first domino over to the right.}} \\\noalign{\vskip 3pt}
\multicolumn{3}{c@{\hspace{6pt}}}{\sqhead{\textbf{Ours}}} & \multicolumn{3}{c}{\sqhead{MiniMax-H3}} \\
\sqimg{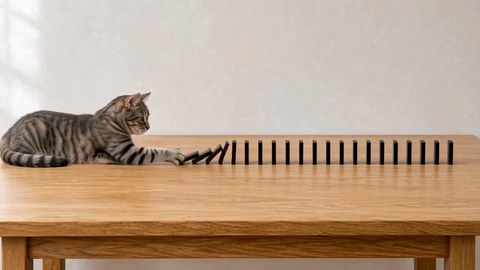} & \sqimg{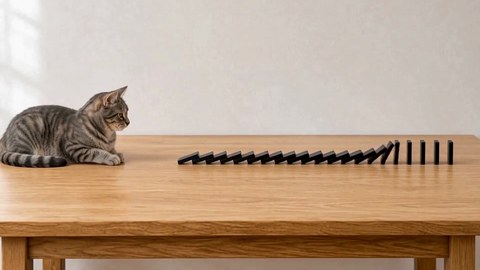} & \sqimg{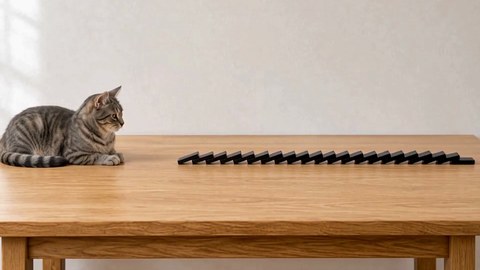} & \sqimg{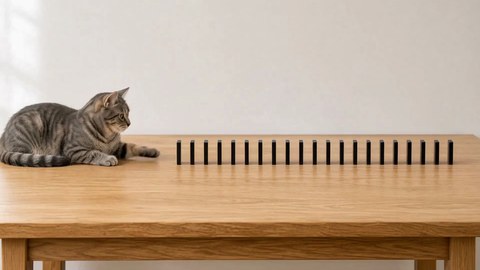} & \sqimg{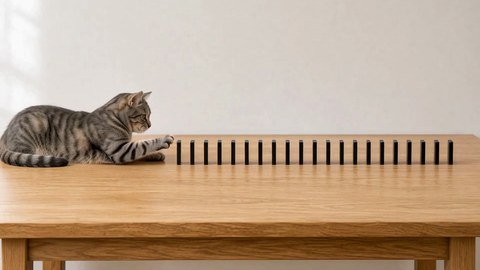} & \sqimg{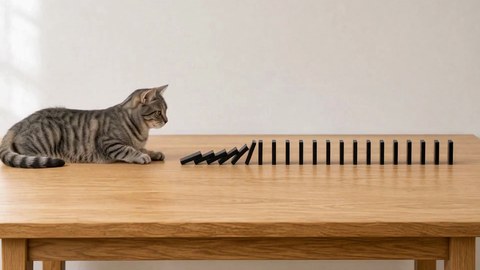} \\\noalign{\vskip 2pt}
\multicolumn{3}{c@{\hspace{6pt}}}{\sqhead{Cosmos3-Super}} & \multicolumn{3}{c}{\sqhead{Wan2.2-VACE}} \\
\sqimg{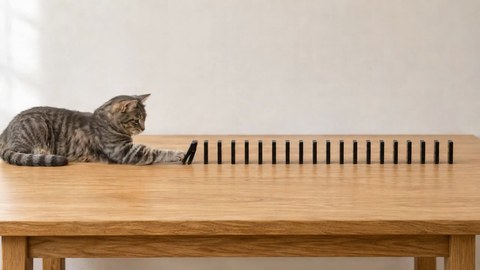} & \sqimg{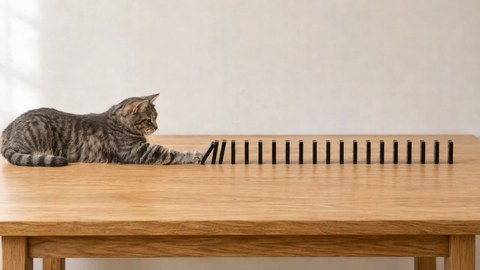} & \sqimg{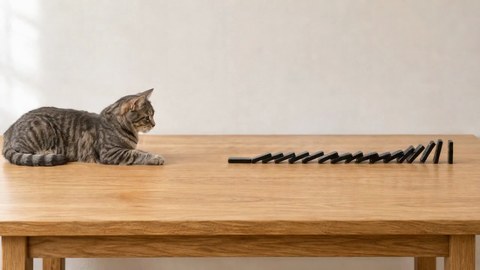} & \sqimg{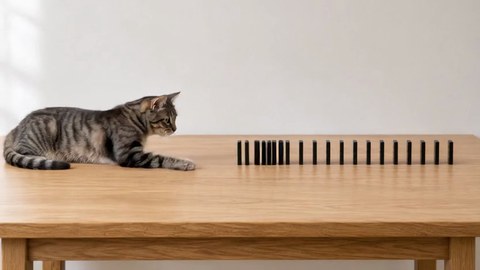} & \sqimg{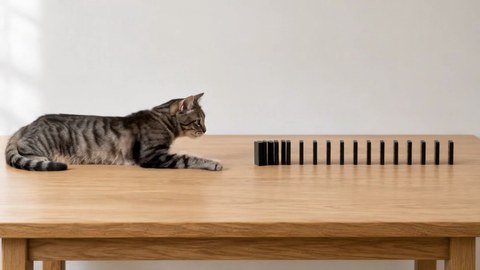} & \sqimg{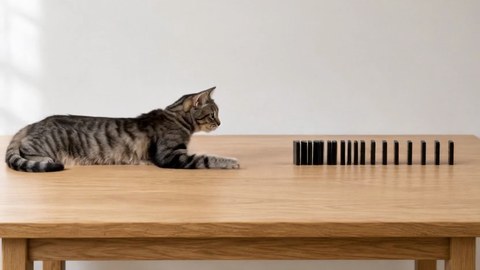} \\\noalign{\vskip 2pt}
\multicolumn{3}{c@{\hspace{6pt}}}{\sqhead{PhysAgent}} & \multicolumn{3}{c}{\sqhead{PhysOmni}} \\
\sqimg{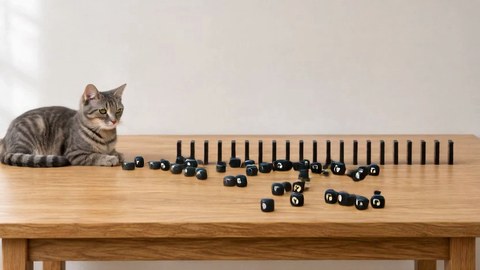} & \sqimg{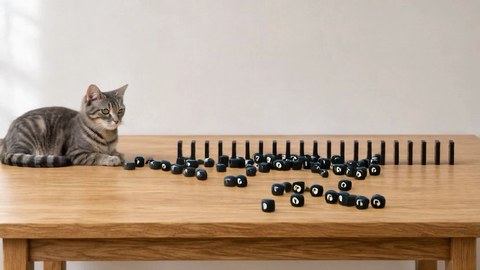} & \sqimg{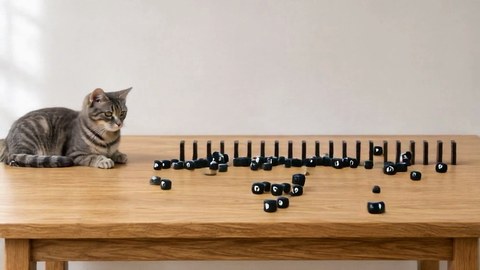} & \sqimg{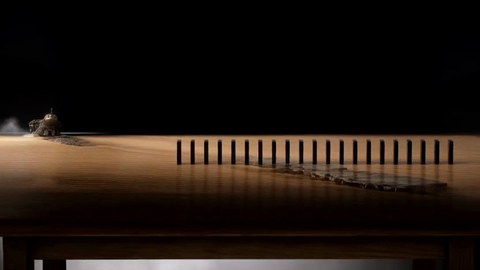} & \sqimg{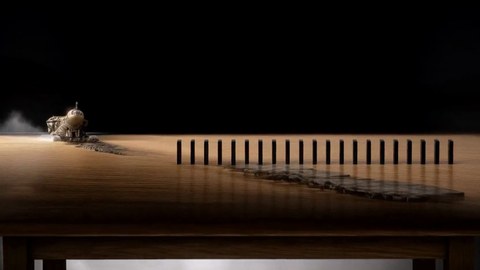} & \sqimg{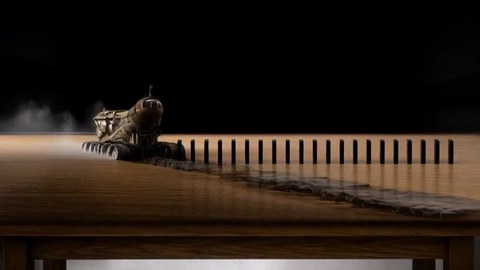} \\\noalign{\vskip 2pt}
\multicolumn{3}{c@{\hspace{6pt}}}{\sqhead{RealWonder}} & \multicolumn{3}{c}{\sqhead{VDAWorld}} \\
\sqimg{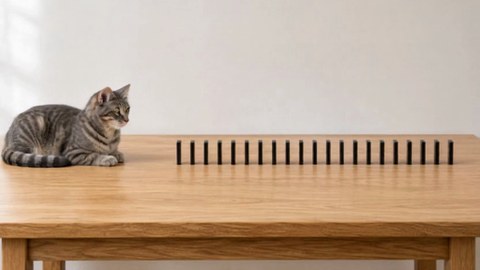} & \sqimg{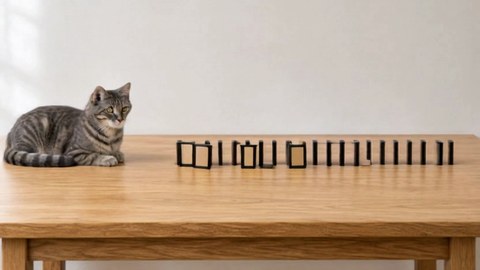} & \sqimg{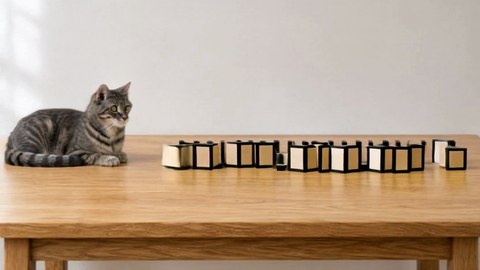} & \sqimg{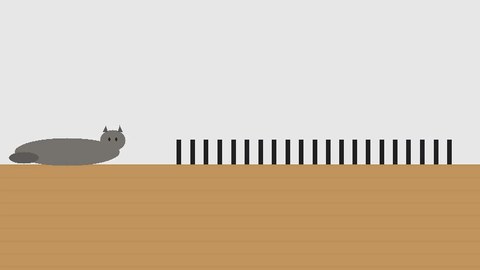} & \sqimg{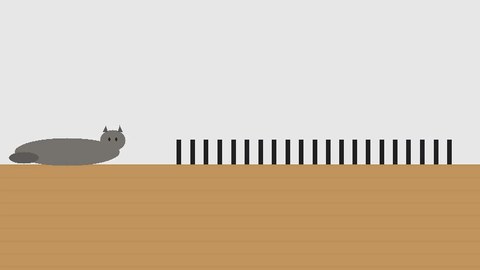} & \sqimg{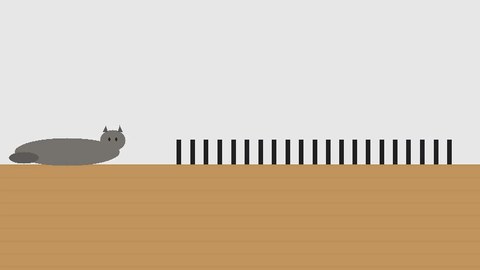} \\\noalign{\vskip 2pt}
\end{tabular}
\ContinuedFloat
\caption{\textbf{Extended qualitative comparison on \bench} (continued).}
\end{figure*}

\begin{figure*}[p]
\centering
\setlength{\tabcolsep}{0pt}
\setlength{\fboxsep}{0pt}
\renewcommand{\arraystretch}{0}
\def\sqw{0.1628\linewidth}
\def\sqh{0.0916\linewidth}
\providecommand{\sqc}[1]{\raisebox{-.5\height}{#1}}
\providecommand{\sqimg}[1]{\sqc{\includegraphics[width=\sqw,height=\sqh]{fig/qualitative_supp/#1.jpg}}}
\providecommand{\sqmissing}{\sqc{\colorbox{black!10}{\parbox[b][\sqh][c]{\dimexpr\sqw*3+2pt\relax}{\centering\fontsize{8}{9.6}\selectfont\color{black!55}Video not generated}}}}
\providecommand{\sqhead}[1]{\fontsize{8}{9.6}\selectfont\rule[-2.9pt]{0pt}{10.4pt}#1}
\providecommand{\sqprompt}[1]{\sqc{\parbox[b][\sqh][c]{2.6\dimexpr\sqw\relax}{\raggedright\fontsize{8}{9.6}\selectfont\itshape ``#1''}}}
\begin{tabular}{@{}c@{\hspace{1pt}}c@{\hspace{1pt}}c@{\hspace{6pt}}c@{\hspace{1pt}}c@{\hspace{1pt}}c@{}}
\multicolumn{6}{c}{\sqimg{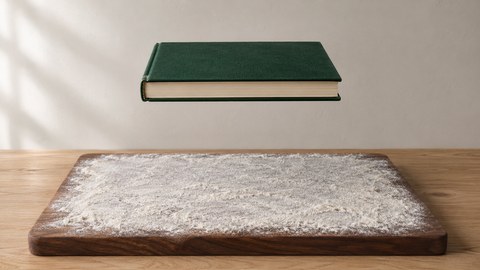}\hspace{6pt}\sqprompt{The book falls flat onto the layer of flour.}} \\\noalign{\vskip 3pt}
\multicolumn{3}{c@{\hspace{6pt}}}{\sqhead{\textbf{Ours}}} & \multicolumn{3}{c}{\sqhead{MiniMax-H3}} \\
\sqimg{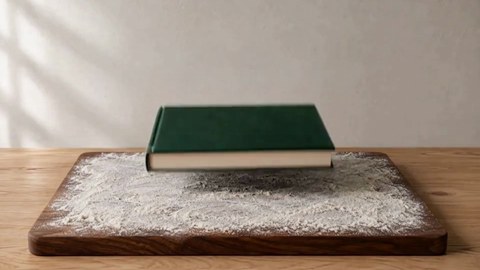} & \sqimg{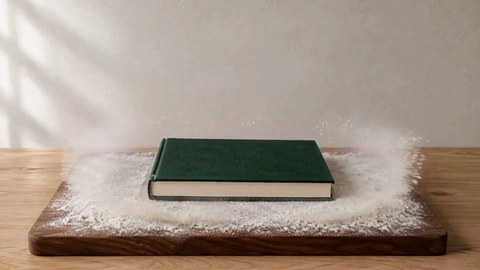} & \sqimg{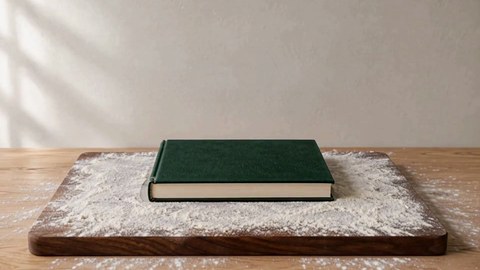} & \sqimg{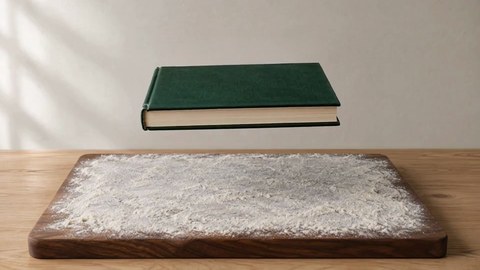} & \sqimg{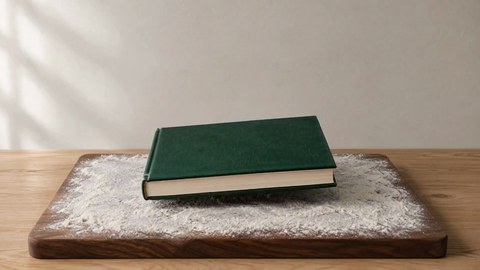} & \sqimg{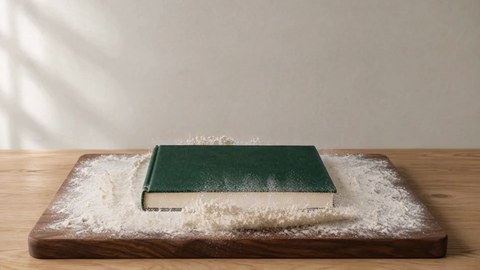} \\\noalign{\vskip 2pt}
\multicolumn{3}{c@{\hspace{6pt}}}{\sqhead{Cosmos3-Super}} & \multicolumn{3}{c}{\sqhead{Wan2.2-VACE}} \\
\sqimg{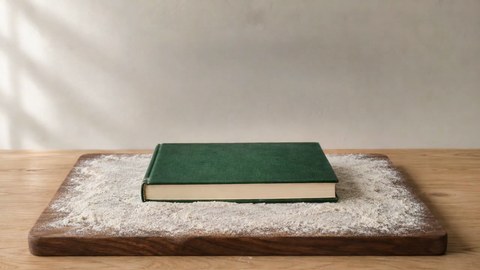} & \sqimg{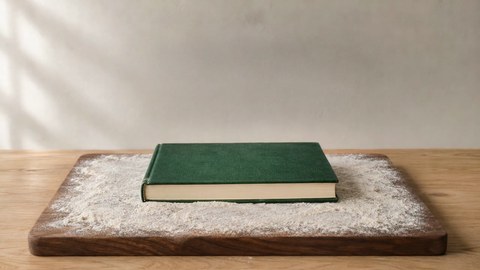} & \sqimg{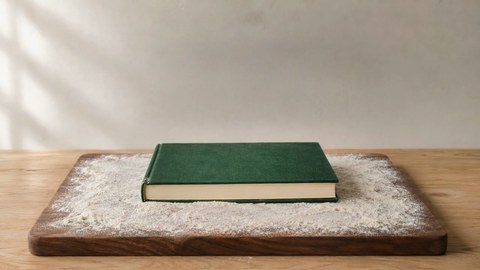} & \sqimg{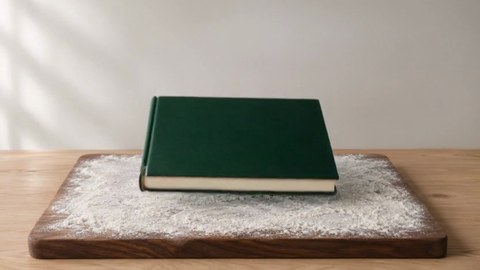} & \sqimg{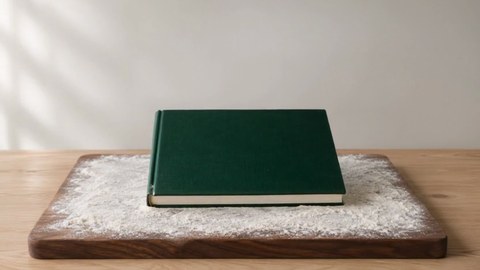} & \sqimg{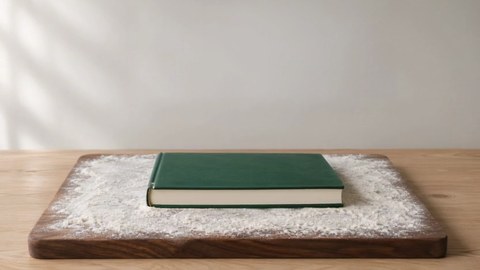} \\\noalign{\vskip 2pt}
\multicolumn{3}{c@{\hspace{6pt}}}{\sqhead{PhysAgent}} & \multicolumn{3}{c}{\sqhead{PhysOmni}} \\
\sqimg{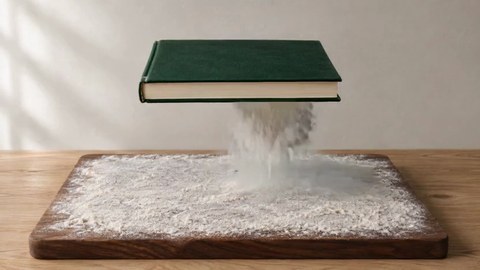} & \sqimg{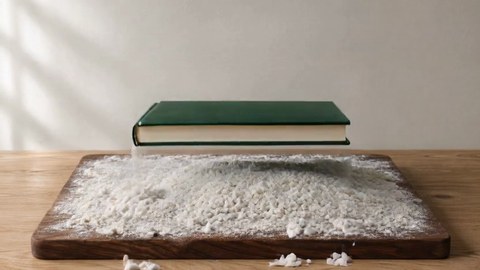} & \sqimg{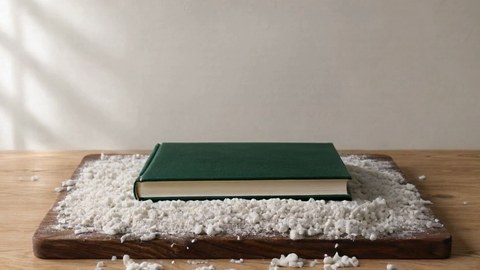} & \sqimg{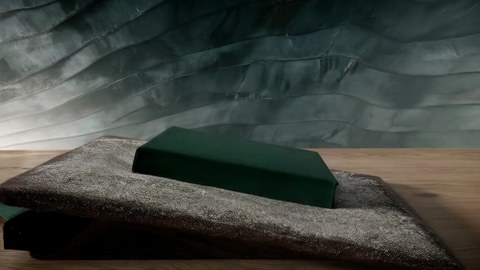} & \sqimg{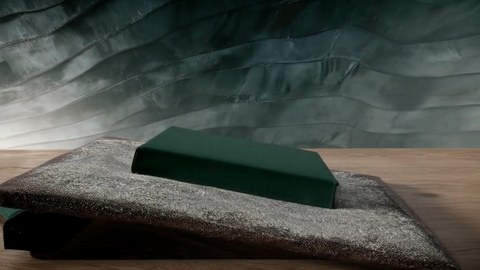} & \sqimg{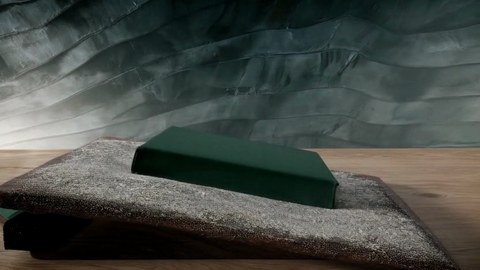} \\\noalign{\vskip 2pt}
\multicolumn{3}{c@{\hspace{6pt}}}{\sqhead{RealWonder}} & \multicolumn{3}{c}{\sqhead{VDAWorld}} \\
\sqimg{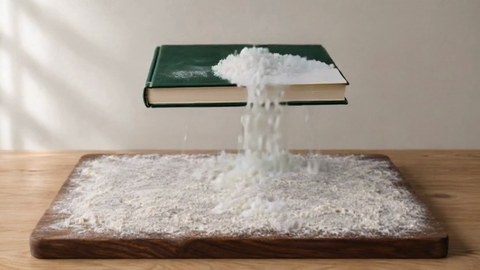} & \sqimg{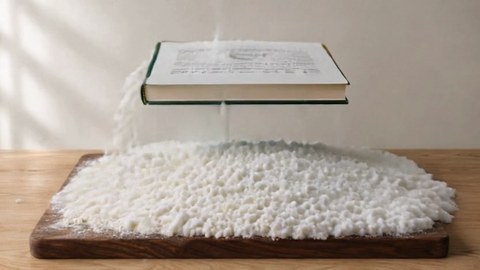} & \sqimg{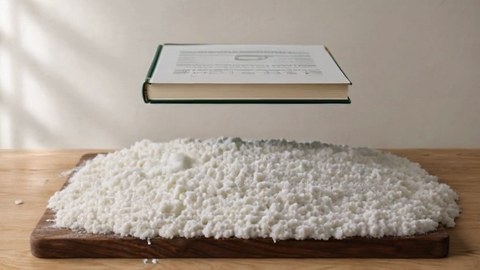} & \sqimg{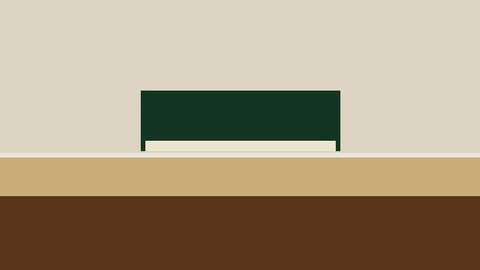} & \sqimg{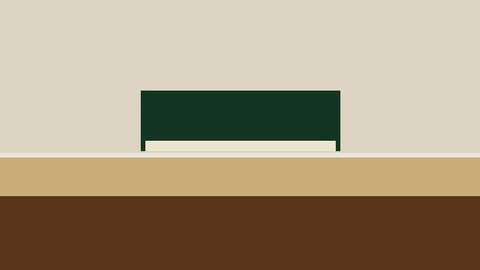} & \sqimg{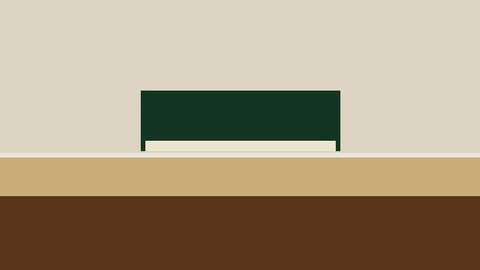} \\\noalign{\vskip 2pt}
\end{tabular}
\par\vspace{14pt}
\begin{tabular}{@{}c@{\hspace{1pt}}c@{\hspace{1pt}}c@{\hspace{6pt}}c@{\hspace{1pt}}c@{\hspace{1pt}}c@{}}
\multicolumn{6}{c}{\sqimg{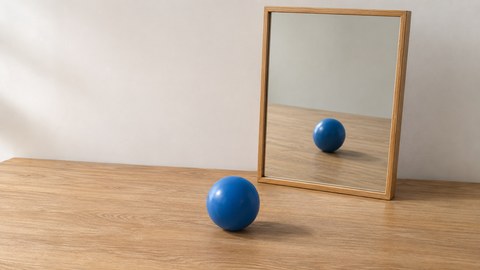}\hspace{6pt}\sqprompt{A red ball rolls in from the left edge of the frame toward the blue ball.}} \\\noalign{\vskip 3pt}
\multicolumn{3}{c@{\hspace{6pt}}}{\sqhead{\textbf{Ours}}} & \multicolumn{3}{c}{\sqhead{MiniMax-H3}} \\
\sqimg{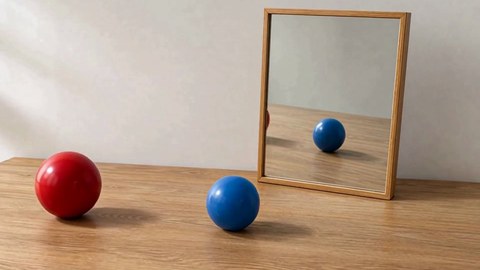} & \sqimg{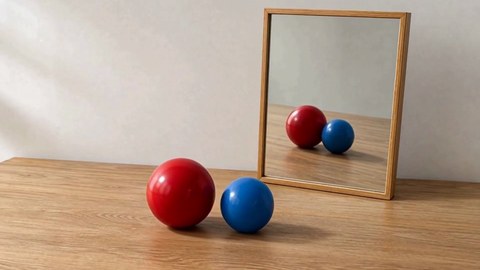} & \sqimg{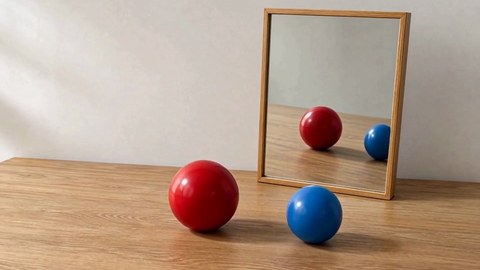} & \sqimg{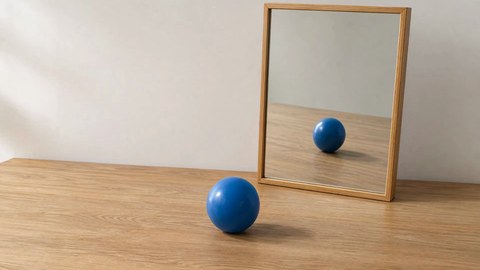} & \sqimg{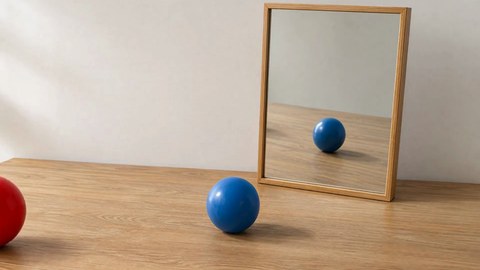} & \sqimg{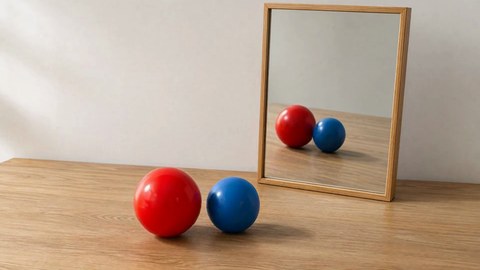} \\\noalign{\vskip 2pt}
\multicolumn{3}{c@{\hspace{6pt}}}{\sqhead{Cosmos3-Super}} & \multicolumn{3}{c}{\sqhead{Wan2.2-VACE}} \\
\sqimg{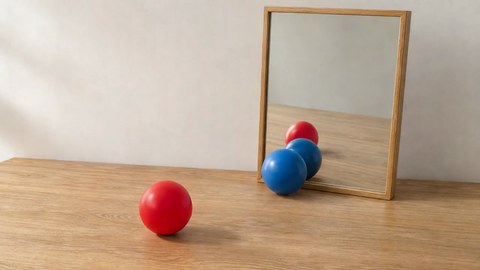} & \sqimg{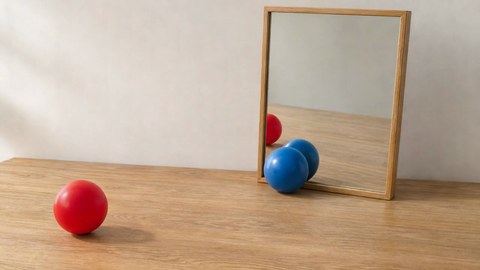} & \sqimg{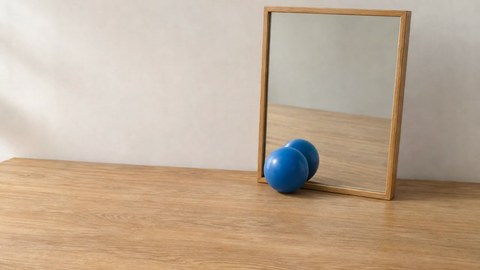} & \sqimg{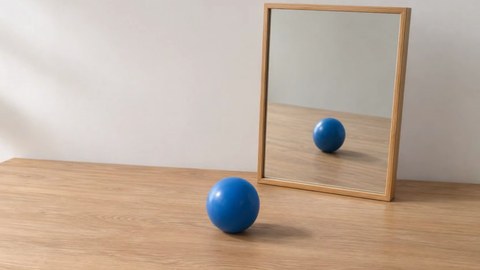} & \sqimg{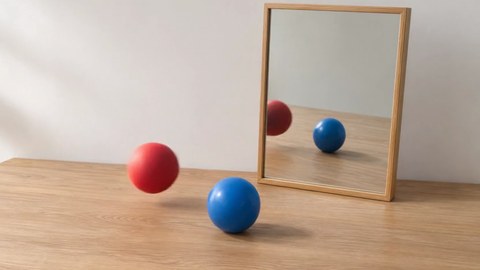} & \sqimg{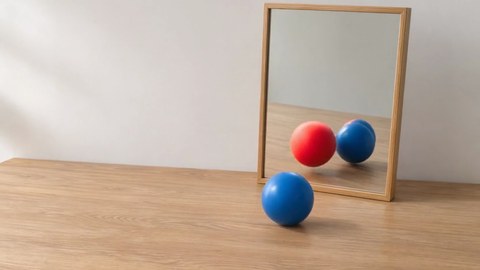} \\\noalign{\vskip 2pt}
\multicolumn{3}{c@{\hspace{6pt}}}{\sqhead{PhysAgent}} & \multicolumn{3}{c}{\sqhead{PhysOmni}} \\
\multicolumn{3}{c@{\hspace{6pt}}}{\sqmissing} & \sqimg{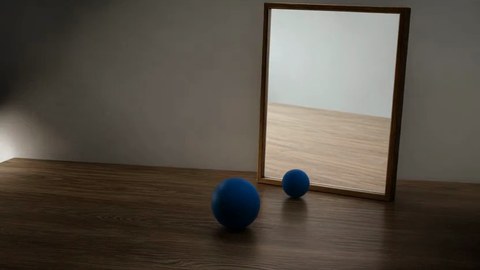} & \sqimg{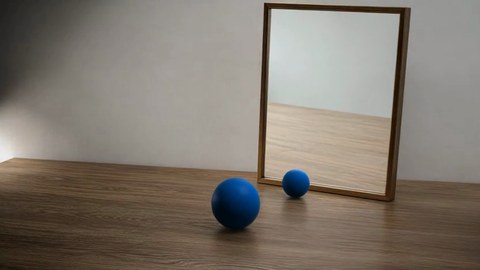} & \sqimg{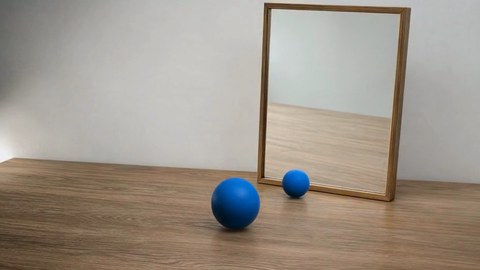} \\\noalign{\vskip 2pt}
\multicolumn{3}{c@{\hspace{6pt}}}{\sqhead{RealWonder}} & \multicolumn{3}{c}{\sqhead{VDAWorld}} \\
\sqimg{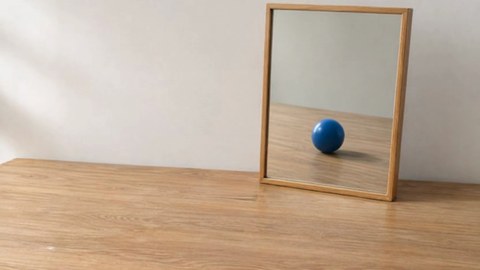} & \sqimg{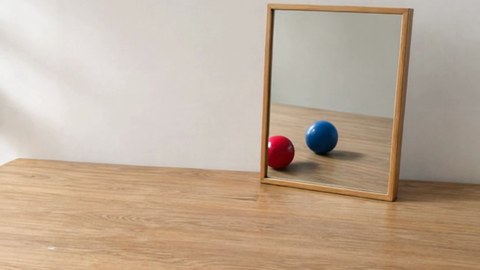} & \sqimg{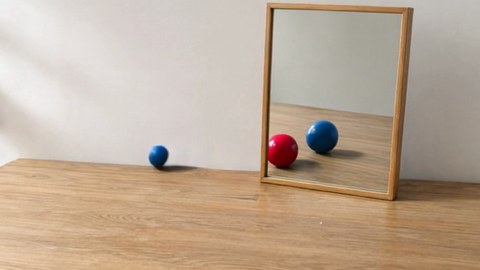} & \sqimg{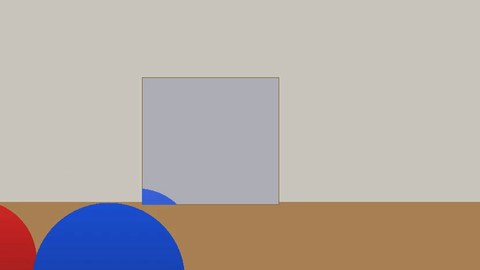} & \sqimg{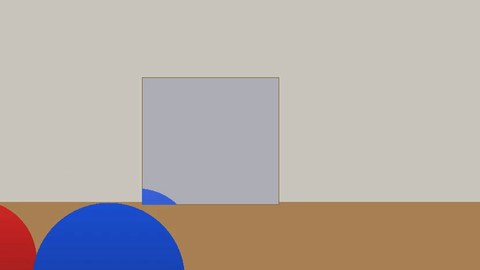} & \sqimg{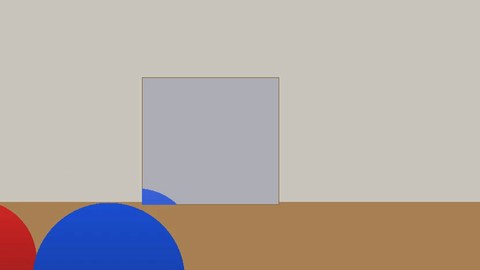} \\\noalign{\vskip 2pt}
\end{tabular}
\ContinuedFloat
\caption{\textbf{Extended qualitative comparison on \bench} (continued).}
\end{figure*}

\begin{figure*}[p]
\centering
\setlength{\tabcolsep}{0pt}
\setlength{\fboxsep}{0pt}
\renewcommand{\arraystretch}{0}
\def\sqw{0.1628\linewidth}
\def\sqh{0.0916\linewidth}
\providecommand{\sqc}[1]{\raisebox{-.5\height}{#1}}
\providecommand{\sqimg}[1]{\sqc{\includegraphics[width=\sqw,height=\sqh]{fig/qualitative_supp/#1.jpg}}}
\providecommand{\sqmissing}{\sqc{\colorbox{black!10}{\parbox[b][\sqh][c]{\dimexpr\sqw*3+2pt\relax}{\centering\fontsize{8}{9.6}\selectfont\color{black!55}Video not generated}}}}
\providecommand{\sqhead}[1]{\fontsize{8}{9.6}\selectfont\rule[-2.9pt]{0pt}{10.4pt}#1}
\providecommand{\sqprompt}[1]{\sqc{\parbox[b][\sqh][c]{2.6\dimexpr\sqw\relax}{\raggedright\fontsize{8}{9.6}\selectfont\itshape ``#1''}}}
\begin{tabular}{@{}c@{\hspace{1pt}}c@{\hspace{1pt}}c@{\hspace{6pt}}c@{\hspace{1pt}}c@{\hspace{1pt}}c@{}}
\multicolumn{6}{c}{\sqimg{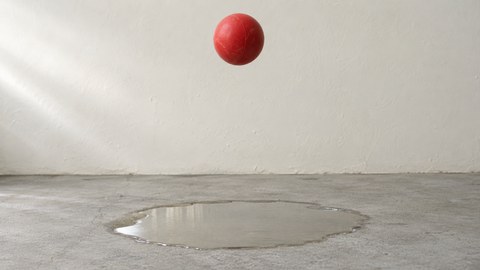}\hspace{6pt}\sqprompt{The red ball falls into the puddle.}} \\\noalign{\vskip 3pt}
\multicolumn{3}{c@{\hspace{6pt}}}{\sqhead{\textbf{Ours}}} & \multicolumn{3}{c}{\sqhead{MiniMax-H3}} \\
\sqimg{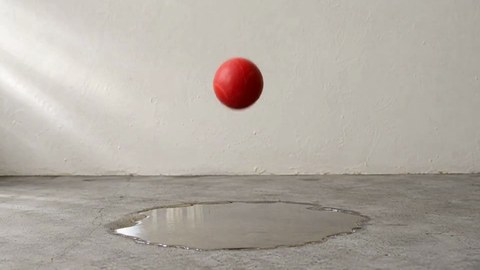} & \sqimg{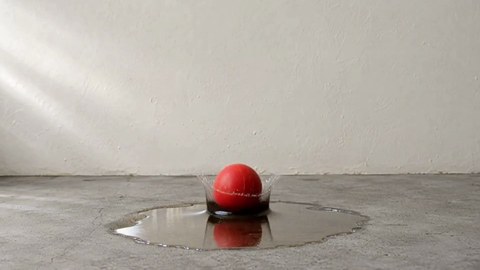} & \sqimg{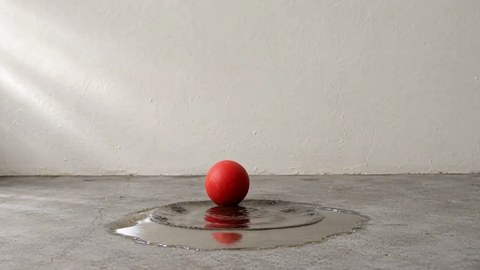} & \sqimg{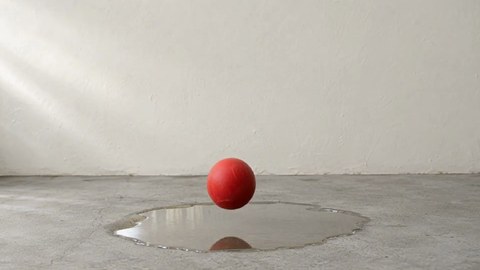} & \sqimg{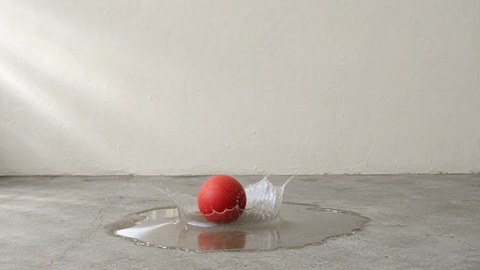} & \sqimg{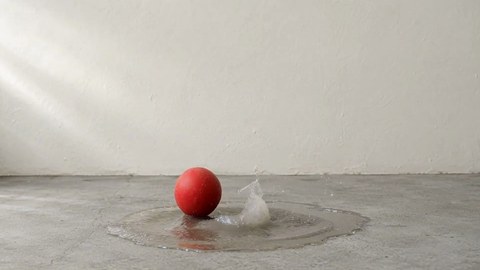} \\\noalign{\vskip 2pt}
\multicolumn{3}{c@{\hspace{6pt}}}{\sqhead{Cosmos3-Super}} & \multicolumn{3}{c}{\sqhead{Wan2.2-VACE}} \\
\sqimg{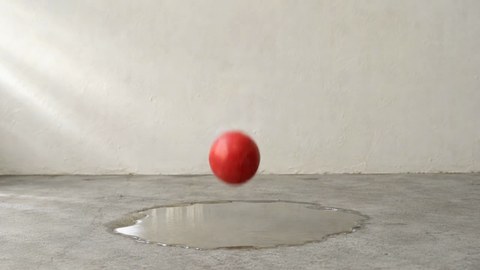} & \sqimg{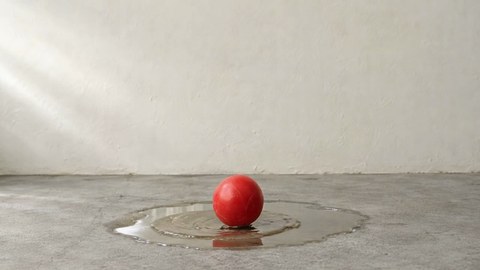} & \sqimg{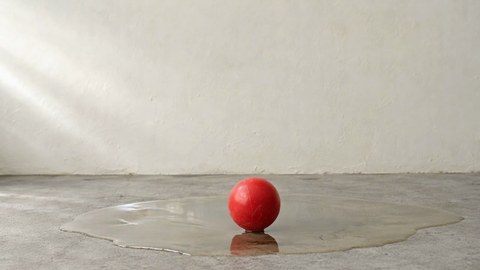} & \sqimg{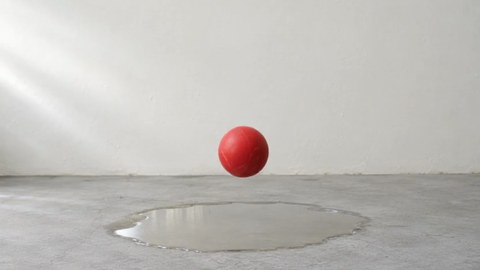} & \sqimg{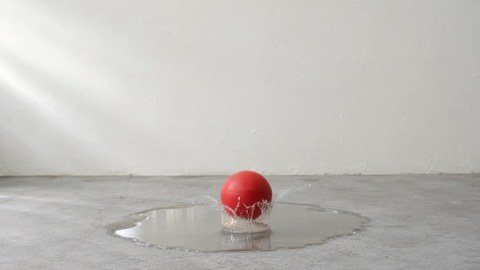} & \sqimg{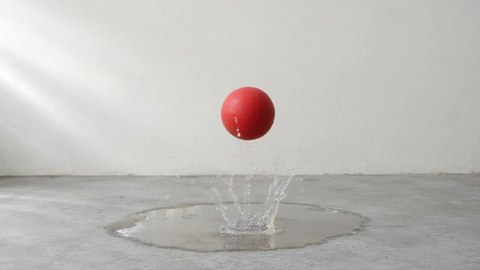} \\\noalign{\vskip 2pt}
\multicolumn{3}{c@{\hspace{6pt}}}{\sqhead{PhysAgent}} & \multicolumn{3}{c}{\sqhead{PhysOmni}} \\
\sqimg{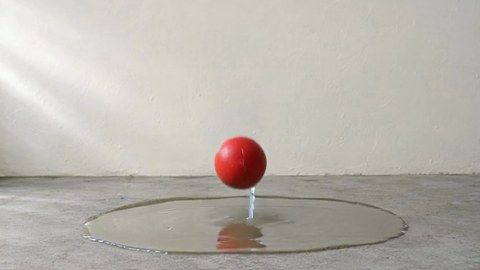} & \sqimg{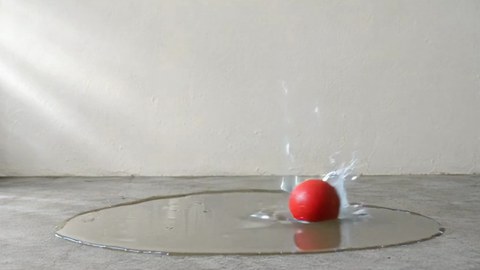} & \sqimg{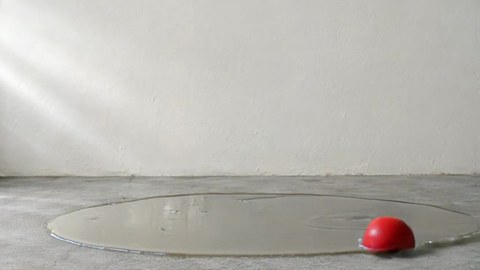} & \sqimg{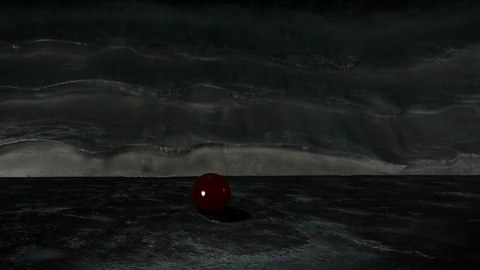} & \sqimg{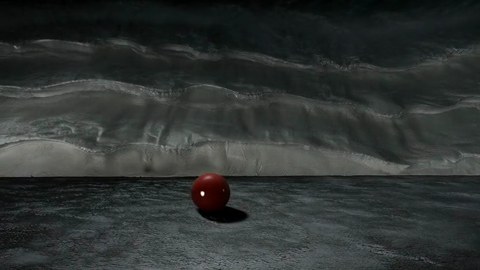} & \sqimg{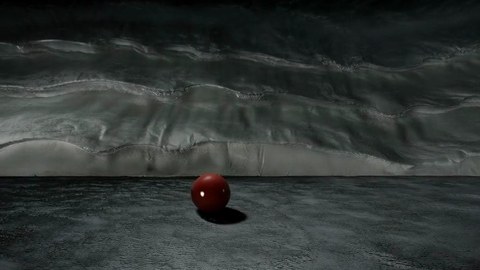} \\\noalign{\vskip 2pt}
\multicolumn{3}{c@{\hspace{6pt}}}{\sqhead{RealWonder}} & \multicolumn{3}{c}{\sqhead{VDAWorld}} \\
\sqimg{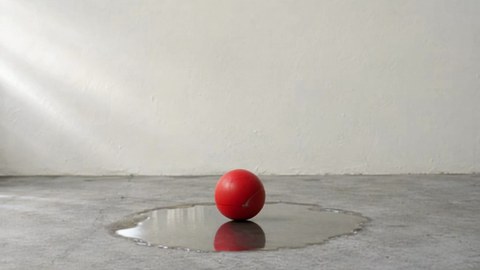} & \sqimg{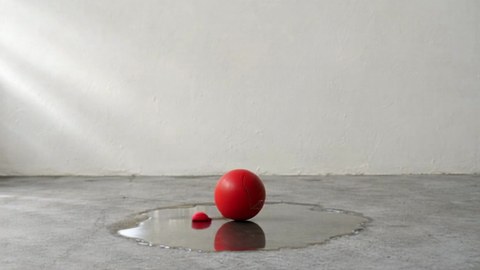} & \sqimg{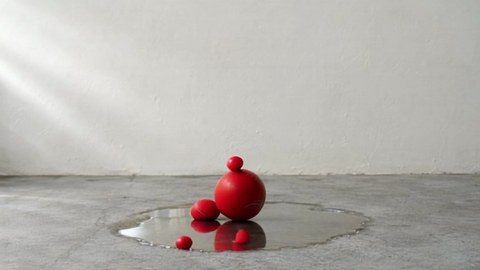} & \sqimg{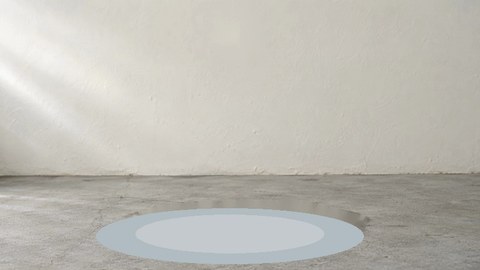} & \sqimg{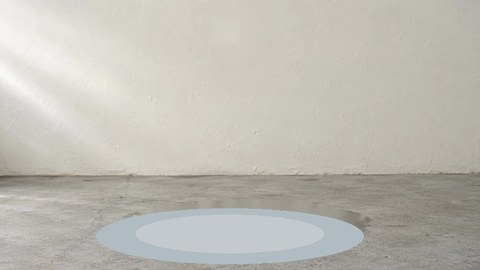} & \sqimg{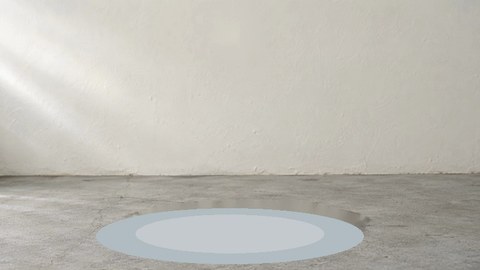} \\\noalign{\vskip 2pt}
\end{tabular}
\ContinuedFloat
\caption{\textbf{Extended qualitative comparison on \bench} (continued).}
\end{figure*}

\end{document}